\documentclass{article} %
\usepackage{iclr2027_conference,times}

\iclrfinalcopy
\makeatletter
\let\iclr@origmaketitle\maketitle
\renewcommand{\maketitle}{\iclr@origmaketitle\lhead{Preprint}}
\makeatother

\usepackage{amsmath,amsfonts,bm}

\def\1{\bm{1}}

\def\rd{{\textnormal{d}}}

\DeclareMathAlphabet{\mathsfit}{\encodingdefault}{\sfdefault}{m}{sl}
\SetMathAlphabet{\mathsfit}{bold}{\encodingdefault}{\sfdefault}{bx}{n}

\newcommand{\R}{\mathbb{R}}

\usepackage[utf8]{inputenc}
\usepackage[T1]{fontenc}
\usepackage{microtype}
\usepackage{nicefrac}
\usepackage{url}
\usepackage{enumitem}
\setlist{nosep,leftmargin=*}       %
\usepackage{titletoc}
\allowdisplaybreaks[1]

\usepackage{amsmath,amssymb,amsfonts,amsthm}
\usepackage{mathtools}
\usepackage{bm}
\usepackage{bbm}
\usepackage{centernot}

\usepackage{graphicx}
\usepackage{booktabs}
\usepackage{multirow}
\usepackage[table]{xcolor}         %
\usepackage{subcaption}
\usepackage{wrapfig}
\usepackage{float}

\usepackage{algorithm}
\usepackage[noend]{algorithmic}

\usepackage{natbib}
\setcitestyle{authoryear,round}
\usepackage[breaklinks=true,colorlinks]{hyperref}
\hypersetup{
  linkcolor={red!50!black},
  citecolor={blue!50!black},
  urlcolor={blue!50!black}
}
\usepackage[capitalise,noabbrev]{cleveref}

\theoremstyle{plain}
\newtheorem{theorem}{Theorem}
\newtheorem{lemma}{Lemma}
\newtheorem{proposition}{Proposition}
\newtheorem{corollary}{Corollary}

\theoremstyle{definition}
\newtheorem{definition}{Definition}
\newtheorem{assumption}{Assumption}

\newtheorem{remark}{Remark}

\newcommand{\on}{\operatorname}

\colorlet{best}{orange!35}
\colorlet{bestiter}{orange!15}
\colorlet{secondbest}{orange!15}

\newif\ifcomments
\commentstrue                       %
\ifcomments
  \newcommand{\sj}[1]{{\textcolor{blue}{[\textbf{sj}: #1]}}}
  \newcommand{\SL}[1]{\textcolor{blue}{(SL: #1)}}
  \newcommand{\HZ}[1]{\textcolor{orange}{(HZ: #1)}}
  \newcommand{\AN}[1]{\textcolor{red}{(AN: #1)}}

\else
  \newcommand{\sj}[1]{}
  \newcommand{\SL}[1]{}
  \newcommand{\HZ}[1]{}
  \newcommand{\AN}[1]{}

\fi

\title{Accelerated-JKO: Discretizing Wasserstein Accelerated-Information Gradient Flow}

\author{%
  Sujong Lee \\
  College of Computing and Data Science \\
  Nanyang Technological University \\
  \texttt{LEES0224@e.ntu.edu.sg}
  \And
  Atsushi Nitanda \\
  Centre for Frontier AI Research, A*STAR \\
  College of Computing and Data Science \\
  Nanyang Technological University \\
  \texttt{atsushi\_nitanda@cfar.a-star.edu.sg}
}
\begin{document}
\maketitle
\begin{abstract} 
    Wasserstein gradient flows (WGF), discretized by the Jordan--Kinderlehrer--Otto (JKO) scheme, are widely used in optimization, sampling, and generative modeling. For geodesically strongly convex energies, WGF admit an exponential convergence rate $O(e^{-\beta t})$ for $\beta$-convex energy function.
    Accelerated Information Gradient Flow (AIGF) augments the density with a momentum for improved convergence rate, but existing realizations integrate the accelerated particle ODE explicitly which does not fully leverage the well-posed benefit of the JKO proximal step.
    We introduce Accelerated JKO (A-JKO), momentum-augmented JKO scheme that discretize the AIGF momentum dynamics while keeping each step a well-posed variational problem, and prove its convergence to the Wasserstein AIGF as step size vanishes.
    Building on this scheme, we construct a neural sampler that transports a prior to the target through a flow-based velocity field, trained with an off-policy matching loss.
    On generative modeling task and synthetic sampling benchmarks (DW-4, LJ-13, LJ-55), A-JKO outperforms its JKO-based counterparts and is competitive with recent neural samplers.
\end{abstract}   %

\section{Introduction}      Wasserstein gradient flows (WGF) describe the steepest descent of an energy functional ${E}$ on $\mathcal{P}_2(\mathbb{R}^d)$, the space of probability measures with finite second moment, and underlie a broad range of methods in optimization ~\citep{fan2022vwgf, Nguyen2025WGFVI}, sampling algorithms ~\citep{lambert2022viwgf, hertrich2025importance}, and generative models \citep{bunne2022proximal, xu2023normalizing, xu2025ot}.
Their canonical time discretization is the Jordan--Kinderlehrer--Otto (JKO) scheme~\citep{jordan1998jko}, which replaces the flow by a sequence of proximal problems which can be solved by both classical numerical methods and learning-based approaches.
Each step is a well-posed variational problem, the energy decreases for every step size, and the iterates provably converge to the gradient flow in the continuous-time limit as the step size $\tau\rightarrow0$~\citep{ambrosio2008gradient}.
This minimizing-movement structure has made the JKO scheme the backbone of many computational methods, including neural implementations that realize each proximal step with a continuous normalizing flow (CNF)~\citep{xu2023normalizing, vidal2023taming, hertrich2025importance}.

For a $\beta$-convex energy with $\beta > 0$, the WGF admits an exponential convergence $E(\rho_t) - \inf_\rho E(\rho) = O(e^{-\beta t})$, where $\rho_t$ is the density at continuous time $t$, and the JKO scheme inherits this rate, which degenerates as $\beta\rightarrow 0$.
Nesterov momentum in Euclidean space alleviates this linear rate from $\beta$ to $\sqrt\beta$ based on the damped second-order ordinary differential equation \citep{suboydcandes2016nesterov}.
On the space of probability measures, \citet{taghvaei2019accelerated} and \citet{chow2019wassersteinhamiltonianflows} proposes the Accelerated flow and Hamiltonian flow by augmenting the density with momentum potential.
Inspired by momentum-augmented gradient flows, Accelerated Information Gradient Flow (AIGF) generalizes them to other information metrics with additional friction to recover the Nesterov-style momentum, and under the corresponding regularity and convexity assumptions with appropriately chosen damping, attains the improved rate $O(e^{-\sqrt\beta t})$ \citep{wang2022aigf}.
Existing implementations integrate the particle ODE explicitly with interacting particles and estimate the entropic force $\nabla\log\rho_t$ from samples, e.g., by kernel density estimation. 

\citet{blessing2025underdamped} introduced underdamped diffusion as an alternative of the overdamped diffusion, augmenting the state space with the momentum variable and aligning the path in the joint space with degenerate noise in the sampling problem.
Motivated by \citet{ma2021there}, the Nesterov-type momentum variable provides a higher-order convergence rate compared to that of the overdamped Langevin which demonstrates both theoretical benefit and an empirical success.
Concurrently, the application of JKO scheme to simulate the gradient flow demonstrated its empirical success over neural samplers \citep{hertrich2025importance}.
These two lines of work, however, remain separate: the acceleration benefits of underdamped diffusion have so far been realized only through explicit-integration samplers, while the stability benefits of the JKO scheme have so far been realized only for the overdamped flow.
The integration of a variational, minimizing-movement time discretization that simultaneously inherits the acceleration of the AIGF and the well-posedness of the JKO proximal step has not yet been investigated.

To address above gaps we ask the following question:
\begin{quote}
    \textit{Does the Wasserstein AIGF admit a JKO scheme, i.e., a sequence of well-posed variational problems on $\mathcal P_2$ that simultaneously discretizes the momentum dynamics and provably converges to the accelerated flow?}
\end{quote}
We answer this question with a variational scheme that targets the AIGF instead of the WGF: Accelerated-JKO that discretize the momentum dynamics while preserving the well-posedness of the JKO proximal step with theoretical guarantee on their convergence. We summarize our contributions below:

\paragraph{Contributions.}
\begin{itemize}
    \item We propose Accelerated-JKO scheme, a momentum-augmented counterpart of the JKO scheme, that discretizes the Wasserstein-AIGF.
    We further provide the theoretical analysis that the Accelerated JKO converges to the AIGF (Theorem~\ref{thm:convergence}).
    \item We construct a neural sampler that transports samples from prior to the target density via iterative transformation by flow-based velocity field efficiently without rejection step.
    \item We demonstrate the empirical benefit of A-JKO over JKO based approach on generative model task and construct an A-JKO based neural sampler that are competitive to the SOTA samplers on various synthetic target distribution (DW-4, LJ-13/55).
\end{itemize}

\begin{figure}[t]
    \centering
    \includegraphics[width=0.80\linewidth]{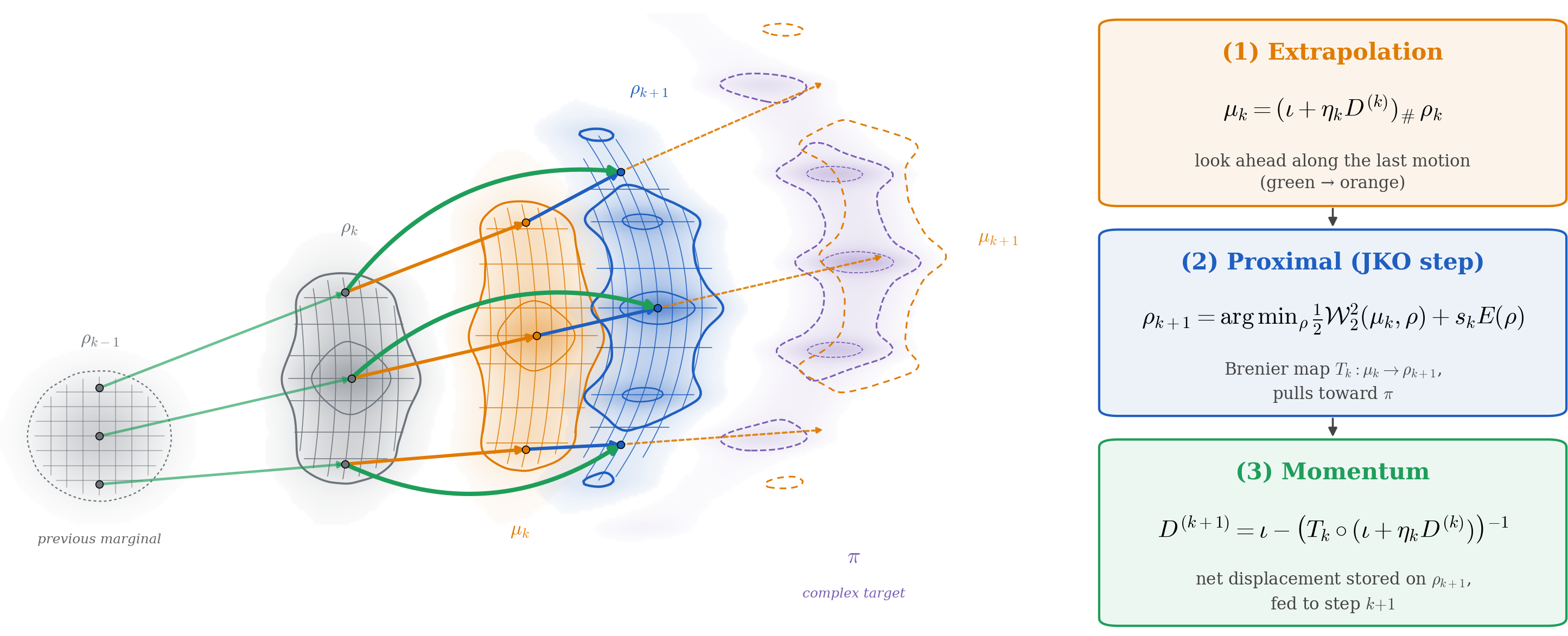}
    \caption{Visualization of one A-JKO step: (1) extrapolation $\rho_k\to\mu_k$ along the previous displacement $D^{(k)}$ (orange), (2) proximal JKO step $\mu_k\to\rho_{k+1}$ via the Brenier map $T_k$ (blue), and (3) momentum advance recording the net displacement $D^{(k+1)}$ (green).}
    \label{fig:fig1}
\end{figure}

\section{Related Work}      
\paragraph{Wasserstein Gradient Flows and JKO Scheme}
JKO is a variational framework to discretize WGF, which is the steepest descent of an energy across the probability measure space $\mathcal P_2(\mathbb R^d)$ \citep{jordan1998jko, ambrosio2008gradient}.
For KL divergence, an explicit step on the potential energy followed by the exact heat flow on the entropy recovers the unadjusted Langevin algorithm \citep{wibisono2018, bernton2018}, while a JKO step on the entropy instead yields an unbiased forward--backward scheme \citep{salim2020wasserstein}.
Earlier work computed this transport map through numerical optimal transport techniques such as Sinkhorn iteration \citep{Peyré2019, carlier2017convergence}.
Recent neural JKO methods parameterize the map as the gradient of an input-convex network \citep{mokrov2021largescale, alvarez-melis2022optimizing, bunne2022proximal}, as the flow map $v_\theta(\cdot)$ of a continuous normalizing flow whose kinetic energy surrogates $\mathcal W_2^2(\cdot)$ \citep{onken2021otflow,vidal2023taming,xu2023normalizing}, or through density-free variational reformulations \citep{fan2022vwgf}.
All of these discretize a first-order flow which we propose an alternative discretization of the Wasserstein AIG flow of \citet{wang2022aigf}, whose momentum is a potential on position space.

\paragraph{Neural Sampler}
Path-guided samplers have since developed into path alignment methods \citep{zhang2022path, berner2024an, richter2024improved}, with recent work further improving training efficiency by leveraging off-policy replay-buffer \citep{liu2025adjoint, blessing2026bridge, havens2026flow, berner2026from}.
The application of our method on sampling problem is aligned with \citet{blessing2025underdamped} which leverages the underdamped diffusion bridge to generate samples which is known to demonstrate a faster order convergence to the target by incorporating Nesterov-type momentum \citep{ma2021there}.
Particularly, \citet{hertrich2025importance} provides a preceding line of work of using JKO formulation and Continuous Normalizing Flow to transport the prior samples to the target with simulation-based training.
Yet, this work correspond to the overdamped diffusion case without augmentation of momentum and requires expensive rejection-based importance correction which exhibits limited scalability to the high dimensions.

\section{Preliminaries}\label{sec:preliminaries} \paragraph{Accelerated Information Gradient Flow}
Define the functional $E:\mathcal{P}_2(\mathbb{R}^d)\to(-\infty,+\infty]$ with a well-defined functional derivative $\delta E/\delta \rho$.
The most generic form of gradient flow with respect to the target functional of minimization $E$ is given by
$$
    \partial_t \rho_t = -G(\rho_t)^{-1} \frac{\delta E}{\delta \rho_t}
$$
for the information metric $G(\cdot)$ subject to a choice.
We define the space of probability measures with finite second moment $\mathcal P_2(\mathbb R^d)$, equipped with the Wasserstein-2 distance
$$
    \mathcal W_2^2(\mu,\nu) = \min_{\gamma \in \Pi(\mu, \nu)} \int_{\mathbb R^d\times \mathbb R^d}\lvert x-y\rvert^2 \rd\gamma(x,y),
$$
where $\Pi(\mu, \nu)$ is the set of couplings of $\mu$ and $\nu$.
Let $\Phi:\mathbb R^d\to\mathbb R$ be a potential (defined up to a constant), viewed as a cotangent vector at $\rho\in\mathcal P_2(\mathbb R^d)$ (this will become momentum potential below).
In this work, we focus on the metric $G_{\mathcal W}$ inducing $\mathcal W_2$, given by $G_{\mathcal W}(\rho)^{-1}\Phi=-\nabla\cdot(\rho\nabla\Phi)$.
Integrating by parts, $\tfrac12 \int\Phi\,G_{\mathcal W}(\rho)^{-1}\Phi\,\rd x = \tfrac12\int\lvert\nabla\Phi\rvert^2\rd\rho$, which is the kinetic energy of the Hamiltonian below, and by the Benamou--Brenier formula $\mathcal W_2$ is the minimal action of this kinetic energy:
$$
\mathcal W_2^2(\mu,\nu) = \min_{(\rho_t, \Phi_t)} \int_0^1 \!\! \int \lvert \nabla\Phi_t \rvert^2 \rd\rho_t \, \rd t
\quad \text{s.t.} \quad \partial_t\rho_t = G_{\mathcal W}(\rho_t)^{-1}\Phi_t,\ \rho_0 = \mu,\ \rho_1 = \nu .
$$
The resulting Wasserstein gradient flow $\partial_t\rho_t = \nabla\cdot(\rho_t\nabla\tfrac{\delta E}{\delta \rho_t})$ admits a velocity-field form, and its variational time discretization is the JKO scheme.
In particular, (overdamped) Langevin dynamics is a particle-wise implementation of the gradient flow of the KL divergence.

Gradient flow can be lifted to construct a Hamiltonian flow \citep{chow2019wassersteinhamiltonianflows} by augmenting with momentum, which is a Hamiltonian system on $\mathcal{P}$ with a momentum potential $\Phi_t$ introduced to reflect the Hamiltonian dynamics.
For the Hamiltonian defined as $H(\rho, \Phi) = \tfrac12 \int\Phi\,G(\rho)^{-1}\Phi\,\rd x + E(\rho)$ the Hamiltonian flow is given by a system:
\begin{equation}
    \label{eq:hamiltonian flow}
    \partial_t\rho_t = \frac{\delta H}{\delta\Phi_t} = G(\rho)^{-1}\Phi_t,\qquad\partial_t\Phi_t+\frac{\delta H}{\delta\rho_t} =0.
\end{equation}

Our approach attempts to generate approximate samples from the target density via the Accelerated Information Gradient Flow (AIGF) which is an extension of Hamiltonian flow by incorporating an auxiliary damping term $\alpha_t\Phi_t$ resulting in the AIGF:
\begin{proposition}[AIGF; 
\label{thm:aigf_body}
\citet{wang2022aigf}, Proposition 1]
The accelerated information gradient flow satisfies
\begin{equation}
\label{eq:aigf_body}
\partial_t \rho_t - G(\rho)^{-1}\Phi_t = 0,\qquad 
\partial_t \Phi_t + \alpha_t \Phi_t + \dfrac{1}{2} \dfrac{\delta}{\delta \rho_t} \left( \displaystyle\int \Phi_t G(\rho_t)^{-1} \Phi_t \, dx \right) + \dfrac{\delta E}{\delta \rho_t} = 0,
\end{equation}
with initial values $\left.\rho_t\right|_{t=0} = \rho_0$ and $\left.\Phi_t\right|_{t=0} = 0$.
\end{proposition}
Proposition \ref{thm:aigf_body} is a mean-field formulation of the AIGF which demonstrates the evolution of the marginal $\rho_t$ over the flow.
For the Wasserstein metric, the first equation of~\eqref{eq:aigf_body} reads the continuity equation $\partial_t \rho_t + \nabla \cdot (\rho_t \nabla \Phi_t) = 0$.
For the second equation, the integration-by-parts identity above shows that the kinetic energy $\frac12\int\Phi_t\,G_{\mathcal W}(\rho_t)^{-1}\Phi_t\,\rd x = \frac12\int\lvert\nabla\Phi_t\rvert^2\,\rd\rho_t$ is linear in $\rho_t$ for fixed $\Phi_t$.
Hence its first variation with respect to $\rho_t$, holding $\Phi_t$ fixed, is
\[
    \frac{\delta}{\delta\rho_t}\left[\frac12\int\Phi_t\,G_{\mathcal W}(\rho_t)^{-1}\Phi_t\,\rd x\right] = \frac12\lvert\nabla\Phi_t\rvert^2,
\]
up to an additive spatial constant, and the second equation of~\eqref{eq:aigf_body} becomes the damped Hamilton--Jacobi equation
\[
    \partial_t\Phi_t + \alpha_t\Phi_t + \frac12\lvert\nabla\Phi_t\rvert^2 + \frac{\delta E}{\delta\rho_t} = 0.
\]
The momentum potential is therefore a velocity potential, and particles move along the velocity field $v_t := \nabla\Phi_t$.
Since $v_t$ is a gradient field, its Jacobian $Dv_t = \nabla^2\Phi_t$ is symmetric, so $\nabla\big(\frac12\lvert v_t\rvert^2\big) = (Dv_t)^\top v_t = (v_t\cdot\nabla)v_t$.
Taking the spatial gradient of the Hamilton--Jacobi equation yields the damped Euler equation
\[
    \partial_t v_t + (v_t\cdot\nabla)v_t = -\alpha_t v_t - \nabla\frac{\delta E}{\delta\rho_t}.
\]
For a trajectory satisfying $\dot X_t = v_t(X_t)$, define the particle velocity $V_t := v_t(X_t)$.
The chain rule gives $\dot V_t = \big[\partial_t v_t + (v_t\cdot\nabla)v_t\big](X_t)$, and substituting the damped Euler equation shows that each particle follows the damped Newton dynamics:
\begin{equation}
    \label{eq:main AIGF particle}
    \begin{cases}
    \dfrac{\rd}{\rd t} X_t = V_t, \\
    \dfrac{\rd}{\rd t} V_t = -\alpha_t V_t - \nabla \left(\dfrac{\delta E}{\delta \rho_t}\right)(X_t).
    \end{cases}
\end{equation}

\paragraph{JKO-scheme and Flow-based Modeling}
Analogous to the time discretization of an SDE, e.g. by Euler–Maruyama, AIGF evolves in continuous time and cannot be computed exactly, therefore it must be discretized into finite steps.
For gradient flows, a common approach to discretize leverages its variational framework \citep{jordan1998jko} known as the JKO scheme.
This approach to model an optimal transport map has been widely adopted via Continuous Normalizing Flow (CNF) to model the invertible map \citep{onken2021otflow, vidal2023taming, xu2023normalizing}.
Specifically, the block-wise training of the single JKO step with family of grid time $\{s_k\}_{k=1}^n$ will be achieved by minimizing a single step JKO objective \[
\rho_{k+1} = \arg\min_{\rho \in \mathcal{P}} \frac{1}{2s_k} \mathcal W_2^2(\rho_k, \rho)+ E(\rho),
\]
which can be re-interpreted as the proximal step.
Hence, a single JKO step transports the marginal from $\rho_k$ to $\rho_{k+1}$ such that $\rho_{k+1}$ minimizes the sum of Wasserstein-2 distance from the reference density $\rho$ and the functional $E$ which a canonical choice will be the KL divergence with the target density $\pi$, which is $E(\rho) = \int U \rd\rho + \on{Ent}(\rho) = \on{KL}(\rho\|\pi) - \log Z$, where we write
\[
    \pi(x) = Z^{-1}e^{-U(x)}, \qquad Z = \int_{\mathbb R^d} e^{-U(x)}\,\rd x, \qquad \on{Ent}(\rho) = \int_{\mathbb R^d}\rho\log\rho\,\rd x.
\]

The celebrated Benamou–Brenier formula guarantees an existence of a transport map and its correspondence with a velocity field $v^\ast(\cdot)$ that minimizes the $\mathcal W_2^2$ metric over the transport while satisfying the continuity equation \citep{Brenier1991, hertrich2025importance}.
Let $z_\theta(x,t)$ solve $\dot z_\theta=v_\theta(z_\theta,t)$ over the unit interval $t\in[0,1]$ with $z_\theta(x,0)=x$, and set $\rho=(z_\theta(\cdot,1))_\#\rho_k$.
With $\omega_\theta$ and $\ell_\theta$ defined in~\eqref{eq:main JKO-IC loss} below, the Cauchy--Schwarz inequality gives
\begin{equation}
    \mathcal{W}_2^2(\rho_k,\rho) \le \mathbb{E}_{x\sim\rho_k}\lvert z_\theta(x,1) - x\rvert^2 \le \mathbb{E}_{x\sim\rho_k}[\omega_\theta(x,1)],
\end{equation}
and the instantaneous change of variables formula gives $\log\rho(z_\theta(x,1))=\log\rho_k(x)-\ell_\theta(x,1)$.
Therefore, the JKO objective is bounded by an expectation over $x\sim\rho_k$.
 \begin{equation}
    \frac{1}{2s_k} \mathcal W_2^2(\rho_k,\rho) + E(\rho) \le \mathbb{E}_{x\sim\rho_k} \left[-\log\pi(z_\theta(x,1)) - \ell_\theta(x,1) + \frac{1}{2s_k} \, \omega_\theta(x,1)\right] + \on{Ent}(\rho_k) - \log Z.
\end{equation}
Dropping $\theta$-independent constants, the JKO step can be trained by minimizing the objective function:
\begin{equation}
    \label{eq:main JKO-IC loss}
    \mathcal{L}(\theta) = \mathbb{E}_{x\sim\rho_k} \left[-\log \pi(z_\theta(x,1)) - \ell_\theta(x,1) + \frac{1}{2s_k} \, \omega_\theta(x,1) \right],
\end{equation}
subject to the system of ODEs \[
\dot{z}_\theta(x, t) = v_\theta(z_t, t), \quad 
\dot{\ell}_\theta(x, t) = \operatorname{tr}(\nabla v_\theta(z_t, t)), \quad 
\dot{\omega}_\theta(x, t) = \lVert v_\theta(z_t, t)\rVert^2.
\]
Here $z_t := z_\theta(x,t)$, with $\ell_\theta(x,0) = \omega_\theta(x,0) = 0$.
This system of ODEs is often solved by numerical solvers such as Runge-Kutta which composes one of the two pillars of bottleneck in training.

\section{Discretization of Wasserstein-AIGF}\label{sec:A-JKO} 
To derive the modified JKO that simulates the AIGF, we discretize \eqref{eq:main AIGF particle} on a time grid $(t_k, t_{k+1}]$ and let $\tau_k = t_{k+1} - t_k$.
Define the velocity as the displacement between the two time grid endpoint divided by the time, $v_{k+1} = ( X_{k+1}-X_k )/ \tau_k$ and acceleration as the change in the velocity between the two time grid endpoint divided by the time $(v_{k+1} - v_k) / \tau_k$.
Then, consider the evaluation of the damping on the new velocity, force at the new point \begin{equation}
    \frac{v_{k+1} - v_k}{\tau_k} + \alpha_k v_{k+1} + \nabla \frac{\delta E}{\delta \rho_{k+1}}(X_{k+1}) = 0.
\end{equation}
Multiply by $\tau_k$ and collect $v_{k+1}$:
\begin{equation}
(1 + \alpha_k\tau_k) v_{k+1} = v_k - \tau_k \nabla \frac{\delta E}{\delta \rho_{k+1}}(X_{k+1}).
\end{equation}
Define the \textit{extrapolation coefficient} $q_k := \frac{1}{1 + \alpha_k\tau_k}$ and substitute $X_{k+1} = X_k + \tau_k v_{k+1}$:
\begin{equation}
\label{eq:stationary_eqn}
X_{k+1} = X_k + \underbrace{\tau_kq_k v_k}_{=: \, \tau_k m_k} - \underbrace{\tau_k^2q_k}_{=: \, s_k} \nabla \frac{\delta E}{\delta \rho_{k+1}}(X_{k+1}).
\end{equation}
Equation~\eqref{eq:stationary_eqn} is first-order stationarity condition of the proximal operator
\begin{equation}
\label{eq:first-order stationary}
\frac{\delta E}{\delta \rho_{k+1}}(x) + \frac{1}{2s_k} \left\lvert x - (X_k + \tau_k m_k) \right\rvert^2.
\end{equation}
Then, the next iterate $X_{k+1}$ is the critical point of \eqref{eq:first-order stationary}, which is equivalent to pointwise (Lagrangian) form of the JKO optimality condition.
Let $\mu_k := (\iota + \tau_k m_k)_\#\rho_k$ be the momentum-advanced marginal. For the KL free energy introduced in Section~\ref{sec:preliminaries}, assume that $U$ is $\lambda$-convex for some $\lambda\in\mathbb R$, and define $\lambda^- := \min\{\lambda, 0\}$.
Across the geodesic with $\mu_k$ as a base, the map $\rho \mapsto \frac12\mathcal W_2^2(\mu_k,\rho) + s_k E(\rho)$ satisfy the strong convexity inequality with coefficient $\frac{1+\lambda^-s_k}{2}$ and assuming $1+\lambda^-s_k\ge\frac12$ gives the unique minimizer.
Therefore, \eqref{eq:first-order stationary} is also consistent with the optimality condition of equation \begin{equation}
    \rho_{k+1} = \operatorname*{arg\,min}_{\rho}\; \left\{ \frac{1}{2} \mathcal W_2^2\big(\mu_k,\rho\big) + s_k\,E(\rho) \right\}.
\end{equation}

We already know that $\lvert x - (X_k + \tau_k m_k)\rvert^2 = \lvert (x-X_k) -\tau_k m_k\rvert^2$ indicating the proximal center is displaced from $X_k$ by the inertial tangent vector $\tau_k m_k$.
We therefore exploit the displaced center as an actual measure $\mu_k = \exp_{\rho_k} (\tau_k m_k)$ followed by penalizing $\frac{1}{2s_k} \mathcal W_2^2(\rho, \mu_k)$.
Since $\mu_k$ is obtained by pushing the current marginal forward along the momentum, it is well-defined as a density only if the map $\iota + \tau_k m_k$ is locally injective, equivalently $\det J_{\iota + \tau_k m_k} > 0$, where $J_f$ denotes the Jacobian matrix of a map $f$.
Writing the displacement of the previous step as $D^{(k)} := X_k - X_{k-1}$, we have $v_k = D^{(k)}/\tau_{k-1}$ and hence $\tau_k m_k = \tau_k q_k v_k = q_k \frac{\tau_k}{\tau_{k-1}} D^{(k)}$.
Defining a parameter $\eta_k := q_k \frac{\tau_k}{\tau_{k-1}}$, the injectivity condition becomes $\det J_{\iota + \eta_k D^{(k)}} > 0$.
The step size control parameter $q_k\in (0,1]$, naturally forces the effective step $s_k \le \tau_k^2$ at all time step $k$ which naive $\tau_k^2$ an vanilla scheme would use at the same grid.

Therefore, we shall derive the simple Accelerated-JKO scheme by two-step method composed of 1) extrapolation which evolves the marginal based on the momentum and 2) proximal step which penalizes the marginal to retrieve the AIGF.
Therefore, the formal Accelerated-JKO scheme can be given by:
\begin{definition}[Accelerated JKO]\label{def:main a-jko}
Let $(\tau_k,\alpha_k)_{k\ge0} \subset(0,\infty) \times[0,\infty)$ be the step-size and friction
schedules, and set $q_k:=(1+\alpha_k\tau_k)^{-1}$, $s_k:=q_k\tau_k^2$ and
$\eta_k:=q_k\tau_k/\tau_{k-1}$. Given $\rho_k$ and a momentum field
$D^{(k)}\in L^2(\rho_k;\mathbb R^d)$ with $D^{(0)}:=\mathbf 0$ (equivalently
$\mu_0=\rho_0$), the Accelerated-JKO (A-JKO) scheme discretizes the AIGF
\eqref{eq:aigf_body} by
\begin{alignat}{2}
&\text{\emph{(Extrapolation)}}\quad
  && \mu_k = \big(\iota+\eta_k D^{(k)}\big)_\#\rho_k,
  \label{eq:main extrapolation}\\
&\text{\emph{(Proximal)}}\quad
  && \rho_{k+1} = \operatorname{arg\,min}_{\rho}\big\{\tfrac12 \mathcal W_2^2(\mu_k,\rho)+s_kE(\rho)\big\}
     = (T_k)_\#\mu_k, \label{eq:main proximal}\\
&\text{\emph{(Momentum)}}\quad
  && D^{(k+1)} = \iota-\big(T_k\circ(\iota+\eta_k D^{(k)})\big)^{-1},
  \label{eq:main momentum-advance}
\end{alignat}
where $T_k$ denotes the Brenier map realizing \eqref{eq:main proximal}, and $\iota$ is the identity map.
\end{definition}

In contrast to the original JKO, the Accelerated JKO consists of three different steps: extrapolation, proximal and momentum advance steps.
The extrapolation step \eqref{eq:main extrapolation} correspond to the particle advance via momentum $\dot X_t = V_t$, the proximal step \eqref{eq:main proximal} correspond to the dissipative half-step of the momentum $\dot V_t = -\alpha_tV_t - \nabla (\delta E/\delta\rho_t)$.
The two steps are exact analogue of the particle-wise discretization of the AIGF with the variational formulation of the functional.
Lastly, the momentum advance \eqref{eq:main momentum-advance} records the net displacement of each particle over the whole step, $D^{(k+1)}(x_{k+1})=x_{k+1}-x_k$, by comparing the state before extrapolation with the proximal-updated state.
The momentum advance step can be considered as a composition of the backward map with the extrapolation map rather than independent updates.

For constant $\tau_k = \tau$ and $\alpha_k = \alpha$ and respective $q$, this construction of the A-JKO scheme is the proximal analogue of the classical Nesterov momentum recursion,
\[
    y_k = x_k + q(x_k - x_{k-1}), \qquad x_{k+1} = y_k - s\,\nabla f(x_{k+1}), \qquad s = q\tau^2,
\]
being an implicit counterpart of Nesterov's gradient step $x_{k+1} = y_k - s\,\nabla f(y_k)$, where the first $y_k$ update corresponds to the extrapolation and the second $x_{k+1}$ update to the proximal step.
The momentum is then recorded as the displacement $D^{(k+1)}=x_{k+1}-x_k$, which corresponds to our momentum advance step.
Furthermore, infinite friction (i.e. $\eta_k \to 0$) gives the vanishing extrapolation ($\mu_k=\rho_k$) and for a fixed proximal parameter $s_k$, the A-JKO step reduces to a standard JKO step of size $s_k$.

Lastly, we present the theoretical analysis that the A-JKO iteration converges to the AIGF as the time step goes to zero by the informal theorem below.
A formal version of Theorem~\ref{thm:body aigf convergence informal}, stated as Theorem~\ref{thm:convergence}, along with its complete proof, is provided in Appendix~\ref{app:proof}.
\begin{theorem}[Convergence to the AIGF; abbreviated]
\label{thm:body aigf convergence informal}
Under regularity assumptions on the target, the initialization and the A-JKO iterates, there is a subsequence $\bar\tau_n\rightarrow 0$ along which the exact A-JKO interpolants converge 1) uniformly in $\mathcal W_2$ and 2) locally uniformly in velocity to a weak solution $(\rho, v)$ of the velocity-form Wasserstein-AIGF.
Here $\bar\tau := \max_k\tau_k$ denotes the maximum time-step size.
If $v = \nabla\Phi$ for some potential $\Phi$, then $(\rho, \Phi)$ is a weak solution of the Wasserstein-AIGF~\eqref{eq:aigf_body}, up to a time-dependent constant in $\Phi$.
\end{theorem}

\section{Computational and Neural Accelerated-JKO}\label{sec:A-JKO Sampler}
\subsection{Computational Accelerated-JKO}

The most fundamental approach is to directly solve the proximal step using the particle-based JKO solver.
It computes the marginal transport with oracle access and score of the target density to compute the mean-field evolution with additional of small noise for stochasticity.
Each A-JKO step solves the proximal problem $\rho_{k+1} = \operatorname{argmin}_\rho \left\{ \frac{1}{2} \mathcal W_2^2(\mu_k, \rho) + s_k E(\rho) \right\}$, where \begin{equation}
    E(\rho) = \int U\,\rd\rho + \int \rho \log \rho = \mathrm{KL}(\rho\parallel\pi) - \log Z, \qquad \pi \propto \exp({-U}),
\end{equation} and $\mu_k = (\iota + u_k)_\#\rho_k$ is the extrapolated measure.
Here $u_k := \eta_k D^{(k)} = q_k\tau_k v_k$ and $W_\rho := U + \log\rho$, so that $\nabla W_\rho = \nabla(\delta E/\delta\rho)$.
For each particle $x_i \sim \rho_k$ with extrapolated point $z_i = x_i + u_k(x_i)$, we approximate the image $y_i \approx T(z_i)$, where $T$ is the Brenier map from $\mu_k$ to $\rho_{k+1}$, by solving the stationarity equation of a linearized and convexified pointwise objective
\begin{equation}
    \label{eq:implementation-minimization}
    J_i(y) = \underbrace{\frac{\lvert y - z_i\rvert^2}{2s_k}}_{\text{transport cost}}
    + \underbrace{U(y) + \nabla\log\mu_k(y_i^0) \cdot y}_{\text{functional term}}
    + \underbrace{\frac{1}{2}(y - y_i^0)^\top Q_i\,(y - y_i^0)}_{\text{convex regularization}},
\end{equation}
where $y_i^0$ is the linearization point (the starting point of the inner solve) and $Q_i = (\nabla^2 U(y_i^0))_-\succeq 0$ is the negative part of the Hessian that guarantees the Newton matrix to be positive definite.
The score of the current state $\nabla\log\mu_k(y_i^0)$ is the score evaluated at $y_i^0$ and kept fixed during the solve, so the entropy is linearized and the problem is separable across particles; the only coupling between particles enters through the score estimate of $\mu_k$.
The functional term is the first variation $U + \log\mu_k + 1$ of $E$ with the entropy linearized at $y_i^0$ dropping the additive constant $1$, while the last term is a convexification that does not appear in the exact proximal step.
The gradient of $J_i$ is
\begin{equation}
    \nabla J_i(y) = \frac{y - z_i}{s_k} + \nabla U(y) + \nabla\log\mu_k(y_i^0) + Q_i\,(y - y_i^0),
\end{equation}
and we solve $\nabla J_i(y) = 0$ by Newton's method.
We subsequently undergo the score model fitting by the denoising score matching to update the score term for better estimation of the solution of the next A-JKO marginal \citep{hyvarinen05scorematching, song2021scoresde}.
We update the momentum via \eqref{eq:main momentum-advance} and restart the momentum whenever the displacement opposes the descent direction, $\sum_i \langle y_i - x_i,\, z_i - y_i\rangle > 0$.
Since $z_i - y_i = s_k\nabla W_{\rho_{k+1}}(y_i)$ at the exact proximal step, this says that the inertial step moves the particles uphill in the free energy, as in the gradient-based restart \citep{o2015adaptive}. In that case we set $u_k \leftarrow 0$, discard the previous step size $\tau_{k-1}$ (so that the next step starts without inertia), and reset the time to $t \leftarrow 0$.

Additionally, we may incorporate the Fisher-Rao birth-death process to redistribute the mass without gradual transformation but via non-local teleportation by estimating the current density by k-Nearest Neighbor with $k = 10$.
We compute the log density ratio by $\ell_i = \log \hat \rho_i + U(x_i) \approx \log \frac{\rho}{\pi}(x_i) + \text{const}$, then re-compute the weight by
\begin{equation}
    \label{eq:reweighting i}
    w_i\propto\exp\left(\text{clip}(-\alpha_F s\,\ell_i,\,-2,\,2)\right)
\end{equation}
where we set the controlling hyperparameter $\alpha_F=2$ to determine how much the Fisher-Rao flow should be applied.
Alternating it with the Wasserstein-type transport yields a Wasserstein--Fisher--Rao dynamics, which is known to accelerate convergence in multimodal landscapes where transport alone suffers from slow mode-weight equilibration \citep{lu2019FR}.
We summarize the exact computational A-JKO at Algorithm~\ref{alg:computational ajko}.
In Algorithm~\ref{alg:computational ajko}, $s_k$ denotes the total block step. The proximal objective~\eqref{eq:implementation-minimization} and its gradient are evaluated with $s_k$ replaced by $(1-\gamma)s_k$, while the Langevin substep uses $\gamma s_k$. Accordingly, $q_k\tau_k^2 = (1-\gamma)s_k$.
\begin{algorithm}[t]
\caption{Computational WFR-A-JKO}
\label{alg:computational ajko}
\renewcommand{\baselinestretch}{1.1}\selectfont
\begin{algorithmic}[1]
\REQUIRE samples $\{x_i\}_{i=1}^N\sim\rho_0$; block steps $s_k$ with noise share $\gamma$ (proximal step $(1-\gamma)s_k=q_k\tau_k^2$, Langevin step $\gamma s_k$); Fisher--Rao rate $\alpha_F$
    \STATE $d_i\gets 0$ for all $i$
    \FOR{$k=0,\dots,K-1$}
    \STATE $z_i\gets x_i+\eta_k d_i$ \qquad \eqref{eq:main extrapolation}
    \STATE fit the score model $\hat s_k$ on $\{z_i\}_{i=1}^N$ by score matching
    \STATE $y_i\gets\operatorname{arg\,min}_y J_i(y)$ \qquad \eqref{eq:implementation-minimization}
    \STATE $\tilde y_i\gets\operatorname{arg\,min}_y\big\{\tfrac{1}{2\gamma s_k}\lvert y-y_i-\sqrt{2\gamma s_k}\,\xi_i\rvert^2+U(y)\big\}$, $\xi_i\sim\mathcal N(0,I)$ \COMMENT{Langevin}
    \STATE $d_i\gets y_i-x_i$ \qquad \eqref{eq:main momentum-advance}
    \IF{$\sum_i\langle y_i-x_i,\,z_i-y_i\rangle>0$}
    \STATE $d_i\gets 0$ for all $i$ and reset the clock \COMMENT{restart}
    \ENDIF
    \STATE $w_i\propto\exp\big(\operatorname{clip}(-\alpha_F s_k\,\ell_i,-2,2)\big)$ with $\ell_i=\log\hat\rho_{\mathrm{kNN}}(\tilde y_i)+U(\tilde y_i)$
    \STATE resample $\{(\tilde y_i,d_i)\}_{i=1}^N$ by $\{w_i\}$ and set $x_i\gets\tilde y_i$ \qquad \qquad \COMMENT{Fisher--Rao; optional}
\ENDFOR
\RETURN $\{x_i\}_{i=1}^N$
\end{algorithmic}
\end{algorithm}

\subsection{Neural Accelerated-JKO}
The computational approach requires the computation of energy gradient and Hessian as well as the iterative Newton's method for sampling, which provides a computational overhead in the sampling stage due to recurrence for every new batch.
Alternatively, we can amortize the A-JKO step with a neural network: the expensive numerical solve is required only during training, and inference reduces to a single network evaluation.
To transform A-JKO scheme into a neural network, we may consider to train a velocity field that transports the samples from $\mu_{k}$ to $\rho_{k+1}$ by single proximal step.
In contrast to the vanilla JKO, the trained velocity field is not used to directly transport of the particle but to correct the extrapolated particle into the correct proximal-minimization point.

To approximate the proximal update via neural network, we train the velocity field by regressing the labels obtained by Newton's method on \eqref{eq:implementation-minimization} by a standard mean-squared error (MSE) loss as in flow-matching \citep{lipman2023flowmatching}.
Mathematically, for the approximate solution $y_i$ by the Newton method, we consider $y_i$ as a function of $z_i$ where the sample from the current marginal $x_i\sim \rho_k$ is extrapolated by the momentum to obtain $z_i$.
Let $\widehat T_k(z_i) := y_i$ denote the approximate proximal map produced by the numerical solver, i.e., the solution of $\nabla J_i(y) = 0$. We train $v_\theta$ to predict the scaled displacement $(\widehat T_k(z) - z)/s_k$, so that the resulting learned proximal map is $z \mapsto z + s_k v_\theta(z,k)$.
Then, we let the discrete-time velocity as the regression target which the velocity field $v_\theta$ minimizes the flow matching loss via \begin{equation}
    \label{eq:MSE loss}
    \mathcal{L}_k(\theta)=\mathbb{E}_{x\sim\rho_k}\left[\left\lVert v_\theta(z,k)-\frac{1}{s_k}\left(\widehat T_k(z)-z\right)\right\rVert^2\right]\approx\frac{1}{N}\sum_{i=1}^{N}\left\lVert v_\theta(z_i,k)-\frac{y_i-z_i}{s_k}\right\rVert^2.
\end{equation}
At inference time, the proximal update rule is given by \begin{equation}
    \label{eq:inference update fule}
    x_{k+1}=z_k+s_k\,v_\theta(z_k,k).
\end{equation}
For a deterministic teacher map and unrestricted regression functions, the loss~\eqref{eq:MSE loss} is minimized by $v^\ast(z,k) = (\widehat T_k(z) - z)/s_k$, so that the learned velocity field amortizes the solution map of the Newton-based solver.
The inference does not require auxiliary rejection or correction schemes which creates a computational bottleneck in high dimensional or suboptimal proposal case.
Notably, the flow matching loss in \eqref{eq:MSE loss} is off-policy method which admits the replay buffer that saves the matching target with tuples $(z_i, y_i)$ \citep{liu2025adjoint,berner2026from}.
We summarize the training and inference algorithm at Algorithm~\ref{alg:neural ajko}.

\begin{algorithm}[t]
\caption{Neural WFR-A-JKO}
\label{alg:neural ajko}
\renewcommand{\baselinestretch}{1.1}\selectfont
\begin{algorithmic}[1]
\REQUIRE the regression target of Algorithm~\ref{alg:computational ajko}; per-block networks $v_{\theta_k}$ (proximal) and $\lambda_{\phi_k}$ (Langevin)
\STATE \textbf{Training} \COMMENT{one on-policy pass over the blocks, leverage replay-buffer for off-policy training}
\FOR{$k=0,\dots,K-1$}
  \STATE $z_i\gets x_i+\eta_k d_i$; \; $y_i^\star\gets$ proximal step of Algorithm~\ref{alg:computational ajko} at $z_i$
  \STATE $\theta_k\gets\operatorname{arg\,min}_\theta\sum_i\big\lVert v_\theta(z_i)-(y_i^\star-z_i)/s_k\big\rVert^2$ \qquad \eqref{eq:MSE loss}
  \STATE $y_i\gets z_i+s_k v_{\theta_k}(z_i)$; \; $\tilde y_i^\star\gets$ Langevin step of Algorithm~\ref{alg:computational ajko} at $(y_i,\xi_i)$
  \STATE $\phi_k\gets\operatorname{arg\,min}_\phi\sum_i\big\lVert \lambda_\phi(y_i,\xi_i)-\tilde y_i^\star\big\rVert^2$
  \STATE advance $\{(x_i,d_i)\}$ by one block of Algorithm~\ref{alg:computational ajko}, using $v_{\theta_k}$ and $\lambda_{\phi_k}$ in place of the two $\operatorname{arg\,min}$ steps
\ENDFOR
\STATE \textbf{Inference}
\FOR{$k=0,\dots,K-1$}
  \STATE $z_i\gets x_i+\eta_k d_i$; \; $y_i\gets z_i+s_k v_{\theta_k}(z_i)$; \; $\tilde y_i\gets\lambda_{\phi_k}(y_i,\xi_i)$
  \STATE momentum, restart and Fisher--Rao as in Algorithm~\ref{alg:computational ajko}
\ENDFOR
\end{algorithmic}
\end{algorithm}

\section{Experiments}       \label{sec:experiments}
\subsection{Generative Modeling}
\label{sec:genmodel}
We first consider the advantage of Accelerated-JKO on generative modeling task.
We apply the momentum-augmentation via A-JKO on JKO-iFlow which demonstrated an empirical success on generative modeling task \citep{xu2023normalizing}.
Both methods are trained with the same block architecture, the same number of blocks ($8$), and the same per-block training budget, ablating the direct benefit of the momentum-augmentation.
We evaluate on MNIST, CIFAR-10 and ImageNet-32, and report FID ($\downarrow$) as the mean and standard deviation over 5 runs. %

\begin{figure*}[t]
    
  \centering
  \begin{minipage}[c]{0.50\textwidth}
    \centering
    \resizebox{\linewidth}{!}{%
      \begin{tabular}{llccc}
        \toprule
        Dataset & Method & $\sum_k h_k$ & Final FID ($\downarrow$) & Relative \\
        \midrule
        \multirow{2}{*}{MNIST}
        & JKO-iFlow       & 6    & $2.63 \pm 0.06$ & --  \\
        & A-JKO-iFlow     & 6    & $\mathbf{2.59 \pm 0.08}$ & $-1.4\%$ \\
        \midrule
        \multirow{3}{*}{CIFAR-10}
        & JKO-iFlow       & 0.8  & $71.8 \pm 1.6$ & --  \\
        & Matched steps   & 1.61 & $56.8 \pm 0.5$ & $-20.9\%$ \\
        & A-JKO-iFlow     & 0.8  & $\mathbf{52.6 \pm 0.4}$ & $-26.8\%$ \\
        \midrule
        \multirow{3}{*}{ImageNet-32}
        & JKO-iFlow       & 0.4  & $79.2 \pm 0.4$ & --  \\
        & Matched steps   & 1.15 & $43.2 \pm 0.5$ & $-45.5\%$ \\
        & A-JKO-iFlow     & 0.4  & $\mathbf{38.1 \pm 1.6}$ & $-51.9\%$ \\
        \bottomrule
      \end{tabular}%
    }
  \end{minipage}%
  \hfill
  \begin{minipage}[c]{0.48\textwidth}
    \centering
    \includegraphics[width=\linewidth]{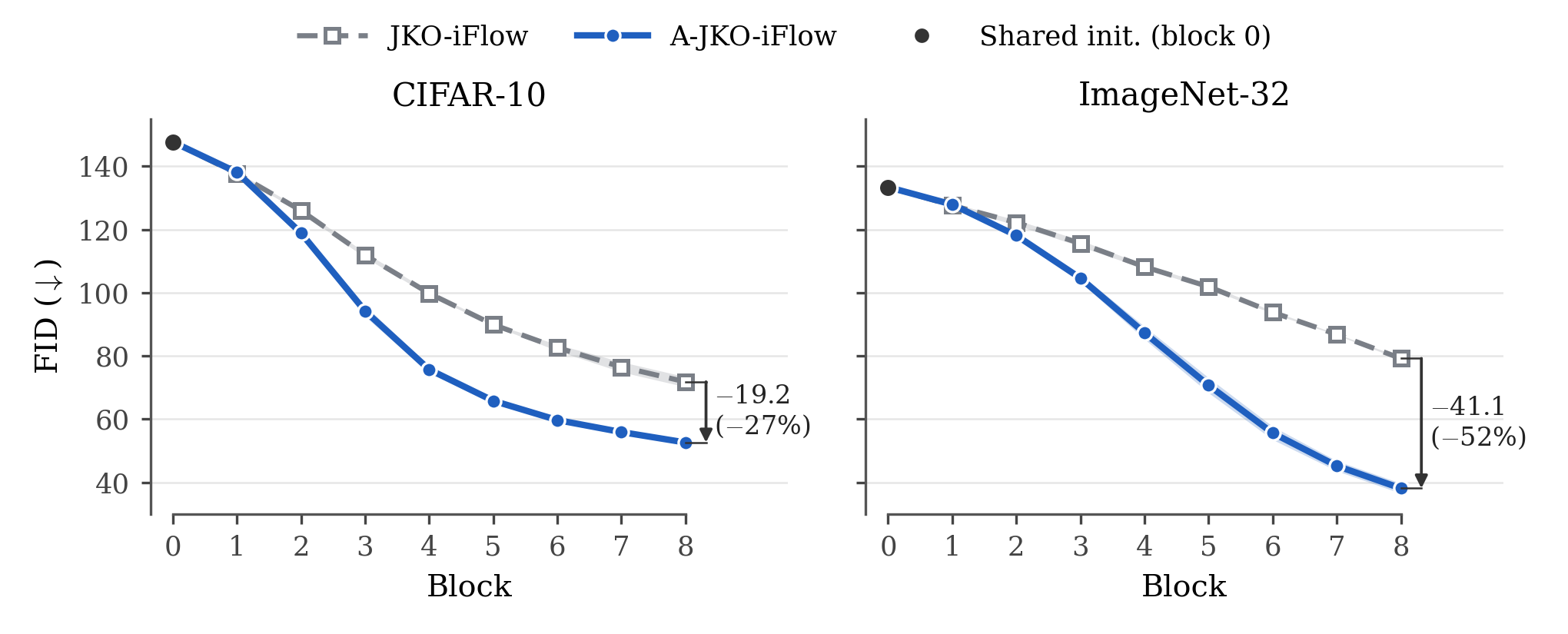}
  \end{minipage}

  \vspace{6pt}
  \caption{\textbf{Left:} Final FID ($\downarrow$, mean $\pm$ SD over 5 seeds) and relative change with respect to JKO-iFlow. Matched steps is JKO-iFlow with $h_1$ unchanged and $h_k/(1-\eta_k)$ from block 2, fixed in advance from the momentum weights (not run on MNIST). \textbf{Right:} Block-wise FID trajectories on CIFAR-10 and ImageNet-32 comparing JKO-iFlow and A-JKO-iFlow.}
  \label{fig:gen results}
\end{figure*}

The results are presented in Figure~\ref{fig:gen results}.
On MNIST, the two methods are statistically indistinguishable at the schedule of JKO-iFlow ($\sum_k h_k=6$).
Since this schedule already uses a large step per block, there is little left for momentum to add.
In contrast, on the more challenging datasets the momentum-augmentation yields a substantial improvement.
On CIFAR-10, A-JKO-iFlow reduces the final FID from $71.8$ to $52.6$ ($-26.8\%$), and on ImageNet-32 from $79.2$ to $38.1$ ($-51.9\%$).
In both cases the improvement is far larger than the run-to-run deviation and holds in all five seeds under a shared initialization.
To test whether the gain is merely an effective step-size increase, we compare with JKO-iFlow with matched steps and other hyperparameters modified accordingly, which uses $h_1$ unchanged and $h_k/(1-\eta_k)$ from block $2$.
Matched steps recovers most of the improvement ($56.8$ on CIFAR-10 and $43.2$ on ImageNet-32), confirming that momentum acts as a larger effective step per block.
However, A-JKO-iFlow still attains the lower final FID, and uniformly enlarging the step of JKO-iFlow without assessing the convergence may incur instability in the training.
Therefore, momentum-augmentation is a more stable and effective way to increase the effective step size, which is consistent with the theoretical analysis of the AIGF.

The block-wise trajectories in Figure~\ref{fig:gen results} further show where the improvement comes from.
Both methods start from the same initialization (block $0$) and are nearly identical after the first block, since block $1$ carries no momentum.
From the second block onwards, A-JKO-iFlow decreases the FID considerably faster.
The gap widens until block $7$ on ImageNet-32, whereas on CIFAR-10 it peaks around blocks $4$--$5$ and narrows slightly to $19.2$ at the final block.
Notably, A-JKO-iFlow reaches the final FID of JKO-iFlow after only $5$ of the $8$ blocks on both datasets, i.e., it attains the same sample quality with $37.5\%$ fewer blocks.

\begin{remark}[\textit{Momentum accelerates the block-wise transport}]
    The trajectories in Figure~\ref{fig:gen results} are consistent with the role of momentum as a mechanism that carries displacement across blocks.
    In JKO-iFlow, each block must realize its own proximal step from scratch, so the FID decreases at a rate limited by the per-block step size.
    In A-JKO-iFlow, the accumulated velocity lets later blocks continue the transport started by earlier ones, which results in a larger effective step per block.
    Unlike uniformly enlarging the step, this does not destabilize the first block.
    The matched-steps control also shows that this effect is not exclusive to momentum: on ImageNet-32 it is ahead of A-JKO-iFlow at blocks $3$--$5$ (e.g., $67.9$ vs $70.7$ at block $5$), and A-JKO-iFlow overtakes it only from block $6$ on.
    This suggests that the benefit of momentum is partly a larger effective step and partly a gain that persists at the final block.
    The gap opens only after the first block because block $1$ carries no momentum.
\end{remark}

\subsection{Synthetic Density Sampling}
\label{sec:synthetic}

\begin{table}[t]
\caption{The performance of A-JKO samplers compared to the JKO-IC and other fixed-edge optimization samplers on synthetic energy. JKO-IC represents the Importance Corrected JKO sampler. WFR-A-JKO is our learned generator; the particle rows are its network-free teachers, with and without the Fisher--Rao step. \colorbox{best}{\textbf{Bold}}: best overall; \colorbox{bestiter}{\underline{underline}}: best flow-iterative method.}
\label{tab:synthetic}
\centering
\scriptsize
\begin{tabular}{llcccccc}
\toprule
& & \multicolumn{2}{c}{DW-4} & \multicolumn{2}{c}{LJ-13} & \multicolumn{2}{c}{LJ-55} \\
\cmidrule(lr){3-4} \cmidrule(lr){5-6} \cmidrule(lr){7-8}
& Method & $E(\cdot)\mathcal W_2$ & $\mathcal W_2$ & $E(\cdot)\mathcal W_2$ & $\mathcal W_2$ & $E(\cdot)\mathcal W_2$ & $\mathcal W_2$ \\
\midrule
\multicolumn{2}{l}{\textcolor{gray}{MCMC (GT)$^\dagger$}} &
\textcolor{gray}{$0.10_{\pm 0.03}$} &
\textcolor{gray}{$0.31_{\pm 0.01}$} &
\textcolor{gray}{$0.35_{\pm 0.03}$} &
\textcolor{gray}{$1.57_{\pm 0.01}$} &
\textcolor{gray}{$0.57_{\pm 0.05}$} &
\textcolor{gray}{$3.85_{\pm 0.05}$} \\
\midrule
\multirow{2}{*}{\shortstack[l]{\textit{Particle}\\\textit{(teacher)}}}
& \textcolor{gray}{\quad A-JKO} & \textcolor{gray}{$0.33_{\pm 0.02}$} & \textcolor{gray}{$0.95_{\pm 0.03}$} & \textcolor{gray}{$1.80_{\pm 0.19}$} & \textcolor{gray}{$1.63_{\pm 0.01}$} & \textcolor{gray}{$6.97_{\pm 0.42}$} & \textcolor{gray}{$3.93_{\pm 0.01}$} \\
& \textcolor{gray}{WFR-A-JKO} & \textcolor{gray}{$0.11_{\pm 0.04}$} & \textcolor{gray}{$0.47_{\pm 0.01}$} & \textcolor{gray}{$1.06_{\pm 0.22}$} & \textcolor{gray}{$1.59_{\pm 0.00}$} & \textcolor{gray}{$6.66_{\pm 0.54}$} & \textcolor{gray}{$3.95_{\pm 0.01}$} \\
\midrule
\multirow{3}{*}{\shortstack[l]{\textit{JKO-}\\\textit{Iterative}}}& JKO-IC & $0.41_{\pm 0.05}$ & $1.46_{\pm 0.01}$ & $60.56_{\pm 30.44}$ & $3.96_{\pm1.28}$ & $4328.5_{\pm 912.47}$ & $78.0_{\pm{12.38}}$ \\
& A-JKO & $0.36_{\pm 0.04}$ & $0.97_{\pm 0.01}$ & $2.46_{\pm 0.29}$ & $1.63_{\pm 0.02}$ & $14.36_{\pm 6.33}$ & $3.97_{\pm 0.11}$ \\
& WFR-A-JKO & \cellcolor{best}$\underline{\textbf{0.11}}_{\pm 0.01}$ & \cellcolor{bestiter}$\underline{0.48}_{\pm 0.01}$ & \cellcolor{bestiter}$\underline{1.08}_{\pm 0.14}$ & \cellcolor{best}$\underline{\textbf{1.58}}_{\pm 0.00}$ & \cellcolor{best}$\underline{\textbf{9.39}}_{\pm 1.12}$ & \cellcolor{best}$\underline{\textbf{3.93}}_{\pm 0.01}$ \\
\midrule
\multirow{6}{*}{\shortstack[l]{\textit{Fixed-}\\\textit{Edge}}}
& PIS & $0.65_{\pm 0.25}$ & $0.68_{\pm 0.23}$ & $18.02_{\pm 1.12}$ & $1.93_{\pm 0.07}$ & $228.70_{\pm 131.27}$ & $4.79_{\pm 0.45}$ \\
& DDS & $0.90_{\pm 0.37}$ & $0.92_{\pm 0.11}$ & $24.61_{\pm 8.99}$ & $1.99_{\pm 0.13}$ & $173.09_{\pm 18.01}$ & $4.60_{\pm 0.09}$ \\
& iDEM & $0.55_{\pm 0.14}$ & $0.70_{\pm 0.06}$ & $30.78_{\pm 24.46}$ & $1.61_{\pm 0.01}$ & $93.53_{\pm 16.31}$ & $4.69_{\pm 1.52}$ \\
& AS & $0.55_{\pm 0.12}$ & $0.62_{\pm 0.06}$ & $2.40_{\pm 1.25}$ & $1.67_{\pm 0.01}$ & $30.83_{\pm 8.19}$ & $4.04_{\pm 0.05}$ \\
& ASBS & $0.20_{\pm 0.11}$ & $0.43_{\pm 0.05}$ & $1.99_{\pm 1.01}$ & $1.59_{\pm 0.03}$ & $28.10_{\pm 8.15}$ & $4.00_{\pm 0.03}$ \\
& FS & \cellcolor{best}$\textbf{0.11}_{\pm 0.04}$ & \cellcolor{best}$\textbf{0.36}_{\pm 0.03}$ & \cellcolor{best}$\textbf{0.97}_{\pm 0.53}$ & \cellcolor{best}$\textbf{1.58}_{\pm 0.01}$ & ${21.32}_{\pm 0.63}$ & $3.98_{\pm 0.01}$ \\
\bottomrule
\end{tabular}
\end{table}

We compare the result of the samplers with different class of sampling methods: JKO-iterative sampler and fixed-edge sampler.
The result is presented at table \ref{tab:synthetic}.
We first compare the performance on small distribution of DW-4 distribution.
Given relatively small dimensionality ($d=8$), the JKO-IC provides a sufficiently good proposal and as a result the energy-$\mathcal W_2$ is sufficiently low to $0.41$.
In contrast, it can be seen that the geometry is relatively poorly matched based on the $\mathcal W_2$ (geometric-$\mathcal W_2$ distance) which demonstrates the accelerated variants outperform the JKO-IC ($0.97$ and $0.48$ for A- and WFR-A-JKO versus $1.46$).
In the low dimensional case, the advantage of acceleration is not clearly visible in the energy-$\mathcal W_2$ of A-JKO ($0.36$) as a first-order convergence may demonstrate sufficient convergence with the rejection step and first-order proposal network, while WFR-A-JKO reaches $0.11$.

However, the high-dimensional densities such as Lennard-Jones, the dimension is higher ($d=39$, $d = 165$) which makes the tracking more complex.
Conventional JKO-IC method fails to track the target distribution and results in the high $\mathcal W_2$ distance of $3.96$ and energy $\mathcal W_2$ distance of $60.56$ on LJ-13.
In contrast, the accelerated JKO resolves this failure and demonstrates a better convergence such that the $\mathcal W_2$ improves to $1.63$ and $1.58$ for A- and WFR-A-JKO respectively.
This geometric $\mathcal W_2$ distance outperforms not only the JKO-IC in the JKO-iterative sampler, but also the PIS, DDS and AS ($1.93, 1.99$ and $1.67$).
Particularly, we find the energy-$\mathcal W_2$ distance has decreased to $4.1\%$ and $1.8\%$ ($2.46$ and $1.08$) of the JKO-IC's value.
Yet, a gap remains on energy-$\mathcal W_2$, where FS $(0.97)$ still outperforms both flow-iterative variants, and AS $(2.40)$ and ASBS $(1.99)$ still outperform A-JKO.

We further extend the experiment to higher dimensional sampling problem of LJ-55 density ($d = 165$). 
At this scale, the A-JKO and WFR-A-JKO samplers have achieved the energy-$\mathcal W_2$ of $14.36$ and $9.39$ respectively, which are better than any other sampler class.
In $\mathcal W_2$, WFR-A-JKO ($3.93$) and A-JKO ($3.97$) are better than or on par with the state of the art AS, ASBS and FS ($4.04, 4.00, 3.98$ respectively), while outperforming other fixed-edge samplers such as PIS, DDS and iDEM ($4.79, 4.60, 4.69$).
Therefore, we broaden the study of JKO-iterative sampler by demonstrating its potential competitiveness against the fixed-edge samplers.
\begin{remark}[\textit{Benefit of momentum at high-dimensional setting}]
    \label{remark:momentum highdim}
    Table~\ref{tab:synthetic} shows that the accelerated samplers become more competitive as the dimension grows.
    A-JKO is only marginally better than JKO-IC on energy-$\mathcal W_2$ on DW-4 ($d=8$), both variants surpass it by a large margin on LJ-13 ($d=39$), and both attain a better energy-$\mathcal W_2$ than all fixed-edge samplers on LJ-55 ($d=165$), with WFR-A-JKO the best of all samplers.
    We attribute this to momentum, which carries displacement across blocks so that no single velocity field must realize a large transport alone.
    On geometric $\mathcal W_2$, both variants outperform JKO-IC and are comparable to the strongest fixed-edge samplers on LJ-13 and LJ-55, but remain behind them on DW-4, likely because the finite-depth chain stops at a finite horizon and accumulates per-block errors.
\end{remark}
\section{Conclusion}        In this work, we propose the Accelerated-JKO (A-JKO)---a momentum-augmented JKO scheme that simulates the Wasserstein-AIGF at measure optimization perspective.
Under regular assupmtions, we show that A-JKO converges to the target AIGF which solves the variational problem on the probability space $\mathcal P_2$ with energy-dissipation inequality from the Hamiltonian perspective.
We further propose computational and machine-learning approaches to solve the A-JKO by solving the proximal step computationally or approximating the computational solution by neural network.
In generative modeling task, the performance of A-JKO based approach outperforms JKO based approach which further demonstrates the benefit on as the task becomes increasingly complex.
Furthermore, we validate the performance of A-JKO neural sampler which outperforms the JKO-based sampler and competitive to the frontier neural samplers on synthetic target densities such as DW-4, LJ-13/55.

\section*{Acknowledgement}
Sujong Lee is supported by the Nanyang President's Graduate Scholarship (NPGS) at the College of Computing and Data Science, Nanyang Technological University, Singapore.
This research is supported by the National Research Foundation, Singapore and the Ministry of Digital Development and Information under the AI Visiting Professorship Programme (award number AIVP-2024-004). Any opinions, findings and conclusions or recommendations expressed in this material are those of the author(s) and do not reflect the views of National Research Foundation, Singapore and the Ministry of Digital Development and Information.

\bibliographystyle{plainnat}   %
\bibliography{iclr2027_conference}

\appendix
\newpage
\startcontents[app]
\printcontents[app]{}{1}{\section*{Appendix Contents}}

\section{Preliminaries on Accelerated Information Gradient Flow}
\label{app:AIGF Prelim}
\subsection{Construction and Theoretical Results}
The Accelerated Information Gradient Flow (AIGF) in \citet{wang2022aigf} is constructed by adding a damping term $\alpha\Phi$ to the Hamiltonian flow such that it solves \begin{equation}
\label{eq:aigf}
\begin{cases}
\partial_t \rho_t - G(\rho_t)^{-1} \Phi_t = 0, \\
\partial_t \Phi_t + \alpha_t \Phi_t + \dfrac{1}{2} \dfrac{\delta}{\delta \rho_t} \left( \displaystyle\int \Phi_t G(\rho_t)^{-1} \Phi_t \, dx \right) + \dfrac{\delta E}{\delta \rho_t} = 0,
\end{cases}
\end{equation}
with initial values $\left.\rho_t\right|_{t=0} = \rho_0$ and $\left.\Phi_t\right|_{t=0} = 0$.
$G(\cdot)$ denotes the respective information metric such as Wasserstein metric $$    G^W(\rho)^{-1}\Phi = -\nabla \cdot (\rho \nabla \Phi),  \qquad \Phi \in T_\rho^*\mathcal{P}(\Omega)
$$ or Fisher Information metric
$$G^F(\rho)^{-1}\Phi = \rho \left(\Phi - \mathbb{E}_\rho[\Phi]\right), \qquad \Phi \in T_\rho^*\mathcal{P}(\Omega).$$
We specifically consider Wasserstein-AIGF, which its particle-form expression is given as \begin{equation}
\label{eq:W-AIGF-particle}
\begin{cases}
\dfrac{d}{dt} X_t = V_t, \\
\dfrac{d}{dt} V_t = -\alpha_t V_t - \nabla \left( \dfrac{\delta E}{\delta \rho_t} \right) (X_t).
\end{cases}
\end{equation}
The measure-level Euler-Lagrange form is Appendix A.3 of \citet{wang2022aigf}:
\begin{equation}
\frac{D^2}{Dt^2} \rho_t + \alpha_t \partial_t \rho_t + G^W(\rho_t)^{-1} \frac{\delta E}{\delta \rho_t} = 0.
\end{equation}
By substituting the first equation to the second equation at \eqref{eq:W-AIGF-particle}, we obtain \begin{equation}
    \ddot{X}_t = \dot{V}_t = -\alpha_t V_t - \nabla \frac{\delta E}{\delta \rho_t}(X_t) = -\alpha_t \dot{X}_t - \nabla \frac{\delta E}{\delta \rho_t}(X_t),
\end{equation}
which is the Nesterov ODE in mean-field perspective. Lastly, its respective velocity form with $\rho_0$ given and zero initial velocity field is given by \begin{equation}
    \label{eq:W-AIG velocity}
    \partial_t \rho_t + \nabla \cdot (\rho_t v_t) = 0, \qquad \partial_t v_t + (v_t \cdot \nabla) v_t = -\alpha_t v_t - \nabla W_{\rho_t}.
\end{equation}

Compared to the standard gradient flow in the functional space, the following theorem demonstrates an improved convergence of the AIGF for target densities with regularity:
\begin{theorem}
Suppose that $E(\rho)$ is $\beta$-strongly convex for $\beta > 0$. The solution $\rho_{t}$ to Wasserstein and Fisher-Rao AIGF with $\alpha_{t} = 2\sqrt{\beta}$ satisfies
\begin{equation}
E(\rho_t)-E(\rho^\ast) \le C_0\,e^{-\sqrt{\beta}\,t} = O\left(e^{-\sqrt{\beta}\,t}\right)
\end{equation}
If $E(\rho)$ is convex, then the solution $\rho_{t}$ to (F-AIG) or (W-AIG) with $\alpha_{t} = 3/t$ satisfies
\begin{equation}
E(\rho_t)-E(\rho^\ast) \le C_0'\,t^{-2} = O\left(t^{-2}\right)
\end{equation}
Here the constants $C_{0}, C'_{0}$ only depend on $\rho_{0}$.
\end{theorem}

Furthermore, define the Lyapunov function with respect to the Brenier map $T_t$ for the analysis as \begin{equation}
    \label{eq:AIGF Lyapunov}
    \mathcal{E}(t) = \frac{e^{\sqrt{\beta} t}}{2} \int \left\lVert -\sqrt{\beta}(T_{t}(x) - x) + \nabla \Phi_{t}(x) \right\rVert^{2} \rho_{t}(x) \, \rd x + e^{\sqrt{\beta} t} \left( E(\rho_{t}) - E(\rho^{\ast}) \right).
\end{equation}
which becomes the target of the analysis.
Then, the convergence rate of the Lyapunov function is then bounded by the proposition below:
\begin{proposition}
Suppose that $E(\rho)$ satisfies $\mathrm{Hess}(\beta)$ for $\beta > 0$. $\rho_{t}$ is the solution to (Wasserstein AIGF) with $\alpha_{t} = 2\sqrt{\beta}$. Then, $\mathcal{E}(t)$ defined in \eqref{eq:AIGF Lyapunov} satisfies $\dot{\mathcal{E}}(t) \le 0$. As a result,
\begin{equation}
E(\rho_t)-E(\rho^\ast) \le e^{-\sqrt{\beta}\,t}\,\mathcal{E}(t) \le e^{-\sqrt{\beta}\,t}\,\mathcal{E}(0) = O\left(e^{-\sqrt{\beta}\,t}\right)
\end{equation}
\end{proposition}

\begin{remark}[Geodesic convexity and $\mathrm{Hess}(\beta)$]
\label{rem:hess beta}
The convexity assumptions above refer to geodesic convexity under the metric of the corresponding AIGF, not to convexity along linear interpolations $(1-\theta)\rho^0 + \theta\rho^1$ (flat convexity).
Following \citet{wang2022aigf}, $E$ satisfies $\mathrm{Hess}(\beta)$ if its Riemannian Hessian with respect to $G$ is bounded below by $\beta$,
\[
    g_\rho\big(\mathrm{Hess}\,E(\rho)[\sigma], \sigma\big) \ge \beta\, g_\rho(\sigma, \sigma) \qquad \text{for all } \rho \text{ and } \sigma \in T_\rho\mathcal P,
\]
which, for smooth $E$, is the infinitesimal form of $\beta$-convexity of $E$ along the geodesics of $G$, i.e., the $\beta$-strong convexity assumed in the theorem.
In the Wasserstein case, writing $\sigma = -\nabla\cdot(\rho\nabla\Phi)$ and $E(\rho) = \int U\,\rd\rho + \on{Ent}(\rho)$, the Hessian reads \citep[Formula~15.7 and Example~15.9]{villani2009optimal}
\[
    g^W_\rho\big(\mathrm{Hess}\,E(\rho)[\sigma], \sigma\big) = \int \Big(\langle\nabla^2 U\,\nabla\Phi, \nabla\Phi\rangle + \lVert\nabla^2\Phi\rVert_F^2\Big)\,\rd\rho, \qquad g^W_\rho(\sigma, \sigma) = \int \lvert\nabla\Phi\rvert^2\,\rd\rho,
\]
so $\mathrm{Hess}(\beta)$ holds if and only if $U$ is $\beta$-strongly convex ($\nabla^2 U \succeq \beta I$ for $U \in C^2$), i.e., if and only if the target $\pi \propto e^{-U}$ is $\beta$-strongly log-concave.
\end{remark}

Refer to \citet{wang2022aigf} for the detailed proof of the theoretical results.

\subsection{Implementation}
The vanilla implementation of AIGF is achieved by discrete-time algorithm \citep{wang2022aigf}.
For canonical choice of the functional $E(\rho)$ as KL divergence, the particle system is simulated following the equation \begin{equation}
    \left\{
        \begin{aligned}
        \rd X_{t} &= V_{t} \, \rd t, \\
        \rd V_{t} &= -\alpha_{t} V_{t} \, \rd t - \nabla U(X_{t}) \, \rd t - \nabla \log \rho_{t}(X_{t}) \, \rd t.
        \end{aligned}
    \right.
\end{equation}
Its discretization is then obtained by
\begin{equation}
    \left\{
        \begin{aligned}
        X_{k+1}^{i} &= X_{k}^{i} + \sqrt{\tau_{k}} V_{k+1}^{i}, \\
        V_{k+1}^{i} &= \alpha_{k} V_{k}^{i} - \sqrt{\tau_{k}} (\nabla U(X_{k}^{i}) + \xi_{k}(X_{k}^{i})),
        \end{aligned}
    \right.
\end{equation}
For $\beta$-strongly convex $E(\rho)$, setting $\alpha_k = \tfrac{1-\sqrt{\beta\tau_k}}{1+\sqrt{\beta\tau_k}}$ and for unknown or convex $E(\rho)$, setting $\alpha_k = \tfrac{k-1}{k+2}$ admits the construction of AIGF discretization scheme.
$\xi_k$ is an approximation of $\nabla \log \rho_k(x)$ which is estimated by kernel density estimation.
Similar to our method, the adaptive restart is applied by considering \begin{equation}
    \varphi_k = -\sum_{i=1}^N \langle V_{k+1}^i, \nabla U(X_k^i) + \xi_k(X_k^i)\rangle,
\end{equation}
which is an discrete-time approximation of the
\begin{equation}
    -g_{\rho_{t}}^{W}\left( \partial_{t}\rho_{t}, G^{W}(\rho_{t})^{-1}\frac{\delta E}{\delta \rho_{t}} \right) = -\partial_{t} E(\rho_{t}).
\end{equation}
Following \citet{o2015adaptive}, the authors restart the algorithm when $\varphi_k < 0$ with initial values $X_0^i = X_k^i$ and $V_0^i = 0$ which keeps $\partial_t E(\rho_t)$ negative along the trajectory.

\section{Proofs}
\label{app:proof}
In this section, we present the theoretical analysis of the Accelerated JKO (A-JKO) scheme and prove its convergence to the Wasserstein Accelerated Information Gradient Flow (W-AIGF).

\paragraph{General notation.}
Throughout, $\lvert\cdot\rvert$ denotes the Euclidean norm on $\mathbb R^d$, and for a matrix $A\in\mathbb R^{d\times d}$,
\[
    \lVert A\rVert_{\mathrm{op}} := \sup_{\lvert e\rvert = 1}\lvert Ae\rvert
\]
denotes its operator norm, i.e.\ its largest singular value.
For a differentiable map $f:\mathbb R^d\rightarrow\mathbb R^d$, $Df(x)\in\mathbb R^{d\times d}$ denotes its Jacobian matrix, $(Df)_{ij} = \partial_j f_i$, and $\partial_e$ denotes the directional derivative along a unit vector $e$.
For fields depending on $(x, t)$, such as the test fields $\xi(x, t)$ and the limit velocity $v(x, t)$, $D_x$ denotes the Jacobian in the space variable $x$, and $D^2_{(x,t)}$ denotes the second derivative in $(x, t)$.
For scalar functions, $\nabla$ and $\nabla^2$ denote the gradient and the Hessian, and $\nabla\cdot$ denotes the divergence of a vector field.
We write $\operatorname{Lip}(f)$ for the Lipschitz constant of $f$ with respect to $\lvert\cdot\rvert$, and $\operatorname{Lip}(Df)$ for the Lipschitz constant of $Df$ with respect to $\lVert\cdot\rVert_{\mathrm{op}}$; for a $C^1$ map, $\operatorname{Lip}(f) = \sup_x\lVert Df(x)\rVert_{\mathrm{op}}$.
Finally, $\lVert\cdot\rVert_\rho := \lVert\cdot\rVert_{L^2(\rho;\mathbb R^d)}$, and
\[
    \mathfrak M_2(\rho) := \int\lvert x\rvert^2\,\mathrm d\rho(x)
\]
denotes the second moment of $\rho\in\mathcal P_2(\mathbb R^d)$.

\paragraph{Notation for the scheme.}
Let $t_k := \sum_{j<k}\tau_j$ with $t_K = T$, let $\bar\tau := \max_k\tau_k$, and recall $q_k = (1 + \alpha_k\tau_k)^{-1}$ and $s_k = q_k\tau_k^2$.
We represent the momentum by a velocity field $v_k$ on $\rho_k$ with $v_0 = 0$, and write
\[
    u_k := q_k\tau_k v_k, \qquad \mu_k := (\iota + u_k)_\#\rho_k, \qquad \nabla W_\rho := \nabla U + \nabla\log\rho = \nabla\frac{\delta E}{\delta\rho}.
\]
The optimal map of the proximal step is $T_k := T_{\mu_k\rightarrow\rho_{k+1}}$, and the backward optimal map is $S_k := T_{\rho_{k+1}\rightarrow\mu_k}$.
The forward map and the new velocity are defined by
\[
    M_k := T_k\circ(\iota + u_k), \qquad v_{k+1}\circ M_k := \frac{M_k - \iota}{\tau_k},
\]
where $v_{k+1}$ is well defined by Proposition~\ref{prop:a-jko well-posed}.
In the notation of the main text, $u_k = \eta_k D^{(k)}$, $v_k = D^{(k)}/\tau_{k-1}$ and $D^{(k+1)} = \iota - M_k^{-1} = \tau_k v_{k+1}$, where the superscript distinguishes the displacement $D^{(k)}$ from the Jacobian $D$.
The forward map pushes $\rho_k$ to $\rho_{k+1}$, but in general it is not the optimal map $T_{\rho_k\rightarrow\rho_{k+1}}$.

\subsection{Assumptions}
Assume the following for the proof.
\begin{assumption}[Target Regularity]
    \label{assumption:target}
    The target density $\exp(-U)$ satisfies the following regularity:
    $U\in C^1(\mathbb R^d)$; $\nabla U$ is $L_{U}$-Lipschitz; $U$ is $\lambda$-convex for some constant $\lambda\in\mathbb R$; $Z := \int\exp(-U)\,\mathrm dx < \infty$.
    We denote $\lambda^- := \min(\lambda, 0)$.
\end{assumption}
\begin{assumption}[Schedules]
    \label{assumption:schedules}
    Let $\alpha_k = \alpha(t_k)$ for a continuous function $\alpha:[0,T]\rightarrow[0,\alpha_{\max}]$.
    The steps are small enough such that $1 + \lambda^- s_k\ge\frac12$ and $\lvert\lambda^-\rvert\tau_k^2\le\frac12$; moreover, $\bar\tau\le 1$ and $\alpha_{\max}\bar\tau\le 1$.
\end{assumption}
\begin{assumption}[Initialization]
    \label{assumption:init}
    The initial density is well defined, i.e.\ $\rho_0\in\mathcal P_2^{\mathrm{ac}}(\mathbb R^d)$ with finite entropy.
    Additionally, $\rho_0 > 0$ a.e.\ with $\log\rho_0\in W^{1,1}_{\mathrm{loc}}(\mathbb R^d)$, and there are $a_0, b_0\ge 0$ such that $\lvert\nabla\log\rho_0(x)\rvert\le a_0 + b_0\lvert x\rvert$ for a.e.\ $x$.
\end{assumption}
\begin{assumption}[No Folding]
    \label{assumption:no folding}
    $v_k$ has a Lipschitz version with $q_k\tau_k\operatorname{Lip}(v_k)\le\frac12$.
    Then $\iota + u_k$ is injective with Jacobian determinant in $[2^{-d}, (3/2)^d]$ a.e., so $\mu_k\in\mathcal P_2^{\mathrm{ac}}(\mathbb R^d)$ with $\operatorname{Ent}(\mu_k)\le\operatorname{Ent}(\rho_k) + d\log 2$.
\end{assumption}
\begin{assumption}[Velocity Regularity]
    \label{assumption:velocity_regularity}
    There are constants $L, L_2\ge 0$, independent of $k$ and $\bar\tau$, such that every $v_k$ has a representative in $C^{1,1}(\mathbb R^d;\mathbb R^d)$ with
    \begin{equation}
        \sup_k\operatorname{Lip}(v_k)\le L, \qquad \sup_k\operatorname{Lip}(Dv_k)\le L_2, \qquad \bar\tau L\le\frac12.
    \end{equation}
\end{assumption}
Since $q_k\le 1$, Assumption~\ref{assumption:velocity_regularity} implies $q_k\tau_k\operatorname{Lip}(v_k)\le\bar\tau L\le\frac12$, which is the hypothesis of Assumption~\ref{assumption:no folding}.

\begin{assumption}[Vanishing Transport Defect]
    \label{assumption:bounded residual}
    The transport defects
    \begin{equation}
        \label{eq:transport defect}
        \zeta_k := \frac{\lVert M_k - \iota\rVert_{\rho_k}^2 - \mathcal W_2^2(\rho_k, \rho_{k+1})}{2\tau_k^2}
    \end{equation}
    satisfy $\sum_{k<K}\zeta_k\le\delta_0(\bar\tau)$, with $\delta_0(\bar\tau)\rightarrow 0$ as $\bar\tau\rightarrow 0$.
\end{assumption}

While the Assumption~\ref{assumption:target} states that $\nabla U$ to be Lipschitz, the synthetic target densities we have evaluated does not satisfy the condition.
Similarly \citet{blessing2025underdamped} and \citet{blessing2026bridge} applies the underdamped diffusion on the non-log-concave target which demonstrates an empirical success.
We leave the analysis of the AIGF on non-log-concave target for future work with potential relationship with the recent works on non-log-concave sampling \citep{chen2022nonlogconcave, chewi2026non-log-concave, yang2026nonlogconcave}.

Since $(\iota, M_k)_\#\rho_k$ is a coupling of $\rho_k$ and $\rho_{k+1}$, we have $\zeta_k\ge 0$, with equality if and only if $M_k = T_{\rho_k\rightarrow\rho_{k+1}}$ $\rho_k$-a.e., i.e.\ if and only if the forward map is optimal.
In particular, $\zeta_k = 0$ when $d = 1$, where $M_k$ is a composition of two nondecreasing maps.
No assumption on a residual of the single-step form is needed, since Proposition~\ref{prop:a-jko well-posed} shows that this identity holds exactly for A-JKO.

\subsection{Definitions of W-AIGF Solution}
We show that the key reformulation sits on the fact that the first-order optimality condition of the proximal step provides the semi-implicit Euler discretization of AIGF.
In the proof, we specifically focus on the Wasserstein Accelerated Information Gradient Flow (W-AIG Flow) defined with respect to the Wasserstein metric $G^W(\rho)^{-1}\Phi = -\nabla\cdot(\rho\nabla\Phi)$ as
\begin{equation}
    \label{eq:W-AIG Flow}
    \partial_t\rho_t + \nabla\cdot(\rho_t\nabla\Phi_t) = 0, \qquad \partial_t\Phi_t + \alpha_t\Phi_t + \frac12\lvert\nabla\Phi_t\rvert^2 + \frac{\delta E}{\delta\rho_t} = 0.
\end{equation}

We define the weak solution of the Wasserstein-AIGF, which is the main target of study in our work.
\begin{definition}[Weak solution of the W-AIG flow--velocity form]
\label{def:weak-sol}
A pair $(\rho, v)$ is a weak solution of \eqref{eq:W-AIG velocity} with data $(\rho_0, 0)$ if:
\begin{enumerate}
    \item[\textbf{(a)}] \textbf{Regularity.} $t\mapsto\rho_t$ is continuous into $(\mathcal P_2(\mathbb R^d), \mathcal W_2)$ with $\sup_{t\in[0,T]}\mathfrak M_2(\rho_t) < \infty$; $v\in C(\mathbb R^d\times[0,T];\mathbb R^d)$ with $\operatorname{Lip}(v(\cdot,t))\le L$ and $\lvert v(x,t)\rvert\le C(1 + \lvert x\rvert)$ for all $t$ and some $C\ge 0$; and $v(\cdot,0)\equiv 0$.
    \item[\textbf{(b)}] \textbf{Continuity equation.} \label{eq:continuity} For all $\varphi\in C_c^\infty(\mathbb R^d\times[0,T))$,
    \begin{equation}
    \label{eq:weak velocity form continuity}
    \int_0^T\!\!\int\bigl[\partial_t\varphi + \langle\nabla\varphi, v_t\rangle\bigr]\,\mathrm d\rho_t\,\mathrm dt + \int\varphi(\cdot,0)\,\mathrm d\rho_0 = 0.
    \end{equation}
    \item[\textbf{(c)}] \textbf{Momentum equation.} \label{eq:momentum} For all $\xi\in C_c^\infty(\mathbb R^d\times[0,T);\mathbb R^d)$,
    \begin{equation}
    \label{eq:weak velocity form momentum}
    \int_0^T\!\!\int\bigl[\langle\partial_t\xi, v_t\rangle + \langle(D_x\xi)v_t, v_t\rangle - \alpha_t\langle\xi, v_t\rangle - \langle\xi,\nabla U\rangle + \nabla\cdot\xi\bigr]\,\mathrm d\rho_t\,\mathrm dt = 0.
    \end{equation}
\end{enumerate}

Clauses (b) and (c) are the weak forms of the two equations in~\eqref{eq:W-AIG velocity}, and (a) gives $\sup_t\lVert v_t\rVert_{L^2(\rho_t)} < \infty$, so that the integrals in (b) and (c) are finite.

\end{definition}

The velocity form weak solution is represented with respect to the continuity equation that the velocity field $v$ is a velocity field that transports $\rho_t$.

\begin{definition}[Weak solution of the W-AIG flow]
    \label{def:weak-sol-waig-flow}
    A pair $(\rho,\Phi)$ is a weak solution of~\eqref{eq:aigf} with data $(\rho_0, \Phi_0 = 0)$ if $\Phi(\cdot,t)\in C^{1,1}_{\mathrm{loc}}(\mathbb R^d)$ with $\nabla\Phi$ Lipschitz in $x$ uniformly in $t$ and of linear growth, with normalization $\Phi(0,t) = 0$ and $\Phi(\cdot,0)\equiv 0$, and $(\rho,\nabla\Phi)$ is a weak solution in the sense of Definition~\ref{def:weak-sol}.

    We say that the second equation holds pointwise up to gauge if there is an absolutely continuous $g:[0,T]\rightarrow\mathbb R$ with $g(0) = 0$ such that $[\Phi] := \Phi - g$ satisfies
    \begin{equation}
        \label{eq:weak-sol-waig-flow}
        \partial_t[\Phi] + \alpha_t[\Phi] + \frac12\lvert\nabla[\Phi]\rvert^2 + \frac{\delta E}{\delta\rho_t} = 0 \qquad \text{a.e. on } \mathbb R^d\times(0,T),
    \end{equation}
    with $\frac{\delta E}{\delta\rho_t} = U + \log\rho_t + \text{const}$.
\end{definition}

\subsection{One-step Score Regularization}
Here, we show that a single transport step preserves the regularity of the score.
\begin{lemma}
    \label{lem:score regularization}
    Let $\rho\in\mathcal P_2^{\mathrm{ac}}(\mathbb R^d)$ with $\rho > 0$ a.e., $\log\rho\in W^{1,1}_{\mathrm{loc}}(\mathbb R^d)$, and $\lvert\nabla\log\rho(x)\rvert\le a + b\lvert x\rvert$ for a.e.\ $x$.
    Let $v\in C^{1,1}(\mathbb R^d;\mathbb R^d)$ with $\operatorname{Lip}(v)\le L$, $\operatorname{Lip}(Dv)\le L_2$, and $\tau L\le\frac12$.
    Put $S := \iota - \tau v$, $M := S^{-1}$ and $\rho_{k+1} := M_\#\rho$.
    Then:
    \begin{enumerate}
        \item $S$ and $M$ are bi-Lipschitz with $\operatorname{Lip}(S)\le 1 + \tau L$ and $\operatorname{Lip}(M)\le(1 - \tau L)^{-1}$, the Jacobian matrix $DS = I - \tau Dv$ of $S$ satisfies $\det DS\in[(1 - \tau L)^d, (1 + \tau L)^d]$, and
        \[
            \rho_{k+1}(y) = \rho(S(y))\det DS(y) \qquad \text{for a.e. } y.
        \]
        \item $\rho_{k+1} > 0$ a.e., $\log\rho_{k+1}\in W^{1,1}_{\mathrm{loc}}(\mathbb R^d)$, and for a.e.\ $y$
        \[
            \nabla\log\rho_{k+1}(y) = DS(y)^\top\nabla\log\rho(S(y)) + \nabla[\log\det DS](y),
        \]
        where $\nabla[\log\det DS]$ is the gradient of the scalar function $y\mapsto\log\det DS(y)$ and satisfies $\lvert\nabla[\log\det DS](y)\rvert\le 2d\tau L_2$.
        \item $\lvert\nabla\log\rho_{k+1}(y)\rvert\le a^+ + b^+\lvert y\rvert$ for a.e.\ $y$, with
        \[
            a^+ := (1 + \tau L)\bigl(a + \tau b\lvert v(0)\rvert\bigr) + 2d\tau L_2, \qquad b^+ := (1 + \tau L)^2 b.
        \]
        Consequently, $\log\rho_{k+1}, \rho_{k+1}\in W^{1,\infty}_{\mathrm{loc}}(\mathbb R^d)$, and $\nabla\log\rho_{k+1}\in L^2(\rho_{k+1})$ whenever $\rho_{k+1}\in\mathcal P_2$.
    \end{enumerate}
\end{lemma}
\begin{proof}
    (1) Since
    \[
        (1 - \tau L)\lvert y - y'\rvert\le\lvert S(y) - S(y')\rvert\le(1 + \tau L)\lvert y - y'\rvert,
    \]
    $S$ is injective and Lipschitz.
    The image is all of $\mathbb R^d$ because, for every $z$, the map $y\mapsto z + \tau v(y)$ is a contraction whose fixed point $y = M(z)$ solves $S(y) = z$.
    The change of variables formula for bi-Lipschitz maps gives the density of $M_\#\rho$.
    Since $\lVert Dv(y)\rVert_{\mathrm{op}}\le\operatorname{Lip}(v)\le L$, the Jacobian $DS = I - \tau Dv$ satisfies $\lVert\tau Dv\rVert_{\mathrm{op}}\le\tau L\le\frac12$, so the singular values of $DS$ lie in $[1 - \tau L, 1 + \tau L]$, which gives the determinant bounds.

    (2) Since $S$ is bi-Lipschitz, $\{\rho_{k+1} = 0\} = S^{-1}(\{\rho = 0\})$ is Lebesgue null.
    For the second summand, the map
    \[
        y\mapsto DS(y) = I - \tau Dv(y)
    \]
    is $\tau L_2$-Lipschitz with values in the compact convex set $\mathcal K := \{X : \lVert X - I\rVert_{\mathrm{op}}\le\frac12\}$, on which the log-determinant is smooth with
    \[
        \mathrm d(\log\det)_X[Y] = \operatorname{tr}(X^{-1}Y), \qquad \lvert\operatorname{tr}(X^{-1}Y)\rvert\le d\lVert X^{-1}\rVert_{\mathrm{op}}\lVert Y\rVert_{\mathrm{op}}\le 2d\lVert Y\rVert_{\mathrm{op}}.
    \]
    Hence, $\log\det DS$ is Lipschitz and, at every point where $Dv$ is differentiable, we have for every unit vector $e$
    \[
        \partial_e\log\det DS(y) = -\tau\operatorname{tr}\bigl(DS(y)^{-1}\partial_e Dv(y)\bigr),
    \]
    which gives
    \[
        \lvert\partial_e\log\det DS(y)\rvert\le 2d\tau\lVert\partial_e Dv(y)\rVert_{\mathrm{op}}\le 2d\tau L_2.
    \]
    The first summand is regular because $\log\rho\in W^{1,1}_{\mathrm{loc}}$ and $S$ bi-Lipschitz imply that $\log\rho\circ S\in W^{1,1}_{\mathrm{loc}}$ with the chain rule
    \[
        \nabla(\log\rho\circ S) = DS^\top(\nabla\log\rho\circ S) \qquad \text{a.e.}
    \]
    Adding the two summands of $\log\rho_{k+1} = \log\rho\circ S + \log\det DS$ gives the formula.

    (3) We have
    \[
        \lVert DS(y)^\top\rVert_{\mathrm{op}}\le 1 + \tau L, \qquad \lvert S(y)\rvert\le\lvert y\rvert + \tau\lvert v(y)\rvert\le(1 + \tau L)\lvert y\rvert + \tau\lvert v(0)\rvert.
    \]
    Inserting this into the formula obtained in (2), we have
    \[
        \lvert\nabla\log\rho_{k+1}(y)\rvert\le(1 + \tau L)\bigl(a + b\lvert S(y)\rvert\bigr) + 2d\tau L_2\le a^+ + b^+\lvert y\rvert.
    \]
    Hence, $\nabla\log\rho_{k+1}\in L^\infty_{\mathrm{loc}}$, i.e.\ $\log\rho_{k+1}\in W^{1,\infty}_{\mathrm{loc}}$ is locally Lipschitz.
    Then $\rho_{k+1} = \exp(\log\rho_{k+1})$ is also locally Lipschitz, with $\nabla\rho_{k+1} = \rho_{k+1}\nabla\log\rho_{k+1}$.
    Finally,
    \[
        \int\lvert\nabla\log\rho_{k+1}\rvert^2\,\mathrm d\rho_{k+1}\le\int\bigl(a^+ + b^+\lvert y\rvert\bigr)^2\,\mathrm d\rho_{k+1}\le 2(a^+)^2 + 2(b^+)^2\mathfrak M_2(\rho_{k+1}) < \infty.
    \]
\end{proof}

\begin{corollary}
    \label{cor:score regularization}
    Let Assumptions~\ref{assumption:target}--\ref{assumption:velocity_regularity} hold, and let $(\rho_k)_{k\le K}$ be the A-JKO chain with
    \[
        \mathfrak M_2(\rho_k)^{1/2}\le\mathfrak M_2(\rho_0)^{1/2} + C_0T, \qquad \lVert v_k\rVert_{\rho_k}\le C_0 \qquad \text{for all } k\le K,
    \]
    as provided by Corollary~\ref{cor:energy_bound}.
    Then every $\rho_k$ satisfies $\rho_k > 0$ a.e., $\rho_k\in W^{1,\infty}_{\mathrm{loc}}(\mathbb R^d)$, and
    \[
        \lvert\nabla\log\rho_k(x)\rvert\le a_k + b_k\lvert x\rvert, \qquad b_k\le e^{2Lt_k}b_0, \qquad a_k\le e^{Lt_k}\Bigl(a_0 + t_k\bigl(e^{2LT}b_0A + 2dL_2\bigr)\Bigr),
    \]
    where $A := C_0 + L\bigl(\mathfrak M_2(\rho_0)^{1/2} + C_0T\bigr)$ bounds $\lvert v_k(0)\rvert$ for all $k$.
    Consequently, there is a constant $C_W$, independent of $k$ and $\bar\tau$, with
    \[
        \lvert\nabla W_{\rho_k}(x)\rvert\le C_W(1 + \lvert x\rvert) \quad \text{for a.e. } x, \qquad \lVert\nabla W_{\rho_k}\rVert_{L^2(\rho_k)}\le C_W\bigl(1 + \mathfrak M_2(\rho_k)^{1/2}\bigr)\le C_W',
    \]
    where $C_W' := C_W\bigl(1 + \mathfrak M_2(\rho_0)^{1/2} + C_0T\bigr)$.
\end{corollary}
\begin{proof}
    For every $x$, $\lvert v_k(0)\rvert\le\lvert v_k(x)\rvert + L\lvert x\rvert$.
    Taking the $L^2(\rho_k)$-norm of both sides, we have
    \[
        \lvert v_k(0)\rvert\le\lVert v_k\rVert_{\rho_k} + L\,\mathfrak M_2(\rho_k)^{1/2}\le A.
    \]
    Let $v_{k+1}$ denote its $C^{1,1}$ representative and put $S := \iota - \tau_k v_{k+1}$, which is bi-Lipschitz by Lemma~\ref{lem:score regularization}.
    By Proposition~\ref{prop:a-jko well-posed}(3), $S = M_k^{-1}$ $\rho_{k+1}$-a.e.; hence $S_\#\rho_{k+1} = \rho_k$, i.e.\ $\rho_{k+1} = (S^{-1})_\#\rho_k$, and $M_k = S^{-1}$ $\rho_k$-a.e.
    From now on, we use the bi-Lipschitz map $S^{-1}$ as the representative of $M_k$.
    Applying Lemma~\ref{lem:score regularization} with $(\rho, v, \tau) = (\rho_k, v_{k+1}, \tau_k)$, the recursion becomes
    \[
        a_{k+1} = (1 + \tau_k L)(a_k + \tau_k b_k A) + 2d\tau_k L_2, \qquad b_{k+1} = (1 + \tau_k L)^2 b_k,
    \]
    starting from Assumption~\ref{assumption:init}.
    This is solved by the discrete Gr\"onwall inequality.
    The bound on $\nabla W_{\rho_k}$ further uses $\lvert\nabla U(x)\rvert\le\lvert\nabla U(0)\rvert + L_{U}\lvert x\rvert$, and the $L^2$ bound follows from Minkowski's inequality and the moment bound.
\end{proof}

\begin{remark}[\textit{Dimension dependence of the constants}] Theorem \ref{thm:convergence} that will be provided later is a consistency statement for fixed $d$ as $\bar\tau\to0$; it claims neither a dimension-free constant nor a rate. The constants of Corollaries \ref{cor:score regularization} and \ref{cor:energy_bound} depend on $d$ in two ways. Explicitly, $a_k$ contains the term $2dL_2t_k$, which comes from the bound $\lvert\operatorname{tr}(X^{-1}Y)\rvert\le d\,\lVert X^{-1}\rVert_{\mathrm{op}}\lVert Y\rVert_{\mathrm{op}}$ in Lemma \ref{lem:score regularization}(2); it is linear in $d$, whereas $b_k\le e^{2Lt_k}b_0$ is dimension-free. Using instead $\lvert\operatorname{tr}(X^{-1}Y)\rvert\le\lVert X^{-1}\rVert_{\mathrm{op}}\lVert Y\rVert_*$ with the nuclear norm, $d$ can be replaced by the rank of $\partial_eDv_k$, or equivalently by the Lipschitz constant $L_2^*$ of $Dv_k$ in the nuclear norm; since $L_2\le L_2^*\le dL_2$, this shows that the factor $d$ is a worst-case bound rather than a structural one, but it does not remove the dependence in general. Implicitly, the constants $L$, $L_2$, $L_{U}$, $a_0$, $b_0$, $E(\rho_0)$ and $M_2(\rho_0)$ are treated as given and may grow with $d$; for instance $M_2(\rho_0)^{1/2}\sim\sigma_0\sqrt d$ for $\rho_0=\mathcal N(0,\sigma_0^2I)$. The factors $2^{\pm d}$ in Assumption \ref{assumption:no folding} and $e^{\pm dLT}$ in Theorem \ref{thm:convergence}(3) enter only qualitative statements (absolute continuity and local integrability of $\log\rho_t$), not the energy estimate~\eqref{eq:energy_bound}. We therefore do not use the theory to quantify the behavior at $d=39$ and $d=165$; the high-dimensional results in Section~\ref{sec:experiments} are empirical.
\end{remark}

\subsection{Well-posedness of a Single A-JKO Step}
We first establish the well-posedness of a single A-JKO step and its first-order optimality condition.

\begin{proposition}[Well-posedness of Single A-JKO Step]
    \label{prop:a-jko well-posed}
    Let Assumptions~\ref{assumption:target}--\ref{assumption:velocity_regularity} hold, and let $\rho_k\in\mathcal P_2^{\mathrm{ac}}(\mathbb R^d)$ with $\operatorname{Ent}(\rho_k) < \infty$, so that $\mu_k\in\mathcal P_2^{\mathrm{ac}}(\mathbb R^d)$ by Assumption~\ref{assumption:no folding}.
    Then, the following statements hold:
    \begin{enumerate}
        \item The proximal problem~\eqref{eq:main proximal}'s equivalent formulation is the minimization of
        \[
            J_A(\rho) := E(\rho) + \frac{1}{2s_k}\mathcal W_2^2(\mu_k, \rho)
        \]
        over $\mathcal P_2(\mathbb R^d)$, and admits a unique minimizer $\rho_{k+1}$, which is absolutely continuous with finite entropy.
        \item $\rho_{k+1}\in W^{1,1}_{\mathrm{loc}}(\mathbb R^d)$, i.e.\ $\rho_{k+1}$ is weakly differentiable with locally integrable gradient, and $\nabla W_{\rho_{k+1}}\in L^2(\rho_{k+1};\mathbb R^d)$.
        Moreover, the backward optimal map $S_k = T_{\rho_{k+1}\rightarrow\mu_k}$ satisfies
        \begin{equation}
            \label{eq:backward optimality}
            S_k = \iota + s_k\nabla W_{\rho_{k+1}} \qquad \rho_{k+1}\text{-a.e.}
        \end{equation}
        \item The forward map $M_k = T_k\circ(\iota + u_k)$ satisfies the single-step identity with zero residual,
        \begin{equation}
            \label{eq:forward optimality}
            M_k = \iota + u_k - s_k\nabla W_{\rho_{k+1}}\circ M_k \qquad \rho_k\text{-a.e.}
        \end{equation}
        Moreover, $M_k$ is invertible with $M_k^{-1} = (\iota + u_k)^{-1}\circ S_k$ $\rho_{k+1}$-a.e., and the velocity $v_{k+1}$ defined by $v_{k+1}\circ M_k = (M_k - \iota)/\tau_k$ is well defined $\rho_{k+1}$-a.e., with
        \[
            M_k^{-1} = \iota - \tau_k v_{k+1} \quad \rho_{k+1}\text{-a.e.}, \qquad \lVert v_{k+1}\rVert_{\rho_{k+1}} = \frac{\lVert M_k - \iota\rVert_{\rho_k}}{\tau_k}.
        \]
    \end{enumerate}
\end{proposition}
\begin{proof}
    \textbf{Existence.} Let $E(\rho) := \int U\,\mathrm d\rho + \operatorname{Ent}(\rho)$ if $\rho$ is absolutely continuous and $E(\rho) := \infty$ otherwise, so that $E(\rho) = \operatorname{KL}(\rho\,\Vert\,\pi) - \log Z$ with $\pi := e^{-U}/Z$.
    By Assumption~\ref{assumption:target}, $\nabla U$ is $L_{U}$-Lipschitz, which gives
    \[
        \lvert U(x)\rvert\le\lvert U(0)\rvert + \lvert\nabla U(0)\rvert\lvert x\rvert + \frac{L_{U}}{2}\lvert x\rvert^2,
    \]
    so $\int U\,\mathrm d\rho$ is finite on $\mathcal P_2$ and $E(\rho)\ge-\log Z$.
    Consider a minimizing sequence $(\rho^n)$. Its Wasserstein distance to $\mu_k$ is bounded,
    \[
        \mathcal W_2^2(\mu_k, \rho^n)\le 2s_k\bigl(J_A(\rho^n) + \log Z\bigr),
    \]
    which gives the bounded second moments
    \[
        \mathfrak M_2(\rho^n)\le 2\mathfrak M_2(\mu_k) + 2\mathcal W_2^2(\mu_k, \rho^n).
    \]
    The sequence is therefore tight, and a subsequence converges narrowly to some $\rho^\ast$ with
    \[
        \mathfrak M_2(\rho^\ast)\le\liminf_n\mathfrak M_2(\rho^n) < \infty \qquad \text{(Fatou's lemma, \citep{rudin1974rca})}.
    \]
    Narrow lower semicontinuity of $\rho\mapsto \mathcal W_2^2(\mu_k, \rho)$ and $\rho\mapsto\operatorname{KL}(\rho\,\Vert\,\pi)$ \citep[Proposition~7.1.3 and Lemma~9.4.3]{ambrosio2008gradient} gives
    \[
        J_A(\rho^\ast)\le\liminf_n J_A(\rho^n) = \inf J_A.
    \]
    In particular $\operatorname{KL}(\rho^\ast\,\Vert\,\pi) < \infty$, so $\rho^\ast$ is absolutely continuous and
    \[
        \operatorname{Ent}(\rho^\ast) = \operatorname{KL}(\rho^\ast\,\Vert\,\pi) - \log Z - \int U\,\mathrm d\rho^\ast < \infty.
    \]

    \textbf{Uniqueness.} Let $\rho^0, \rho^1\in\mathcal P_2(\mathbb R^d)$ with $J_A(\rho^0), J_A(\rho^1) < \infty$, and let $T^0 = \nabla\phi_0$ and $T^1 = \nabla\phi_1$ be the Brenier maps from $\mu_k$ to $\rho^0$ and $\rho^1$, with $\phi_0, \phi_1$ convex; they exist because $\mu_k$ is absolutely continuous.
    For $\theta\in[0,1]$, put
    \[
        T^\theta := (1 - \theta)T^0 + \theta T^1 = \nabla\bigl((1 - \theta)\phi_0 + \theta\phi_1\bigr), \qquad \rho^\theta := T^\theta_\#\mu_k.
    \]
    Being the gradient of a convex function, $T^\theta$ is the Brenier map from $\mu_k$ to $\rho^\theta$ \citep[Theorem~6.2.4]{ambrosio2008gradient}.
    Hence the metric term is an exact quadratic function along this curve: the identity $\lVert(1 - \theta)a_0 + \theta a_1\rVert^2 = (1 - \theta)\lVert a_0\rVert^2 + \theta\lVert a_1\rVert^2 - \theta(1 - \theta)\lVert a_1 - a_0\rVert^2$ in $L^2(\mu_k;\mathbb R^d)$ with $a_i := T^i - \iota$ gives
    \[
        \mathcal W_2^2(\mu_k, \rho^\theta) = (1 - \theta)\mathcal W_2^2(\mu_k, \rho^0) + \theta \mathcal W_2^2(\mu_k, \rho^1) - \theta(1 - \theta)\lVert T^1 - T^0\rVert_{\mu_k}^2.
    \]
    The curve $(\rho^\theta)_{\theta\in[0,1]}$ is a generalized geodesic with base $\mu_k$.
    Integrating the pointwise $\lambda$-convexity
    \[
        U\bigl((1 - \theta)x + \theta y\bigr)\le(1 - \theta)U(x) + \theta U(y) -\frac{\lambda}{2}\theta(1 - \theta)\lvert x - y\rvert^2
    \]
    at $(x, y) = (T^0(z), T^1(z))$ against $\mu_k(\mathrm dz)$ gives
    \[
        \int U\,\mathrm d\rho^\theta\le(1 - \theta)\int U\,\mathrm d\rho^0 + \theta\int U\,\mathrm d\rho^1 - \frac{\lambda}{2}\theta(1 - \theta)\lVert T^1 - T^0\rVert_{\mu_k}^2,
    \]
    and the entropy is convex along generalized geodesics with absolutely continuous base \citep[Proposition~9.3.9]{ambrosio2008gradient}.
    Since $\lambda\ge\lambda^-$, we obtain
    \begin{equation}
        \label{eq:A-convexity}
        J_A(\rho^\theta)\le(1 - \theta)J_A(\rho^0) + \theta J_A(\rho^1) - \frac{1 + \lambda^- s_k}{2s_k}\,\theta(1 - \theta)\,\lVert T^1 - T^0\rVert_{\mu_k}^2.
    \end{equation}
    If $J_A(\rho^0) = J_A(\rho^1) = \min J_A$, then~\eqref{eq:A-convexity} at $\theta = \frac12$, together with $J_A(\rho^{1/2})\ge\min J_A$ and $1 + \lambda^- s_k\ge\frac12 > 0$ (Assumption~\ref{assumption:schedules}), forces $\lVert T^1 - T^0\rVert_{\mu_k} = 0$, i.e.\ $T^0 = T^1$ $\mu_k$-a.e.\ and $\rho^0 = T^0_\#\mu_k = T^1_\#\mu_k = \rho^1$.

    \textbf{Optimality condition.} Fix $\xi\in C_c^\infty(\mathbb R^d;\mathbb R^d)$ and let $\rho_\varepsilon := (\phi_\varepsilon)_\#\rho_{k+1}$ with $\phi_\varepsilon := \iota + \varepsilon\xi$ for small $\lvert\varepsilon\rvert$, so that $\phi_\varepsilon$ is a diffeomorphism.
    We expand both terms of $J_A$ at $\rho_\varepsilon$, starting with the energy $E = \int U\,\mathrm d\rho + \operatorname{Ent}(\rho)$.
    Since $\nabla U$ is $L_{U}$-Lipschitz, the potential energy $\int U\,\mathrm d\rho_\varepsilon = \int U(y + \varepsilon\xi(y))\,\mathrm d\rho_{k+1}(y)$ satisfies the double-sided bound
    \[
        \bigl\lvert U(y + \varepsilon\xi(y)) - U(y) -\varepsilon\langle\nabla U(y), \xi(y)\rangle\bigr\rvert\le\frac{L_{U}}{2}\varepsilon^2\lvert\xi(y)\rvert^2.
    \]
    Therefore, the difference in the first term is
    \begin{equation}
        \int U\,\mathrm d\rho_\varepsilon - \int U\,\mathrm d\rho_{k+1} = \varepsilon\int\langle\nabla U, \xi\rangle\,\mathrm d\rho_{k+1} + O(\varepsilon^2).
    \end{equation}
    For the entropy, the change of variables $\rho_\varepsilon(\phi_\varepsilon(y))\det D\phi_\varepsilon(y) = \rho_{k+1}(y)$ gives
    \[
        \begin{aligned}
            \operatorname{Ent}(\rho_\varepsilon) &= \int\rho_\varepsilon(\phi_\varepsilon(y))\log\rho_\varepsilon(\phi_\varepsilon(y))\det\bigl(I + \varepsilon D\xi(y)\bigr)\,\mathrm dy \\
            &= \int\rho_{k+1}(y)\Bigl[\log\rho_{k+1}(y) - \log\det\bigl(I + \varepsilon D\xi(y)\bigr)\Bigr]\,\mathrm dy,
        \end{aligned}
    \]
    so that
    \[
        \operatorname{Ent}(\rho_\varepsilon) - \operatorname{Ent}(\rho_{k+1}) = -\int\log\det(I + \varepsilon D\xi)\,\mathrm d\rho_{k+1}.
    \]
    Jacobi's formula $\det(I + \varepsilon B) = 1 + \varepsilon\operatorname{tr}(B) + O(\varepsilon^2)$ gives
    \[
        \log\det\bigl(I + \varepsilon D\xi(y)\bigr) = \varepsilon\nabla\cdot\xi(y) + O(\varepsilon^2) \qquad \text{uniformly in } y,
    \]
    which results in
    \begin{equation}
        \operatorname{Ent}(\rho_\varepsilon) - \operatorname{Ent}(\rho_{k+1}) = -\varepsilon\int\nabla\cdot\xi\,\mathrm d\rho_{k+1} + O(\varepsilon^2).
    \end{equation}
    Therefore, for a small variation $y\mapsto y + \varepsilon\xi(y)$, the energy term gives
    \[
        E(\rho_\varepsilon) - E(\rho_{k+1}) = \varepsilon\int\bigl[\langle\nabla U, \xi\rangle - \nabla\cdot\xi\bigr]\,\mathrm d\rho_{k+1} + O(\varepsilon^2).
    \]
    For the metric term, the competitor coupling that moves each point $y$ to $y + \varepsilon\xi(y)$ while keeping its partner $S_k(y)$ gives
    \[
        \begin{aligned}
            \mathcal W_2^2(\rho_\varepsilon, \mu_k) &\le\int\bigl\lvert(y - S_k(y)) + \varepsilon\xi(y)\bigr\rvert^2\,\mathrm d\rho_{k+1}(y) \\
            &= \mathcal W_2^2(\rho_{k+1}, \mu_k) + 2\varepsilon\int\langle\xi, \iota - S_k\rangle\,\mathrm d\rho_{k+1} + \varepsilon^2\lVert\xi\rVert_{\rho_{k+1}}^2.
        \end{aligned}
    \]
    Combining the expansions with the weight $1/(2s_k)$ of the metric term, the minimality $J_A(\rho_{k+1})\le J_A(\rho_\varepsilon)$ gives, for all small $\varepsilon$ of both signs,
    \begin{equation}
        0\le\varepsilon\int\Bigl[\langle\nabla U, \xi\rangle - \nabla\cdot\xi + \frac{1}{s_k}\langle\xi, \iota - S_k\rangle\Bigr]\,\mathrm d\rho_{k+1} + C_\xi\varepsilon^2,
    \end{equation}
    so the bracket integrates to zero for every $\xi$.
    This implies that the distributional gradient of $\rho_{k+1}$ is the locally integrable function $-\rho_{k+1}\bigl(\nabla U + (\iota - S_k)/s_k\bigr)$; hence $\rho_{k+1}\in W^{1,1}_{\mathrm{loc}}$ and
    \begin{equation}
        \nabla\log\rho_{k+1} = -\nabla U - \frac{1}{s_k}(\iota - S_k) \qquad \rho_{k+1}\text{-a.e.},
    \end{equation}
    which is~\eqref{eq:backward optimality}.
    In particular,
    \[
        \nabla W_{\rho_{k+1}} = \frac{S_k - \iota}{s_k}\in L^2(\rho_{k+1};\mathbb R^d), \qquad \text{since} \qquad \lVert S_k - \iota\rVert_{\rho_{k+1}} = \mathcal W_2(\rho_{k+1}, \mu_k) < \infty.
    \]
    This proves the second statement of the proposition.

    \textbf{Zero-residual identity.}
    Since $\mu_k, \rho_{k+1}\in\mathcal P_2(\mathbb R^d)$ are absolutely continuous, the forward and backward optimal maps satisfy $S_k\circ T_k = \iota$ $\mu_k$-a.e.\ and $T_k\circ S_k = \iota$ $\rho_{k+1}$-a.e.\ \citep[Theorem~1.22]{santambrogio2015optimal}.
    Applying~\eqref{eq:backward optimality} at $y = T_k(\hat x)$, which is admissible for $\mu_k$-a.e.\ $\hat x$ because $(T_k)_\#\mu_k = \rho_{k+1}$, we have
    \begin{equation}
        \hat x = T_k(\hat x) + s_k\nabla W_{\rho_{k+1}}(T_k(\hat x)) \qquad \text{for } \mu_k\text{-a.e. } \hat x.
    \end{equation}
    Substituting $\hat x = x + u_k(x)$, which is admissible for $\rho_k$-a.e.\ $x$ because $(\iota + u_k)_\#\rho_k = \mu_k$, and rearranging gives~\eqref{eq:forward optimality}.
    Finally, since $\iota + u_k$ is injective (Assumption~\ref{assumption:no folding}), the map $M_k^{-1} := (\iota + u_k)^{-1}\circ S_k$ satisfies $M_k^{-1}\circ M_k = \iota$ $\rho_k$-a.e.\ and $M_k\circ M_k^{-1} = \iota$ $\rho_{k+1}$-a.e.
    Hence the velocity field $v_{k+1}$ of the momentum advance,
    \[
        v_{k+1}\circ M_k = \frac{M_k - \iota}{\tau_k} \quad \rho_k\text{-a.e.}, \qquad \text{equivalently} \qquad v_{k+1} = \frac{\iota - M_k^{-1}}{\tau_k} \quad \rho_{k+1}\text{-a.e.},
    \]
    is well defined, and the change of variables $(M_k)_\#\rho_k = \rho_{k+1}$ gives $\lVert v_{k+1}\rVert_{\rho_{k+1}} = \lVert M_k - \iota\rVert_{\rho_k}/\tau_k$, completing the proof.
\end{proof}

Proposition~\ref{prop:a-jko well-posed} collects the well-posedness, the optimality condition, and the exact single-step identity of an A-JKO step, which are used throughout the convergence proof.
Based on the single-step optimality, we now derive the energy inequality required for the proof of convergence.
A useful observation is that it is possible to define quantities based on the physics of the system, such as the total energy.

\subsection{Total Energy Quantities of the Accelerated-JKO Minimizer}
\begin{proposition}
    \label{prop:one-step energy}
    Let the assumptions of Proposition~\ref{prop:a-jko well-posed} hold, and let $\rho_{k+1}$ be the A-JKO minimizer.
    Define the total energy and the one-step quantities
    \begin{equation}
        E_k := E(\rho_k) + \frac12\lVert v_k\rVert_{\rho_k}^2, \qquad w_k := \frac{M_k - \iota}{\tau_k} = v_{k+1}\circ M_k, \qquad e_k := \lVert w_k - v_k\rVert_{\rho_k},
    \end{equation}
    so that $\lVert w_k\rVert_{\rho_k} = \lVert v_{k+1}\rVert_{\rho_{k+1}}$.
    The energy $E_k$ is the discrete counterpart of the AIGF Hamiltonian $E(\rho) + \frac12\int\lvert\nabla\Phi\rvert^2\,\mathrm d\rho$ of \citet{wang2022aigf}.
    Then,
    \begin{equation}
        \label{eq:energy_bound}
        E_{k+1} + \frac{\alpha_k\tau_k}{2}\lVert v_{k+1}\rVert_{\rho_{k+1}}^2 + \frac12 e_k^2\le E_k + \frac{\lvert\lambda^-\rvert\tau_k^2}{2}\lVert v_{k+1}\rVert_{\rho_{k+1}}^2 + \zeta_k,
    \end{equation}
    where $\zeta_k\ge 0$ is the transport defect~\eqref{eq:transport defect}, which vanishes when $M_k$ is an optimal map from $\rho_k$.
\end{proposition}
This inequality relates the total energies of two consecutive A-JKO iterates.
\begin{proof}
    We write $a := M_k - \iota$ and recall $u_k = q_k\tau_k v_k$ and $s_k = q_k\tau_k^2$.
    This gives the formulation
    \begin{equation}
        \label{eq:useful equations 1}
        \frac{\tau_k^2}{2s_k} = \frac{1}{2q_k}, \qquad \frac{\lVert u_k\rVert_{\rho_k}^2}{2s_k} = \frac{q_k}{2}\lVert v_k\rVert_{\rho_k}^2.
    \end{equation}
    Let $R_k := T_{\mu_k\rightarrow\rho_k}$, which exists since $\mu_k\ll\mathcal L^d$ by Assumption~\ref{assumption:no folding}, and let
    \[
        \rho^\theta := \bigl((1 - \theta)T_k + \theta R_k\bigr)_\#\mu_k, \qquad \theta\in[0,1],
    \]
    be the generalized geodesic with base $\mu_k$ from $\rho^0 = \rho_{k+1}$ to $\rho^1 = \rho_k$.
    Put
    \[
        \Gamma_k := \lVert T_k - R_k\rVert_{\mu_k}^2, \qquad c_k := \frac{1 + \lambda^- s_k}{2s_k} > 0, \qquad \Delta_k := \lVert a\rVert_{\rho_k}^2 - \mathcal W_2^2(\rho_k, \rho_{k+1}) = 2\tau_k^2\zeta_k.
    \]
    By~\eqref{eq:A-convexity} in the proof of Proposition~\ref{prop:a-jko well-posed}, the function $h(\theta) := J_A(\rho^\theta)$ satisfies
    \[
        h(\theta)\le(1 - \theta)h(0) + \theta h(1) - c_k\,\theta(1 - \theta)\,\Gamma_k,
    \]
    and $h(0)\le h(\theta)$ by the minimality of $\rho_{k+1} = \rho^0$.
    Subtracting, dividing by $\theta$ and letting $\theta\downarrow 0$ gives $h(0)\le h(1) - c_k\Gamma_k$.
    Three facts close the estimate:
    \begin{enumerate}
        \setlength{\itemsep}{0.6\baselineskip}
        \item By the coupling $(\iota + u_k, \iota)_\#\rho_k$ of $\mu_k$ and $\rho_k$,
        \[
            h(1)\le E(\rho_k) + \frac{1}{2s_k}\lVert u_k\rVert_{\rho_k}^2.
        \]
        \item By the coupling $(R_k, T_k)_\#\mu_k$ of $\rho_k$ and $\rho_{k+1}$,
        \[
            \Gamma_k\ge \mathcal W_2^2(\rho_k, \rho_{k+1}) = \lVert a\rVert_{\rho_k}^2 - \Delta_k.
        \]
        \item Since $\mathcal W_2^2(\mu_k, \rho_{k+1}) = \lVert T_k - \iota\rVert_{\mu_k}^2$ and $T_k\circ(\iota + u_k) - (\iota + u_k) = a - u_k$,
        \[
            h(0) = E(\rho_{k+1}) + \frac{1}{2s_k}\lVert a - u_k\rVert_{\rho_k}^2.
        \]
    \end{enumerate}
    Hence,
    \begin{equation}
        \label{eq:semi-convexity upper bound}
        E(\rho_{k+1}) + \frac{\lVert a - u_k\rVert_{\rho_k}^2}{2s_k} + c_k\lVert a\rVert_{\rho_k}^2\le E(\rho_k) + \frac{\lVert u_k\rVert_{\rho_k}^2}{2s_k} + c_k\Delta_k,
    \end{equation}
    where $c_k\Delta_k = (1 + \alpha_k\tau_k + \lambda^-\tau_k^2)\,\zeta_k$ by $s_k = q_k\tau_k^2$ and $q_k(1 + \alpha_k\tau_k) = 1$.

    Substituting $a = \tau_k w_k$, $u_k = q_k\tau_k v_k$ and~\eqref{eq:useful equations 1} into~\eqref{eq:semi-convexity upper bound} gives
    \[
        E(\rho_{k+1}) + \frac{1}{2q_k}\lVert w_k - q_k v_k\rVert_{\rho_k}^2 + \frac{1 + \lambda^- s_k}{2q_k}\lVert w_k\rVert_{\rho_k}^2\le E(\rho_k) + \frac{q_k}{2}\lVert v_k\rVert_{\rho_k}^2 + \bigl(1 + \alpha_k\tau_k + \lambda^-\tau_k^2\bigr)\zeta_k.
    \]
    Expanding the square and cancelling $\frac{q_k}{2}\lVert v_k\rVert_{\rho_k}^2$ on both sides, we obtain
    \begin{equation}
        \label{eq:energy collapse}
        E(\rho_{k+1}) + \frac{1}{2q_k}\lVert w_k\rVert_{\rho_k}^2 - \langle w_k, v_k\rangle_{\rho_k} + \frac{1 + \lambda^- s_k}{2q_k}\lVert w_k\rVert_{\rho_k}^2\le E(\rho_k) + \bigl(1 + \alpha_k\tau_k + \lambda^-\tau_k^2\bigr)\zeta_k.
    \end{equation}
    Now, we use the polarization identity
    \[
        -\langle w_k, v_k\rangle_{\rho_k} = -\frac12\lVert w_k\rVert_{\rho_k}^2 - \frac12\lVert v_k\rVert_{\rho_k}^2 + \frac12 e_k^2
    \]
    and collect the terms with $\lVert w_k\rVert_{\rho_k}^2$, whose coefficient is
    \begin{equation}
        \frac{1}{2q_k} + \frac{1 + \lambda^- s_k}{2q_k} - \frac12 = \frac{(2 + \lambda^- s_k)(1 + \alpha_k\tau_k)}{2} - \frac12 = \frac12 + \alpha_k\tau_k + \frac{\lambda^-\tau_k^2}{2},
    \end{equation}
    using $q_k^{-1} = 1 + \alpha_k\tau_k$ and $s_k/q_k = \tau_k^2$.
    Substituting this into~\eqref{eq:energy collapse} and reorganizing, we obtain
    \begin{equation}
        E(\rho_{k+1}) + \Bigl(\frac12 + \alpha_k\tau_k + \frac{\lambda^-\tau_k^2}{2}\Bigr)\lVert w_k\rVert_{\rho_k}^2 + \frac12 e_k^2\le E(\rho_k) + \frac12\lVert v_k\rVert_{\rho_k}^2 + \bigl(1 + \alpha_k\tau_k + \lambda^-\tau_k^2\bigr)\zeta_k.
    \end{equation}
    Finally, $0\le\zeta_k\le\frac{1}{2\tau_k^2}\lVert a\rVert_{\rho_k}^2 = \frac12\lVert w_k\rVert_{\rho_k}^2$ gives
    \[
        \alpha_k\tau_k\zeta_k\le\frac{\alpha_k\tau_k}{2}\lVert w_k\rVert_{\rho_k}^2, \qquad \lambda^-\tau_k^2\zeta_k\le 0.
    \]
    Moving the first piece to the left, where it halves the damping term, dropping the second, and using $\lVert w_k\rVert_{\rho_k} = \lVert v_{k+1}\rVert_{\rho_{k+1}}$ and $\lambda^- = -\lvert\lambda^-\rvert$ gives~\eqref{eq:energy_bound}.
\end{proof}

We establish a simple bound based on the total energy.
The following corollary provides the energy bounds of the A-JKO chain over the iteration.

\begin{corollary}
    \label{cor:energy_bound}
    Let Assumptions~\ref{assumption:target}--\ref{assumption:bounded residual} hold.
    For $m := \inf_{\mathcal P_2}E = -\log Z$, set
    \[
        \frac12 C_0^2 := e^{2\lvert\lambda^-\rvert T}\bigl(E(\rho_0) - m + \delta_0(\bar\tau)\bigr), \qquad C_1^2 := C_0^2\bigl(1 + \lvert\lambda^-\rvert T\bigr) + 2\delta_0(\bar\tau).
    \]
    Then, for all $k\le K$, the following bounds hold:
    \begin{enumerate}
        \item The energy-related quantities satisfy
        \[
            \max_k\,[E_k - m]\le\frac12 C_0^2, \qquad \max_k\lVert v_k\rVert_{\rho_k}\le C_0, \qquad \sum_{k<K}\Bigl[\alpha_k\tau_k\lVert v_{k+1}\rVert_{\rho_{k+1}}^2 + e_k^2\Bigr]\le C_1^2.
        \]
        \item The force field $\nabla W_{\rho_{k+1}}$ satisfies
        \[
            \tau_k\lVert\nabla W_{\rho_{k+1}}\rVert_{L^2(\rho_{k+1})}\le 2e_k + C\tau_k, \qquad C := 2\alpha_{\max}C_0.
        \]
        \item For all $j\le k\le K$,
        \[
            \mathcal W_2(\rho_j, \rho_k)\le C_0(t_k - t_j), \qquad \mathfrak M_2(\rho_k)^{1/2}\le\mathfrak M_2(\rho_0)^{1/2} + C_0 t_k\le\mathfrak M_2(\rho_0)^{1/2} + C_0T.
        \]
    \end{enumerate}
\end{corollary}
\begin{proof}
    By induction, Proposition~\ref{prop:a-jko well-posed} applies at every step.
    Since $\alpha_k, e_k\ge 0$, \eqref{eq:energy_bound} provides the looser inequality
    \[
        E_{k+1}\le E_k + \frac{\lvert\lambda^-\rvert\tau_k^2}{2}\lVert v_{k+1}\rVert_{\rho_{k+1}}^2 + \zeta_k.
    \]
    Since $E_{k+1} = E(\rho_{k+1}) + \frac12\lVert v_{k+1}\rVert_{\rho_{k+1}}^2$, we have
    \[
        \lVert v_{k+1}\rVert_{\rho_{k+1}}^2 = 2\bigl(E_{k+1} - E(\rho_{k+1})\bigr)\le 2(E_{k+1} - m),
    \]
    and rearranging gives
    \[
        \bigl(1 - \lvert\lambda^-\rvert\tau_k^2\bigr)(E_{k+1} - m)\le(E_k - m) + \zeta_k.
    \]
    Since $\lvert\lambda^-\rvert\tau_k^2\le\frac12$ and $(1 - x)^{-1}\le e^{2x}$ for $x\in[0,\frac12]$, we have the Gr\"onwall-type bound
    \[
        E_{k+1} - m\le e^{2\lvert\lambda^-\rvert\tau_k^2}\bigl[(E_k - m) + \zeta_k\bigr].
    \]
    Applying this iteratively from $k = 0$ gives
    \[
        E_K - m\le e^{2\lvert\lambda^-\rvert\sum_{j<K}\tau_j^2}\Bigl[(E_0 - m) + \sum_{j<K}\zeta_j\Bigr],
    \]
    and the same argument holds for any $k\le K$.
    Using the cumulative transport time $\sum_j\tau_j^2\le\bar\tau\sum_j\tau_j\le\bar\tau T\le T$, the defect budget $\sum_k\zeta_k\le\delta_0(\bar\tau)$, and $E_0 = E(\rho_0)$ (as $v_0 = 0$), we obtain the first bound
    \[
        \max_k(E_k - m)\le e^{2\lvert\lambda^-\rvert T}\bigl[E(\rho_0) - m + \delta_0(\bar\tau)\bigr] = \frac12 C_0^2.
    \]
    Consequently, $\lVert v_k\rVert_{\rho_k}^2 = 2\bigl(E_k - E(\rho_k)\bigr)\le 2(E_k - m)\le C_0^2$, i.e.
    \[
        \lVert v_k\rVert_{\rho_k}\le C_0 \qquad \text{for every } k\le K.
    \]
    The kinetic bound follows from summing~\eqref{eq:energy_bound} over $k$:
    \[
        \sum_{k<K}\Bigl[\frac{\alpha_k\tau_k}{2}\lVert v_{k+1}\rVert_{\rho_{k+1}}^2 + \frac12 e_k^2\Bigr]\le\underbrace{\sum_{k<K}(E_k - E_{k+1})}_{= E_0 - E_K\le E_0 - m} + \underbrace{\frac{\lvert\lambda^-\rvert}{2}\sum_{k<K}\tau_k^2\lVert v_{k+1}\rVert_{\rho_{k+1}}^2}_{\le\frac{\lvert\lambda^-\rvert}{2}C_0^2T} + \underbrace{\sum_{k<K}\zeta_k}_{\le\delta_0(\bar\tau)}.
    \]
    Combining this with $2(E_0 - m)\le C_0^2$ gives
    \[
        \sum_{k<K}\Bigl[\alpha_k\tau_k\lVert v_{k+1}\rVert_{\rho_{k+1}}^2 + e_k^2\Bigr]\le 2(E_0 - m) + \lvert\lambda^-\rvert C_0^2T + 2\delta_0(\bar\tau)\le C_1^2.
    \]
    This completes the proof of part (1).

    The force field bound is obtained from the single-step identity~\eqref{eq:forward optimality},
    \[
        s_k\nabla W_{\rho_{k+1}}\circ M_k = \iota + u_k - M_k = -(M_k - \iota) + u_k.
    \]
    Since $M_k - \iota = \tau_k w_k$, $u_k = q_k\tau_k v_k$, $s_k = q_k\tau_k^2$ and $1 - q_k = \alpha_k\tau_kq_k$,
    \begin{equation}
        \label{eq:force identity}
        q_k\tau_k\,\nabla W_{\rho_{k+1}}\circ M_k = -(w_k - q_k v_k) = -\alpha_k\tau_kq_k v_k - (w_k - v_k).
    \end{equation}
    Taking $L^2(\rho_k)$-norms and applying the triangle inequality, we obtain
    \[
        q_k\tau_k\lVert\nabla W_{\rho_{k+1}}\circ M_k\rVert_{\rho_k}\le\alpha_k\tau_kq_k\lVert v_k\rVert_{\rho_k} + \lVert w_k - v_k\rVert_{\rho_k}.
    \]
    By the pushforward $(M_k)_\#\rho_k = \rho_{k+1}$, we have $\lVert\nabla W_{\rho_{k+1}}\circ M_k\rVert_{L^2(\rho_k)} = \lVert\nabla W_{\rho_{k+1}}\rVert_{L^2(\rho_{k+1})}$, and with $\lVert v_k\rVert_{\rho_k}\le C_0$, $q_k\le 1$ and $\alpha_k\le\alpha_{\max}$,
    \[
        q_k\tau_k\lVert\nabla W_{\rho_{k+1}}\rVert_{L^2(\rho_{k+1})}\le\alpha_{\max}C_0\tau_k + e_k.
    \]
    Dividing by $q_k\ge\frac12$ (Assumption~\ref{assumption:schedules}) gives
    \[
        \tau_k\lVert\nabla W_{\rho_{k+1}}\rVert_{L^2(\rho_{k+1})}\le 2\bigl(\alpha_{\max}C_0\tau_k + e_k\bigr) = 2e_k + C\tau_k,
    \]
    completing the proof of part (2).

    Lastly, since $(M_i)_\#\rho_i = \rho_{i+1}$, the change of variables formula gives
    \[
        \lVert v_{i+1}\rVert_{\rho_{i+1}}^2 = \int\lvert v_{i+1}\circ M_i\rvert^2\,\mathrm d\rho_i = \frac{1}{\tau_i^2}\int\lvert M_i - \iota\rvert^2\,\mathrm d\rho_i,
    \]
    i.e.\ $\lVert M_i - \iota\rVert_{\rho_i} = \tau_i\lVert v_{i+1}\rVert_{\rho_{i+1}}$.
    Since $(\iota, M_i)_\#\rho_i$ is a coupling of $\rho_i$ and $\rho_{i+1}$, we obtain
    \[
        \mathcal W_2(\rho_i, \rho_{i+1})\le\lVert M_i - \iota\rVert_{\rho_i} = \tau_i\lVert v_{i+1}\rVert_{\rho_{i+1}}\le C_0\tau_i.
    \]
    Summing over $i = j, \dots, k - 1$ gives $\mathcal W_2(\rho_j, \rho_k)\le C_0(t_k - t_j)$.
    For the moment bound, let $\gamma$ be an optimal coupling of $\rho_0$ and $\rho_k$; Minkowski's inequality in $L^2(\gamma)$ gives
    \[
        \mathfrak M_2(\rho_k)^{1/2}\le\mathfrak M_2(\rho_0)^{1/2} + \mathcal W_2(\rho_0, \rho_k)\le\mathfrak M_2(\rho_0)^{1/2} + C_0 t_k,
    \]
    completing the last part of the corollary.
\end{proof}

\subsection{Convergence of the Accelerated-JKO to the AIGF}

From the preliminary results above, we finally have the theorem of convergence for the Accelerated JKO scheme to the W-AIG Flow.
\begin{theorem}
    \label{thm:convergence}
    Let Assumptions~\ref{assumption:target}--\ref{assumption:bounded residual} hold.
    Let $\Psi_0 := \iota$ and $\Psi_{k+1} := M_k\circ\Psi_k$ be the discrete flow maps, so that $(\Psi_k)_\#\rho_0 = \rho_k$.
    As $\bar\tau\rightarrow 0$, consider the natural interpolants of the marginal and velocity, defined for $t = t_k + \theta\tau_k$ with $\theta\in[0,1)$ by
    \[
        \begin{gathered}
            \hat X_{\bar\tau}(\cdot, t) := (1 - \theta)\Psi_k + \theta\Psi_{k+1}, \qquad \hat\rho_{\bar\tau}(t) := \hat X_{\bar\tau}(\cdot, t)_\#\rho_0 = \bigl((1 - \theta)\iota + \theta M_k\bigr)_\#\rho_k, \\
            \hat v_{\bar\tau}(x, t) := (1 - \theta)v_k(x) + \theta\,v_{k+1}(x),
        \end{gathered}
    \]
    and the piecewise-constant density and velocity $\bar\rho_{\bar\tau}(t) := \rho_k$ and $\bar v_{\bar\tau}(x, t) := v_k(x)$.
    Then, there exist a subsequence $\bar\tau_n\rightarrow 0$ and a limit $(\rho, v)$ such that:
    \begin{enumerate}
        \setlength{\itemsep}{0.6\baselineskip}
        \item \label{thm:B.8.1} Along $\bar\tau_n$,
        \[
            \sup_{t\in[0,T]}\mathcal W_2\bigl(\bar\rho_{\bar\tau}(t), \rho_t\bigr)\rightarrow 0 \qquad \text{and} \qquad \bar v_{\bar\tau}\rightarrow v \quad \text{locally uniformly on } \mathbb R^d\times[0,T],
        \]
        where the limit velocity is $L$-Lipschitz in $x$ and locally Lipschitz in $t$.
        Moreover, $t\mapsto\rho_t$ is Lipschitz into $(\mathcal P_2(\mathbb R^d), \mathcal W_2)$, and the kinetic energy converges for every $t$:
        \[
            \frac12\lVert\bar v_{\bar\tau}(\cdot, t)\rVert_{\bar\rho_{\bar\tau}(t)}^2\rightarrow\frac12\lVert v_t\rVert_{\rho_t}^2.
        \]
        \item \label{thm:B.8.2.1} $(\rho, v)$ is a weak solution of the velocity form W-AIG Flow in Definition~\ref{def:weak-sol}.
        \item \label{thm:B.8.2.2} Assume further that the velocity field admits a gradient form $v_t = \nabla\Phi_t$ with the potential
        \[
            \Phi(x, t) := \int_0^1\langle v(\theta x, t), x\rangle\,\mathrm d\theta.
        \]
        Then $(\rho, \Phi)$ is a weak solution of the W-AIG Flow in the sense of Definition~\ref{def:weak-sol-waig-flow}.
        Under the positivity clause of Assumption~\ref{assumption:init}, the second equation of~\eqref{eq:W-AIG Flow} moreover holds pointwise up to gauge: a time-dependent, spatially constant shift $g(t)$ with $g(0) = 0$.
        \item \label{thm:B.8.3} The limit is a particle W-AIG flow: $\rho_t = (X_t)_\#\rho_0$ for the Lipschitz flow $\dot X_t = v_t(X_t)$, $X_0 = \iota$, and for $\rho_0$-a.e.\ $x$ the pair $(X_t(x), V_t(x))$ with $V_t(x) := v_t(X_t(x))$ is Lipschitz with respect to $t$ and satisfies the particle W-AIG Flow
        \begin{equation}
            \label{eq:Particle W-AIG Flow}
            \frac{\mathrm d}{\mathrm dt}X_t = V_t, \qquad \frac{\mathrm d}{\mathrm dt}V_t = -\alpha_t V_t - \nabla\Bigl(\frac{\delta E}{\delta\rho_t}\Bigr)(X_t),
        \end{equation}
        for a.e.\ $t\in(0,T)$, with $V_0 = 0$.
    \end{enumerate}
\end{theorem}
Note that the Lipschitz condition is required both for the limit velocity field and for the path $t\mapsto\rho_t$.
Items~\ref{thm:B.8.1}, \ref{thm:B.8.2.1} and~\ref{thm:B.8.3} hold without any structural assumption on $v$, whereas item~\ref{thm:B.8.2.2} assumes the gradient form.
This assumption is not automatic for A-JKO: even if $v_k$ is a gradient, $M_k = T_k\circ(\iota + u_k)$ is a composition of two gradient maps, which is not a gradient map in general, so $v_{k+1} = (\iota - M_k^{-1})/\tau_k$ need not be a gradient.
Folding plays no role here, since it is excluded by Assumption~\ref{assumption:no folding}.

Now, we provide the proof for the main theorem of convergence:
\begin{proof}
    \textbf{(1) The convergence of the marginal-velocity field pair.}

    \paragraph{Compactness and convergence of density.}
    For any $k$, the paired map $(\iota, M_k)_\#\rho_k$ is a coupling between the measures $\rho_k$ and $\rho_{k+1}$.
    Since $\mathcal W_2$ is the minimum over all couplings, the Wasserstein metric obtains the upper bound
    \[
        \mathcal W_2^2(\rho_k, \rho_{k+1})\le\int\lvert M_k(x) - x\rvert^2\,\mathrm d\rho_k(x) = \lVert M_k - \iota\rVert_{\rho_k}^2.
    \]
    By the definition of $w_k$ in Proposition~\ref{prop:one-step energy} and the change of variables, $M_k - \iota = \tau_k w_k$ and $\lVert w_k\rVert_{\rho_k} = \lVert v_{k+1}\rVert_{\rho_{k+1}}$.
    This gives the upper bound
    \[
        \mathcal W_2(\rho_k, \rho_{k+1})\le\tau_k\lVert v_{k+1}\rVert_{\rho_{k+1}}\le C_0\tau_k,
    \]
    using $\sup_{k\le K}\lVert v_k\rVert_{\rho_k}\le C_0$ (Corollary~\ref{cor:energy_bound}).
    By the triangle inequality for $\mathcal W_2$, which is a metric on $\mathcal P_2(\mathbb R^d)$ (\citealp[Proposition~7.1.5]{ambrosio2008gradient}; \citealp[Theorem~6.18]{villani2009optimal}), for $j < k$ we have
    \[
        \mathcal W_2(\rho_j, \rho_k)\le\sum_{i=j}^{k-1}\mathcal W_2(\rho_i, \rho_{i+1})\le C_0\sum_{i=j}^{k-1}\tau_i = C_0(t_k - t_j).
    \]
    Moreover, on each $[t_k, t_{k+1}]$ the interpolant $\hat\rho_{\bar\tau}$ moves at speed at most
    \[
        \lVert M_k - \iota\rVert_{\rho_k}/\tau_k = \lVert v_{k+1}\rVert_{\rho_{k+1}}\le C_0,
    \]
    so $t\mapsto\hat\rho_{\bar\tau}(t)$ is $C_0$-Lipschitz into $(\mathcal P_2(\mathbb R^d), \mathcal W_2)$.
    Finally, $\sup_t \mathcal W_2(\bar\rho_{\bar\tau}(t), \hat\rho_{\bar\tau}(t))\le C_0\bar\tau$.

    By Corollary~\ref{cor:energy_bound}, the hypotheses of Corollary~\ref{cor:score regularization} hold, so that, with $A$ as defined there,
    \[
        \lvert v_k(y)\rvert\le A + L\lvert y\rvert \qquad \text{for all } k \text{ and } y.
    \]
    Fix $x$ and set $y := M_k(x)$.
    Since $M_k^{-1} = \iota - \tau_k v_{k+1}$ (Proposition~\ref{prop:a-jko well-posed} and the proof of Corollary~\ref{cor:score regularization}), we get $x = y - \tau_k v_{k+1}(y)$, hence
    \[
        \lvert y\rvert\le\lvert x\rvert + \tau_k(A + L\lvert y\rvert), \qquad (1 - \tau_k L)\lvert y\rvert\le\lvert x\rvert + \tau_k A.
    \]
    As $\tau_k L\le\frac12$ and $(1 - r)^{-1}\le 1 + 2r\le e^{2r}$ on $[0, \frac12]$,
    \begin{equation}
        \label{eq:Mk growth}
        \lvert M_k(x)\rvert\le e^{2\tau_k L}\bigl(\lvert x\rvert + \tau_k A\bigr) \qquad \text{and} \qquad \lvert M_k(x)\rvert\le 2\bigl(\lvert x\rvert + A\bigr) \qquad \text{for all } x.
    \end{equation}
    Iterating from $\lvert\Psi_0(z)\rvert = \lvert z\rvert$ and using $e^{2L(t_k - t_i)}\le e^{2Lt_k}$ and $\sum_{i<k}\tau_i = t_k$ gives
    \[
        \lvert\Psi_k(z)\rvert\le e^{2Lt_k}\bigl(\lvert z\rvert + At_k\bigr)\le e^{2LT}\bigl(\lvert z\rvert + AT\bigr).
    \]
    Moreover,
    \[
        \operatorname{Lip}(M_k)\le(1 - \tau_k L)^{-1}\le e^{2\tau_k L}, \qquad \operatorname{Lip}(M_k^{-1})\le 1 + \tau_k L\le e^{\tau_k L}.
    \]
    Since $\hat X_{\bar\tau}(z, t)$ is a convex combination of $\Psi_k(z)$ and $\Psi_{k+1}(z)$, the same bound holds:
    \[
        \lvert\hat X_{\bar\tau}(z, t)\rvert\le e^{2LT}\bigl(\lvert z\rvert + AT\bigr).
    \]
    Therefore, the family of measures $\{\hat\rho_{\bar\tau}(t) : \bar\tau, t\in[0,T]\}$ has uniformly integrable second moments: with $R' := e^{-2LT}R - AT$,
    \[
        \int_{\{\lvert x\rvert > R\}}\lvert x\rvert^2\,\mathrm d\hat\rho_{\bar\tau}(t) = \int_{\{\lvert\hat X_{\bar\tau}(z, t)\rvert > R\}}\lvert\hat X_{\bar\tau}(z, t)\rvert^2\,\mathrm d\rho_0(z)\le e^{4LT}\int_{\{\lvert z\rvert > R'\}}\bigl(\lvert z\rvert + AT\bigr)^2\,\mathrm d\rho_0(z).
    \]
    The right-hand side converges to $0$ as $R\rightarrow\infty$, uniformly in $(\bar\tau, t)$, since $\rho_0\in\mathcal P_2$.
    Taking $R = 0$ in the same estimate gives
    \[
        \sup_{\bar\tau, t}\mathfrak M_2(\hat\rho_{\bar\tau}(t))\le e^{4LT}\int\bigl(\lvert z\rvert + AT\bigr)^2\,\mathrm d\rho_0\le 2e^{4LT}\bigl(\mathfrak M_2(\rho_0) + A^2T^2\bigr) < \infty,
    \]
    so the family is tight.
    Being tight with uniformly integrable second moments, it is relatively compact in $(\mathcal P_2, \mathcal W_2)$ \citep[Proposition~7.1.5]{ambrosio2008gradient}, which is the pointwise-in-time compactness required by the refined Arzel\`a--Ascoli theorem.
    The refined Arzel\`a--Ascoli theorem \citep[Proposition~3.3.1]{ambrosio2008gradient} yields a convergent subsequence satisfying
    \[
        \sup_{t\in[0,T]}\mathcal W_2\bigl(\bar\rho_{\bar\tau}(t), \rho_t\bigr)\longrightarrow 0, \qquad t\mapsto\rho_t \ \ C_0\text{-Lipschitz}, \qquad \rho|_{t=0} = \rho_0.
    \]
    Since $\bar\rho_{\bar\tau}(t) = \hat\rho_{\bar\tau}(t_k)$, the family $\{\bar\rho_{\bar\tau}(t)\}$ inherits the uniform integrability of the second moments.

    \paragraph{Compactness and convergence of velocity field.}
    By~\eqref{eq:force identity}, which holds with zero residual,
    \begin{equation}
        \label{eq:w-v identity}
        w_k - v_k = -\alpha_k\tau_kq_k v_k - q_k\tau_k\nabla W_{\rho_{k+1}}\circ M_k \qquad \rho_k\text{-a.e.}
    \end{equation}
    Taking $L^2(\rho_k)$-norms, Corollaries~\ref{cor:score regularization} and~\ref{cor:energy_bound} give
    \begin{equation}
        \label{eq:ek rate}
        e_k\le C_a\tau_k, \qquad C_a := \alpha_{\max}C_0 + C_W'.
    \end{equation}
    The identity~\eqref{eq:w-v identity} also gives a pointwise bound.
    Since $(M_k)_\#\rho_k = \rho_{k+1}\ll\mathcal L^d$, the bound $\lvert\nabla W_{\rho_{k+1}}(y)\rvert\le C_W(1 + \lvert y\rvert)$ of Corollary~\ref{cor:score regularization} holds at $y = M_k(x)$ for $\rho_k$-a.e.\ $x$.
    Together with~\eqref{eq:Mk growth}, this gives, for $\rho_k$-a.e.\ $x$,
    \[
        \lvert w_k(x) - v_k(x)\rvert\le\tau_k\Bigl[\alpha_{\max}\bigl(A + L\lvert x\rvert\bigr) + C_W\bigl(1 + 2\lvert x\rvert + 2A\bigr)\Bigr].
    \]
    Since $w_k = v_{k+1}\circ M_k$ and $\lvert M_k(x) - x\rvert = \tau_k\lvert w_k(x)\rvert$, we also have
    \[
        \lvert v_{k+1}(x) - w_k(x)\rvert\le L\lvert M_k(x) - x\rvert = L\tau_k\lvert v_{k+1}(M_k(x))\rvert\le L\tau_k\bigl(A + 2L\lvert x\rvert + 2LA\bigr).
    \]
    Adding the two bounds, there is a constant $C_v$, depending only on $A$, $L$, $\alpha_{\max}$ and $C_W$, such that
    \begin{equation}
        \label{eq:pointwise increment}
        \lvert v_{k+1}(x) - v_k(x)\rvert\le C_v\,\tau_k\,(1 + \lvert x\rvert) \qquad \text{for all } x\in\mathbb R^d.
    \end{equation}
    The bound first holds for $\rho_k$-a.e.\ $x$, hence for a.e.\ $x$ because $\rho_k > 0$ a.e.\ (Corollary~\ref{cor:score regularization}), and then for every $x$ by the continuity of $v_k$ and $v_{k+1}$.
    Summing~\eqref{eq:pointwise increment} gives $\lvert v_k(x) - v_j(x)\rvert\le C_v(1 + \lvert x\rvert)(t_k - t_j)$ for $j\le k$.
    This step uses that the single-step identity~\eqref{eq:forward optimality} holds pointwise with zero residual.

    Consequently, on $\bar B_R\times[0,T]$ the piecewise-linear interpolants $\hat v_{\bar\tau}$ are bounded by $A + LR$, $L$-Lipschitz in $x$, and $C_v(1 + R)$-Lipschitz in $t$, and
    \[
        \lvert\bar v_{\bar\tau}(x, t) - \hat v_{\bar\tau}(x, t)\rvert\le C_v(1 + R)\,\bar\tau \qquad (x\in\bar B_R).
    \]
    By the Arzel\`a--Ascoli theorem and a diagonal argument over $R\in\mathbb N$, a further subsequence, not relabelled, satisfies $\hat v_{\bar\tau_n}\rightarrow v$ and hence $\bar v_{\bar\tau_n}\rightarrow v$ locally uniformly on $\mathbb R^d\times[0,T]$.
    The limit inherits the $L$-Lipschitz bound in $x$, the linear growth $\lvert v(x, t)\rvert\le A + L\lvert x\rvert$, the zero initial velocity $v(\cdot, 0) = v_0 = 0$, and
    \begin{equation}
        \label{eq:uniform_modulus}
        \lvert v(x, t) - v(x, s)\rvert\le C_v(1 + \lvert x\rvert)\lvert t - s\rvert \qquad \text{for all } x\in\mathbb R^d \text{ and } s, t\in[0,T],
    \end{equation}
    so $v$ is locally Lipschitz on $\mathbb R^d\times[0,T]$.

    \paragraph{Convergence of the kinetic energy.}
    For the kinetic energy, split $\int\lvert\bar v_{\bar\tau}(\cdot, t)\rvert^2\,\mathrm d\bar\rho_{\bar\tau}(t)$ into $B_R$ and its complement for each $t$.
    On $B_R$, the uniform convergence of $\bar v_{\bar\tau_n}$ and the narrow convergence of $\bar\rho_{\bar\tau_n}(t)$ give convergence.
    Outside $B_R$, we have the upper bound
    \[
        \lvert\bar v_{\bar\tau_n}(x, t)\rvert^2\le 2A^2 + 2L^2\lvert x\rvert^2,
    \]
    whose contribution is small uniformly in $n$ for large $R$, by the uniform integrability of the second moments.
    This completes the proof of (1).

    \paragraph{(2) Convergence to the weak solution in velocity form.}
    Fix $\varphi\in C_c^\infty(\mathbb R^d\times[0,T))$, so that $\varphi(\cdot, T) = 0$, and let it telescope using the forward map $(M_k)_\#\rho_k = \rho_{k+1}$:
    \[
        0 = \int\varphi(\cdot, 0)\,\mathrm d\rho_0 + \sum_k\int\bigl[\varphi(M_k x, t_{k+1}) - \varphi(x, t_k)\bigr]\,\mathrm d\rho_k(x).
    \]
    With $M_k x - x = \tau_k w_k(x)$, Taylor's formula in $(x, t)$ gives
    \[
        \varphi(M_k x, t_{k+1}) - \varphi(x, t_k) = \tau_k\partial_t\varphi(x, t_k) + \tau_k\langle\nabla\varphi(x, t_k), w_k(x)\rangle + R_k(x),
    \]
    with
    \[
        \lvert R_k\rvert\le\frac12\lVert D^2_{(x,t)}\varphi\rVert_\infty\tau_k^2\bigl(1 + \lvert w_k\rvert^2\bigr), \qquad \sum_k\int\lvert R_k\rvert\,\mathrm d\rho_k\le\frac12\lVert D^2_{(x,t)}\varphi\rVert_\infty\bigl(1 + C_0^2\bigr)\bar\tau T\longrightarrow 0.
    \]
    Since $\varphi$ has compact support, the integrands $\partial_t\varphi(x, t)$ and $\langle\nabla\varphi(x, t), p\rangle$ are Lipschitz on the relevant compact set, and $\operatorname{Lip}(v(\cdot, t))\le L$.

    The curve $t\mapsto\rho_t$ is $C_0$-Lipschitz.
    Hence, for $t\in[t_k, t_{k+1})$ and $j\in\{0, 1\}$,
    \[
        \mathcal W_2(\rho_{k+j}, \rho_t)\le\sup_s \mathcal W_2\bigl(\bar\rho_{\bar\tau_n}(s), \rho_s\bigr) + C_0\bar\tau_n\longrightarrow 0.
    \]
    Moreover, $\bar v_{\bar\tau_n}\rightarrow v$ locally uniformly and $v$ is locally Lipschitz on $\mathbb R^d\times[0,T]$ by~\eqref{eq:uniform_modulus}, so $v_{k+j}$ may be replaced by $v(\cdot, t)$ at cost $o(1)$, uniformly in $k$.
    Since
    \[
        \Bigl\lvert\int f\,\mathrm d\mu - \int f\,\mathrm d\nu\Bigr\rvert\le\operatorname{Lip}(f)\,\mathcal W_2(\mu, \nu)
    \]
    for Lipschitz $f$ (by $\mathcal W_1\le \mathcal W_2$ and Kantorovich--Rubinstein duality), and since the change of variables $y = M_k x$ gives
    \[
        \int\langle\nabla\varphi(\cdot, t_k), w_k\rangle\,\mathrm d\rho_k = \int\langle\nabla\varphi(\cdot, t_{k+1}), v_{k+1}\rangle\,\mathrm d\rho_{k+1} + O(\tau_k),
    \]
    the $k$-th summand
    \[
        \tau_k\Bigl[\int\partial_t\varphi(\cdot, t_k)\,\mathrm d\rho_k + \int\langle\nabla\varphi(\cdot, t_{k+1}), v_{k+1}\rangle\,\mathrm d\rho_{k+1}\Bigr]
    \]
    differs from
    \[
        \int_{t_k}^{t_{k+1}}\!\!\int\bigl[\partial_t\varphi + \langle\nabla\varphi, v\rangle\bigr]\,\mathrm d\rho_t\,\mathrm dt
    \]
    by $o(1)\,\tau_k$, uniformly in $k$.
    Summing over $k$, with $\sum_k\tau_k = T$ and the vanishing Taylor remainders, gives
    \[
        \int\varphi(\cdot, 0)\,\mathrm d\rho_0 + \int_0^T\!\!\int\bigl[\partial_t\varphi + \langle\nabla\varphi, v\rangle\bigr]\,\mathrm d\rho_t\,\mathrm dt = 0.
    \]

    Fix $\xi\in C_c^\infty(\mathbb R^d\times[0,T);\mathbb R^d)$ with $\operatorname{supp}\xi\subset B_R\times[0,T)$ and telescope the momentum.
    Define $B_k := \int\langle\xi(x, t_k), v_k(x)\rangle\,\mathrm d\rho_k(x)$ for $k = 0, \dots, K$.
    Since $v_0 = 0$ and $\xi(\cdot, T) = 0$, the endpoints vanish, $B_0 = 0 = B_K$, so telescoping gives
    \[
        0 = B_K - B_0 = \sum_k\bigl(B_{k+1} - B_k\bigr).
    \]
    Using~\eqref{eq:forward optimality}, the increments split as
    \[
        \begin{aligned}
        0 &= \sum_k\int\langle\xi(M_k x, t_{k+1}) - \xi(x, t_k), w_k(x)\rangle\,\mathrm d\rho_k && \text{(transport)} \\
        &\quad - \sum_k\alpha_k\tau_kq_k\int\langle\xi(\cdot, t_k), v_k\rangle\,\mathrm d\rho_k && \text{(friction)} \\
        &\quad - \sum_kq_k\tau_k\int\langle\xi(\cdot, t_k), \nabla W_{\rho_{k+1}}\rangle\,\mathrm d\rho_{k+1} && \text{(force)} \\
        &\quad - \sum_kq_k\tau_k\int\langle\xi\circ M_k^{-1} - \xi, \nabla W_{\rho_{k+1}}\rangle\,\mathrm d\rho_{k+1}. && \text{(transfer error)}
        \end{aligned}
    \]

    The derivation compares, in each increment, a $\rho_{k+1}$-integral with a $\rho_k$-integral.
    By Proposition~\ref{prop:one-step energy}, $w_k = v_{k+1}\circ M_k$; together with $(M_k)_\#\rho_k = \rho_{k+1}$, the change of variables $y = M_k x$ rewrites $B_{k+1}$ as an integral against $\rho_k$:
    \[
        B_{k+1} = \int\langle\xi(\cdot, t_{k+1}), v_{k+1}\rangle\,\mathrm d\rho_{k+1} = \int\langle\xi(M_k x, t_{k+1}), w_k(x)\rangle\,\mathrm d\rho_k(x).
    \]
    Subsequently, adding and subtracting $\int\langle\xi(x, t_k), w_k(x)\rangle\,\mathrm d\rho_k$ isolates a pure transport term that carries the dynamics:
    \[
        B_{k+1} - B_k = \int\langle\xi(M_k x, t_{k+1}) - \xi(x, t_k), w_k\rangle\,\mathrm d\rho_k + \int\langle\xi(x, t_k), w_k - v_k\rangle\,\mathrm d\rho_k(x).
    \]
    Summed over $k$, the first piece is already the first line (transport) of the target display.
    The single-step identity~\eqref{eq:forward optimality} enters through the second term via~\eqref{eq:w-v identity}.
    Pairing~\eqref{eq:w-v identity} with $\xi(x, t_k)$ and integrating against $\rho_k$ gives the friction term (second line) immediately, plus an intermediate force term $-q_k\tau_k\int\langle\xi(\cdot, t_k), \nabla W_{\rho_{k+1}}\circ M_k\rangle\,\mathrm d\rho_k$, which still mismatches its two evaluation points ($\xi$ at $x$, the force at $M_k x$).
    One more pushforward, $y = M_k x$, converts it to an integral against $\rho_{k+1}$ carrying $\xi\circ M_k^{-1}$:
    \[
        \int\langle\xi(\cdot, t_k), \nabla W_{\rho_{k+1}}\circ M_k\rangle\,\mathrm d\rho_k = \int\langle(\xi\circ M_k^{-1})(\cdot, t_k), \nabla W_{\rho_{k+1}}\rangle\,\mathrm d\rho_{k+1}.
    \]
    Writing $\xi\circ M_k^{-1} = \xi + (\xi\circ M_k^{-1} - \xi)$ splits this into the clean force term (third line) and the transfer-error term (fourth line).
    Collecting every piece and summing over $k$ reproduces the stated identity term by term.

    \emph{Transport.} The integrand of the transport term vanishes unless $x\in B_R$ or $M_k x\in B_R$.
    Since $w_k = v_{k+1}\circ M_k$ and $\lvert v_{k+1}(y)\rvert\le A + L\lvert y\rvert$, \eqref{eq:Mk growth} gives in either case
    \[
        \lvert w_k(x)\rvert\le A + 2L(R + A) =: C_R,
    \]
    with $C_R$ independent of $k$ and the mesh.
    Setting $K_2 := \lVert D^2_{(x,t)}\xi\rVert_\infty$, on the region where the integrand is nonzero, Taylor expansion gives
    \[
        \xi(M_k x, t_{k+1}) - \xi(x, t_k) = \tau_k\partial_t\xi(x, t_k) + \tau_k D_x\xi(x, t_k)\,w_k(x) + R_k(x), \qquad \lvert R_k(x)\rvert\le C_\xi\tau_k^2,
    \]
    with $C_\xi := \frac12 K_2(1 + C_R^2)$.
    $R_k$ vanishes where both $x$ and $M_k x$ lie outside $\operatorname{supp}\xi$; therefore, we obtain
    \[
        \Bigl\lvert\int\langle R_k, w_k\rangle\,\mathrm d\rho_k\Bigr\rvert\le C_\xi C_0\tau_k^2, \qquad \sum_k C_\xi C_0\tau_k^2\le C_\xi C_0\bar\tau T\rightarrow 0.
    \]
    Next, replace $w_k$ by $v_k$.
    Since $\lVert w_k\rVert_{\rho_k}, \lVert v_k\rVert_{\rho_k}\le C_0$ and $e_k = \lVert w_k - v_k\rVert_{\rho_k}$,
    \[
        \Bigl\lvert\tau_k\int\langle D_x\xi\,w_k, w_k\rangle\,\mathrm d\rho_k - \tau_k\int\langle D_x\xi\,v_k, v_k\rangle\,\mathrm d\rho_k\Bigr\rvert\le 2C_0\lVert D_x\xi\rVert_\infty\,\tau_k e_k,
    \]
    and
    \[
        \Bigl\lvert\tau_k\int\langle\partial_t\xi, w_k - v_k\rangle\,\mathrm d\rho_k\Bigr\rvert\le\lVert\partial_t\xi\rVert_\infty\,\tau_k e_k.
    \]
    By~\eqref{eq:ek rate}, $\sum_k\tau_k e_k\le C_a\bar\tau T\rightarrow 0$ (Corollary~\ref{cor:energy_bound} alone gives $\sum_k\tau_k e_k\le C_1(\bar\tau T)^{1/2}$).
    The remaining sums
    \[
        \sum_k\tau_k\int\langle\partial_t\xi(\cdot, t_k), v_k\rangle\,\mathrm d\rho_k + \sum_k\tau_k\int\langle D_x\xi\,v_k, v_k\rangle\,\mathrm d\rho_k
    \]
    are Riemann sums with integrands supported in $B_R$.
    Since $\bar v_{\bar\tau}\rightarrow v$ locally uniformly and $\bar\rho_{\bar\tau}(t)\rightarrow\rho_t$ in $\mathcal W_2$ uniformly in $t$, they converge to the first two terms of~\eqref{eq:weak velocity form momentum},
    \[
        \int_0^T\!\!\int\bigl[\langle\partial_t\xi, v_t\rangle + \langle(D_x\xi)v_t, v_t\rangle\bigr]\,\mathrm d\rho_t\,\mathrm dt.
    \]

    We pass to the limit in the remaining terms of the telescoped identity.
    All sums below satisfy $\sum_k\tau_k^2\le\bar\tau T$.

    Let $f(x, t)$ be Lipschitz in $x$ and continuous in $t$ with support in $B_R\times[0,T]$.
    By $\mathcal W_1\le \mathcal W_2$ and Kantorovich--Rubinstein duality,
    \[
        \Bigl\lvert\int f(\cdot, t)\,\mathrm d\bigl(\bar\rho_{\bar\tau}(t) - \rho_t\bigr)\Bigr\rvert\le\operatorname{Lip}(f)\,\mathcal W_2\bigl(\bar\rho_{\bar\tau}(t), \rho_t\bigr)\rightarrow 0
    \]
    uniformly in $t$.
    Together with $\bar v_{\bar\tau}\rightarrow v$ uniformly on $B_R\times[0,T]$ and the continuity of $f$ in $t$ (which absorbs the shift from $t_k$ to $t$), this gives
    \[
        \sum_k\tau_k\int f(\cdot, t_k)\,\mathrm d\rho_k\rightarrow\int_0^T\!\!\int f(\cdot, t)\,\mathrm d\rho_t\,\mathrm dt,
    \]
    and likewise when $f$ is replaced by $\langle g, v_k\rangle$ or $\langle G v_k, v_k\rangle$ with $g, G$ smooth and supported in $B_R$.

    \emph{Friction.} Since
    \[
        1 - q_k = \alpha_k\tau_kq_k\le\alpha_{\max}\tau_k \qquad \text{and} \qquad \Bigl\lvert\int\langle\xi, v_k\rangle\,\mathrm d\rho_k\Bigr\rvert\le\lVert\xi\rVert_\infty C_0,
    \]
    replacing $q_k$ by $1$ costs at most $\alpha_{\max}^2 C_0\lVert\xi\rVert_\infty\bar\tau T$, which converges to zero.
    As $\alpha$ is continuous, the Riemann-sum remark gives
    \[
        \sum_k\alpha_k\tau_kq_k\int\langle\xi(\cdot, t_k), v_k\rangle\,\mathrm d\rho_k\rightarrow\int_0^T\alpha_t\int\langle\xi, v_t\rangle\,\mathrm d\rho_t\,\mathrm dt.
    \]

    \emph{Force.} Since $\rho_{k+1}\in W^{1,1}_{\mathrm{loc}}$ and $\xi$ has compact support, integration by parts gives
    \[
        \int\langle\xi, \nabla W_{\rho_{k+1}}\rangle\,\mathrm d\rho_{k+1} = \int h\,\mathrm d\rho_{k+1}, \qquad h := \langle\xi, \nabla U\rangle - \nabla\cdot\xi.
    \]
    Here $h(\cdot, t)$ is Lipschitz with compact support, uniformly in $t$, because $\nabla U$ is $L_{U}$-Lipschitz.
    Since $\mathcal W_2(\rho_k, \rho_{k+1})\le C_0\tau_k$, passing from $\rho_{k+1}$ to $\rho_k$ costs $\operatorname{Lip}(h)C_0\bar\tau T$, and replacing $q_k$ by $1$ costs $\alpha_{\max}\lVert h\rVert_\infty\bar\tau T$.
    The Riemann-sum remark then gives convergence to
    \[
        \int_0^T\!\!\int\bigl[\langle\xi, \nabla U\rangle - \nabla\cdot\xi\bigr]\,\mathrm d\rho_t\,\mathrm dt.
    \]

    \emph{Transfer error.} By $M_k^{-1} = \iota - \tau_k v_{k+1}$, we have $\lvert\xi\circ M_k^{-1} - \xi\rvert\le\operatorname{Lip}(\xi)\,\tau_k\lvert v_{k+1}\rvert$.
    With $\lVert v_{k+1}\rVert_{\rho_{k+1}}\le C_0$ and $\lVert\nabla W_{\rho_{k+1}}\rVert_{L^2(\rho_{k+1})}\le C_W'$ (Corollary~\ref{cor:score regularization}),
    \[
        \Bigl\lvert\sum_kq_k\tau_k\int\langle\xi\circ M_k^{-1} - \xi, \nabla W_{\rho_{k+1}}\rangle\,\mathrm d\rho_{k+1}\Bigr\rvert\le\operatorname{Lip}(\xi)\,C_0 C_W'\,\bar\tau T\rightarrow 0.
    \]

    Passing to the limit in the telescoped identity along $\bar\tau_n\rightarrow 0$,
    \[
        \int_0^T\!\!\int\bigl[\langle\partial_t\xi, v_t\rangle + \langle(D_x\xi)v_t, v_t\rangle - \alpha_t\langle\xi, v_t\rangle - \langle\xi, \nabla U\rangle + \nabla\cdot\xi\bigr]\,\mathrm d\rho_t\,\mathrm dt = 0,
    \]
    which is Definition~\ref{def:weak-sol}(c).
    Together with the continuity equation, $(\rho, v)$ is a weak solution in the velocity form.

    \paragraph{(3) The weak solution to the W-AIGF.}
    Since $v$ is $L$-Lipschitz in $x$ with $\lvert v(x, t)\rvert\le A + L\lvert x\rvert$, the flow $\dot X_t = v_t(X_t)$, $X_0 = \iota$, is well defined, and Gr\"onwall's inequality gives the two-sided bounds
    \[
        e^{-Lt}\lvert x - y\rvert\le\lvert X_t(x) - X_t(y)\rvert\le e^{Lt}\lvert x - y\rvert, \qquad e^{-dLt}\le\det DX_t\le e^{dLt} \quad \text{a.e.}
    \]
    The continuity equation with a Lipschitz velocity admits a unique solution $\rho_t = (X_t)_\#\rho_0$ \citep[Section~8.1, Proposition~8.1.7]{ambrosio2008gradient}.
    Hence, $\rho_t\in\mathcal P_2^{\mathrm{ac}}(\mathbb R^d)$ and $\rho_t > 0$ a.e.\ (positivity clause), and
    \begin{equation}
        \label{eq:flow transport}
        \log\rho_t(X_t(x)) = \log\rho_0(x) - \int_0^t\nabla\cdot v(X_s(x), s)\,\mathrm ds \qquad \text{for a.e. } x,
    \end{equation}
    so that $\lvert\log\rho_t\rvert\le\lvert\log\rho_0\rvert\circ X_t^{-1} + dLT\in L^1_{\mathrm{loc}}$ by the two-sided bounds above.

    By Corollary~\ref{cor:score regularization}, the relative Fisher information
    \[
        I(\rho\,\vert\,\pi) := \int\lvert\nabla\log\rho + \nabla U\rvert^2\,\mathrm d\rho = \lVert\nabla W_\rho\rVert_{L^2(\rho)}^2
    \]
    satisfies $I(\rho_k\,\vert\,\pi)\le(C_W')^2$ uniformly in $k$ and $\bar\tau$.
    Extending $I(\cdot\,\vert\,\pi)$ by $+\infty$ to measures without a weak gradient, we have
    \[
        I(\rho\,\vert\,\pi) = \sup_{\xi\in C_c^\infty(\mathbb R^d;\mathbb R^d)}\int\bigl[2\bigl(\langle\xi, \nabla U\rangle - \nabla\cdot\xi\bigr) - \lvert\xi\rvert^2\bigr]\,\mathrm d\rho.
    \]
    This is a supremum of narrowly continuous functionals, hence narrowly lower semicontinuous.
    Since $\bar\rho_{\bar\tau_n}(t)\rightarrow\rho_t$ narrowly, $I(\rho_t\,\vert\,\pi)\le(C_W')^2$.
    By the Riesz representation theorem, there is $\chi_t\in L^2(\rho_t;\mathbb R^d)$ with $\nabla\rho_t = \rho_t(\chi_t - \nabla U)$ in distributions, so $\rho_t\in W^{1,1}_{\mathrm{loc}}$.
    As $\nabla U\in L^2(\rho_t)$ by Assumption~\ref{assumption:target} and Corollary~\ref{cor:energy_bound},
    \[
        \lVert\nabla\log\rho_t\rVert_{L^2(\rho_t)}\le C_W' + \lvert\nabla U(0)\rvert + L_{U}\bigl(\mathfrak M_2(\rho_0)^{1/2} + C_0T\bigr) \qquad \text{uniformly in } t.
    \]

    For the test field $\xi\in C_c^\infty(\mathbb R^d\times[0,T);\mathbb R^d)$, the function $\varphi := \langle\xi, v\rangle$ has compact support, vanishes at $t = 0$ because $v(\cdot, 0) = 0$, and is Lipschitz in $(x, t)$: in $x$ by $\operatorname{Lip}(v(\cdot, t))\le L$, and in $t$ by~\eqref{eq:uniform_modulus}.
    In particular, $\partial_t v$ and $D_x v$ exist a.e.\ and are locally bounded.
    Mollifying $\varphi$ and using $\rho_t\,\mathrm dt\ll\mathcal L^{d+1}$ together with dominated convergence, $\varphi$ is admissible in the continuity equation, which gives
    \[
        0 = \int_0^T\!\!\int\bigl[\langle\partial_t\xi, v_t\rangle + \langle(D_x\xi)v_t, v_t\rangle\bigr]\,\mathrm d\rho_t\,\mathrm dt + \int_0^T\!\!\int\bigl[\langle\xi, \partial_t v\rangle + \langle\xi, (D_x v)v\rangle\bigr]\,\mathrm d\rho_t\,\mathrm dt.
    \]
    Subtracting this equation from the momentum equation~\eqref{eq:weak velocity form momentum} leaves
    \[
        \begin{aligned}
            \int_0^T\!\!\int\bigl\langle\xi, \underbrace{\partial_t v + (D_x v)v + \alpha_t v + \nabla U}_{=:F\,\in\,L^\infty_{\mathrm{loc}}}\bigr\rangle\,\mathrm d\rho_t\,\mathrm dt &= \int_0^T\!\!\int\nabla\cdot\xi\,\mathrm d\rho_t\,\mathrm dt \\
            &= -\int_0^T\!\!\int\langle\xi, \nabla\rho_t\rangle\,\mathrm dx\,\mathrm dt,
        \end{aligned}
    \]
    where the last equality follows from the weak gradient of $\rho_t\in W^{1,1}_{\mathrm{loc}}$ obtained above.
    Since $\xi$ is an arbitrary test function, $\rho_t F = -\nabla\rho_t$ a.e.\ on $\mathbb R^d\times(0,T)$.
    On the set $\{\rho_t > 0\}$, which has full measure, this simplifies to $F = -\nabla\log\rho_t$ a.e.
    Up to this point, no gradient structure of $v$ has been used.

    Now, assume the gradient form of item~\ref{thm:B.8.2.2}, $v = \nabla\Phi$ with $\Phi(x, t) = \int_0^1\langle v(\theta x, t), x\rangle\,\mathrm d\theta$.
    Then $\Phi$ is locally Lipschitz in $t$ by~\eqref{eq:uniform_modulus}, $\nabla\partial_t\Phi = \partial_t\nabla\Phi$ in $\mathcal D'$, and $D_x v = \nabla^2\Phi$ is symmetric, so that $(D_x v)v = (\nabla^2\Phi)\nabla\Phi = \frac12\nabla\lvert\nabla\Phi\rvert^2$ a.e.\ \citep[Appendix~B.3]{wang2022aigf}.
    Now, set
    \[
        b := \partial_t\Phi + \alpha_t\Phi + \frac12\lvert\nabla\Phi\rvert^2 + U + \log\rho_t\in L^1_{\mathrm{loc}}\bigl(\mathbb R^d\times(0,T)\bigr).
    \]
    Since the differentiability of $\log\rho_t$ is not yet known, we also set, for $\varepsilon\in(0,1]$,
    \[
        b_\varepsilon := \partial_t\Phi + \alpha_t\Phi + \frac12\lvert\nabla\Phi\rvert^2 + U + \log\max(\rho_t, \varepsilon).
    \]
    As $\rho_t\in W^{1,1}_{\mathrm{loc}}$ and $s\mapsto\log\max(s, \varepsilon)$ is Lipschitz, the chain rule for Sobolev functions gives
    \[
        \nabla\log\max(\rho_t, \varepsilon) = \mathbf 1_{\{\rho_t > \varepsilon\}}\nabla\rho_t/\rho_t = -F\,\mathbf 1_{\{\rho_t > \varepsilon\}}
    \]
    by $\rho_t F = -\nabla\rho_t$.
    Since mixed distributional derivatives commute, we get
    \[
        \nabla_x b_\varepsilon = F\,\mathbf 1_{\{\rho_t\le\varepsilon\}}\rightarrow 0 \qquad \text{in } L^1_{\mathrm{loc}}
    \]
    by dominated convergence~\citep{rudin1974rca} with dominating function $\lvert F\rvert$.
    This uses $\rho_t > 0$ a.e., which holds because $\rho_t = (X_t)_\#\rho_0$~\citep[Section~8.1]{ambrosio2008gradient}, $X_t$ is bi-Lipschitz, and $\rho_0 > 0$ a.e.
    With $\kappa := dLT$ and $R_1 := e^{LT}(1 + AT)$, so that $X_t^{-1}(B_1)\subset B_{R_1}$ for all $t$, the change of variables $y = X_t(x)$ gives, uniformly in $t$,
    \[
        \int_{B_1}\lvert\log\rho_t\rvert\,\mathrm dy\le e^{\kappa}\int_{B_{R_1}}\lvert\log\rho_0\rvert\,\mathrm dx + \kappa e^{2\kappa}\lvert B_1\rvert.
    \]
    Hence $\log\rho_t\in L^1_{\mathrm{loc}}$, and since $\lvert b_\varepsilon - b\rvert\le\lvert\log\rho_t\rvert\,\mathbf 1_{\{\rho_t < \varepsilon\}}$, dominated convergence~\citep{rudin1974rca} gives $b_\varepsilon\rightarrow b$ in $L^1_{\mathrm{loc}}$.
    Therefore, $\nabla_x b = 0$ in $\mathcal D'$, and $b(x, t) = c(t)$ a.e.

    Averaging $b(\cdot, t)$ over $B_1$, the log-density bound and the bounds on the remaining terms give $c\in L^\infty(0,T)$.
    With
    \[
        g(t) := \int_0^t e^{-\int_s^t\alpha_r\,\mathrm dr}c(s)\,\mathrm ds, \qquad \text{so that} \qquad g' + \alpha_t g = c, \quad g(0) = 0,
    \]
    the function $[\Phi] := \Phi - g$ satisfies $\nabla[\Phi] = \nabla\Phi$, $[\Phi](\cdot, 0) = 0$, and
    \[
        \partial_t[\Phi] + \alpha_t[\Phi] + \frac12\lvert\nabla[\Phi]\rvert^2 + U + \log\rho_t = 0 \qquad \text{a.e.}
    \]
    Since $\nabla\Phi = v$ is $L$-Lipschitz in $x$ with linear growth, $\Phi(\cdot, t)\in C^{1,1}_{\mathrm{loc}}$, and $\Phi(0, t) = 0$, $\Phi(\cdot, 0)\equiv 0$ hold by construction.
    Together with part~(2), $(\rho, \Phi)$ is a weak solution of the W-AIG flow in the sense of Definition~\ref{def:weak-sol-waig-flow}, with the second equation holding pointwise up to the gauge $g$.

    \paragraph{(4) The particle solution of W-AIG flow.}
    By part~(3), $\rho_t = (X_t)_\#\rho_0$ with $\dot X_t = v(X_t, t)$ and $X_0 = \iota$.
    Since $\lvert v(x, t)\rvert\le A + L\lvert x\rvert$, $t\mapsto X_t(x)$ is Lipschitz, so the space-time flow map $\Theta(x, t) := (X_t(x), t)$ is locally bi-Lipschitz and preserves Lebesgue-null sets.
    The set where $v$ is not differentiable, or where $F = -\nabla\log\rho_t$ fails, is null in space-time, so by Fubini's theorem, for a.e.\ $x$ these points are avoided for a.e.\ $t$ along $t\mapsto(X_t(x), t)$.
    Put $V_t(x) := v(X_t(x), t)$, which is Lipschitz in $t$ since $v$ is locally Lipschitz in $(x, t)$.
    At such $(x, t)$, the chain rule gives
    \[
        \frac{\mathrm d}{\mathrm dt}V_t = \bigl[\partial_t v + (D_x v)v\bigr]_{(X_t, t)} = \bigl[F - \alpha_t v - \nabla U\bigr]_{(X_t, t)} = -\alpha_t V_t - \nabla\Bigl(\frac{\delta E}{\delta\rho_t}\Bigr)(X_t),
    \]
    where the last step uses $F = -\nabla\log\rho_t$.
    This holds for $\rho_0$-a.e.\ $x$ (as $\rho_0\ll\mathcal L^d$) and a.e.\ $t$, with $\dot X_t = V_t$ and $V_0 = v(\cdot, 0) = 0$.
    This is the particle W-AIG flow~\eqref{eq:Particle W-AIG Flow}; its derivation uses only the first half of part~(3), not the gradient form, which completes the proof.
\end{proof}

Lastly, we show that the assumptions above, particularly Assumption \ref{assumption:velocity_regularity} and Assumption \ref{assumption:bounded residual} made above are not vacuous assumption.

\begin{corollary}
    Let $U(x) = \frac12 x^\top A x$ with $A \succ 0$, and $\rho_0 = \mathcal N(m_0, \Sigma_0)$ with $\Sigma_0A = A\Sigma_0$.
    Let the step $\tau$ and friction $\alpha$ be constant, with $\tau\le\tau^\ast = \min\{1,1/\alpha,1/(2L)\}$ and $L=\sqrt{2K_0a_{\max}}\,e^{(1+2K_0)/2}$, where $K_0 = \mathrm{KL}(\rho_0 \| \pi)$ and $a_{\max}$ is the largest eigenvalue of $A$.

    \smallskip
    Then the following hold:
    \begin{enumerate}[label=\upshape(\arabic*), leftmargin=*, itemsep=0.4ex, topsep=0.3ex]
        \item Every A-JKO iterate is Gaussian, with an affine velocity.
        \item Assumption~\ref{assumption:velocity_regularity} holds with this $L$ and $L_2=0$.
        \item Assumption~\ref{assumption:bounded residual} holds with $\delta_0\equiv0$.
        \item The whole sequence converges, as $\tau\to0$, to the Gaussian W-AIGF, which is also a solution of the Wasserstein-AIGF in the sense of Theorem~\ref{thm:convergence}(3).
    \end{enumerate}
\end{corollary}

\begin{proof}
    Since $\Sigma_0$ and $A$ commute, we consider their common eigenbasis, $A=\operatorname{diag}(a_1,\dots,a_d)$, where all maps below are diagonal.
    Therefore, the scheme splits into $d$ scalar schemes, and we write a single coordinate with curvature $a$, dropping the index $i$.
    Assumptions~\ref{assumption:target}--\ref{assumption:init} hold with $L_{U}=a_{\max}$, $\lambda=\min_i a_i>0$ (so $\lambda^-=0$), $\tau\le1$, $\alpha\tau\le1$, and \begin{equation}
    \lvert \nabla \log \rho_0(x) \rvert \le \lVert \Sigma_0^{-1} \rVert_{\mathrm{op}} (\lvert x\rvert + \lvert m_0\rvert).
    \end{equation}

    If $\rho_k=\mathcal N(m_k,\sigma_k^2)$ and $v_k$ is affine, then $\mu_k$ is Gaussian, with a heavy-ball extrapolation of the mean and of the standard deviation: \begin{equation}
        \tilde m_k = m_k + q(m_k - m_{k-1}) \quad \text{and} \quad \tilde\sigma_k = \sigma_k + q(\sigma_k - \sigma_{k-1}).
    \end{equation}
    The proximal step returns $\rho_{k+1}=\mathcal N(m_{k+1},\sigma_{k+1}^2)$, where $(1+sa)m_{k+1}=\tilde m_k$ and $\sigma_{k+1}$ is the positive root of $(1+sa)\sigma-s/\sigma=\tilde\sigma_k$.
    To see this, note that this Gaussian satisfies the optimality condition~\eqref{eq:backward optimality}, since $\iota+s\nabla W_{\rho_{k+1}}$ is then the increasing affine map pushing $\rho_{k+1}$ to $\mu_k$; by the convexity inequality~\eqref{eq:A-convexity} along generalized geodesics with base $\mu_k$, a solution of~\eqref{eq:backward optimality} is a minimizer \citep[Chapter~10]{ambrosio2008gradient}, which is unique by Proposition~\ref{prop:a-jko well-posed}.
    Then, the forward map is $M_k(x)=m_{k+1}+(\sigma_{k+1}/\sigma_k)(x-m_k)$.
    It is affine with a diagonal positive-definite linear part, hence the gradient of a convex function and the optimal map, so $\zeta_k=0$, which makes Assumption~\ref{assumption:bounded residual} hold with $\delta_0 = 0$.

    By definition of velocity $v_{k+1}\circ M_k = (M_k - \iota ) /\tau$, it holds that \begin{equation}
        v_k(x) = b_k + \frac{\delta_k}{\sigma_k}(x-m_k) \qquad \text{with}\; b_k = (m_k - m_{k-1})/\tau, \; \delta_k = (\sigma_k - \sigma_{k-1})/\tau,
    \end{equation}
    and $b_0=\delta_0=0$ since $v_0=0$.
    So $L_2=0$ and $\on{Lip}(v_k) = \max_i \lvert\delta_{k,i}\rvert / \sigma_{k,i}$.
    With $\lambda^-=0$ and $\zeta_k=0$, Proposition~\ref{prop:one-step energy} gives \begin{equation}
        \mathrm{KL}(\rho_k\, \|\, \pi) + \frac12 \lVert v_k\rVert^2_{\rho_k} \le \mathrm{KL} (\rho_0\|\pi) \eqqcolon K_0 \qquad \text{for all}\; k.
    \end{equation}
    Since $\mathrm{KL}(\rho_k\|\pi)=\frac12\sum_i[\psi(a_i\sigma_{k,i}^2)+a_im_{k,i}^2]$ with $\psi(x)=x-1-\log x\ge-1-\log x$, this gives $a_i\sigma_{k,i}^2\ge e^{-(1+2K_0)}$, and $\lVert v_k\rVert_{\rho_k}^2=\sum_i(b_{k,i}^2+\delta_{k,i}^2)$ gives $\lvert\delta_{k,i}\rvert \le \sqrt{2K_0}$. Hence \begin{equation}
        \on{Lip}(v_k) \le L\coloneqq \sqrt{2K_0 \, a_{\max}} \; \exp\left(\frac{1+2K_0}{2}\right).
    \end{equation}
    So Assumption~\ref{assumption:velocity_regularity} holds for $\tau\le1/(2L)$.
    The argument is an induction on $k$---Propositions~\ref{prop:a-jko well-posed} and~\ref{prop:one-step energy} at step $k$ use the no-folding condition only at index $k$, i.e., $q\tau\on{Lip}(v_k)\le\frac12$, so the bound at step $k$ makes step $k$ well posed, and the energy inequality then gives the bound at step $k+1$.

    Finally, Theorem~\ref{thm:convergence} applies. Since $\mathcal W_2$-limits of Gaussians are Gaussian and locally uniform limits of affine fields are affine, the limit solves, in each coordinate, \begin{equation}
        \ddot\sigma+\alpha\dot\sigma=-a\sigma+\frac1\sigma, \qquad \ddot m+\alpha\dot m=-am, \qquad \dot\sigma(0)=\dot m(0)=0,
    \end{equation}
    whose solution is unique, so the whole sequence converges. The limit velocity has a diagonal, hence symmetric, linear part, so it is a gradient and Theorem~\ref{thm:convergence}(3) applies.
\end{proof}

\section{Experiment Details}
\label{app:exp_details}

We provide the experimental details here.

\paragraph{Scheme.}
A-JKO and WFR-A-JKO amortize Algorithm~\ref{alg:computational ajko} with a constant block step $s_k=s$ over $K$ blocks, and we report the samples at $t=Ks=10$.
We use the noise share $\gamma=0.1$ and the damping $\alpha=2$: $\tau_k$ and $q_k$ solve $(1-\gamma)s=q_k\tau_k^2$ with $q_k=1/(1+\alpha\tau_k)$, which gives $\tau_k=0.262$ and $q_k=0.656$ for $s=0.05$, and $\tau_k=0.104$ and $q_k=0.827$ for $s=0.01$.
Since the step is constant, $\eta_k=q_k$, except that $\eta_k=0$ at the first block and after a restart.
The score model is the pairwise log-density $\log\hat\rho(x)=\sum_{i<j}\big[c\,u(r_{ij})+a\,r_{ij}^2+\theta^\top b(r_{ij})\big]$, where $u$ is the pair function of the target and $b$ collects $24$ Gaussian radial bumps of width at least $3\sqrt{s}$ ($26$ coefficients); it is fitted by closed-form score matching with ridge $10$ on the bumps.
The proximal labels take two rounds of five Newton iterations on \eqref{eq:implementation-minimization}, with the score refitted on the output of the first round.
The Fisher--Rao step of WFR-A-JKO uses $\alpha_F=2$, the distance to the $10$-th nearest neighbour for $\hat\rho_{\mathrm{kNN}}$, and $\ell_i$ averaged over the $50$ nearest neighbours; a copy keeps the momentum of its parent.
A-JKO is the same generator trained and sampled with $\alpha_F=0$.
Samples start from $\mathcal N(0,\sigma_0^2I)$ projected to zero center of mass, with $\sigma_0=2$, $10$ and $14$ on DW-4, LJ-13 and LJ-55.

\paragraph{Architecture.}
No block is a continuous normalizing flow: block $k$ applies its proximal map $v_{\theta_k}$ and its Langevin map $\lambda_{\phi_k}$ once each.
For $v_{\theta_k}$ we fit two candidates on the labels of the block and keep the one with the smaller squared error on $10\%$ held-out samples.
The first is the linear pairwise radial field $s\,v_{\theta_k}(z)_i=\sum_{j\neq i}c_k(r_{ij})\,(z_i-z_j)/r_{ij}$, whose profile $c_k$ combines $10$ inverse powers $r^{-p}$ ($2\le p\le16$), $24$ Gaussians and a constant ($35$ coefficients); it is fitted in closed form by least squares, with $r$ clipped to the range of the pair distances seen in the block.
The second is an $S_n\times O(d)$-equivariant message-passing network (3 layers, width 64) whose messages see only invariants, namely Gaussian radial basis functions of the pair distances, and whose output sums the pair directions with learned weights.
The linear field is kept in $84$--$90\%$ of the blocks on DW-4, $98$--$99\%$ on LJ-13 and $99$--$100\%$ on LJ-55.
$\lambda_{\phi_k}$ is the same network with the noise $\xi$ as an additional vector channel per particle, and returns $y+\sqrt{2\gamma s}\,\xi+\kappa_k\Delta_{\phi_k}(y,\xi)$.
The energy-matching factor $\kappa_k\in[0.6,1.6]$ equates the trimmed mean energy change of the learned step with that of the Newton step on the held-out samples, and is averaged over $21$ neighbouring blocks at sampling.
Both networks output a displacement with zero mean, start at the identity map, and are initialized from the weights of the previous block.
\begin{remark}[Comparison with the flow sampling]
    \citet{havens2026flow} uses EGNNs with 3 layers for DW-4 and 5 layers for LJ-13 and 55, with 128 hidden units for all three densities.
    Our networks have 3 layers of width 64, and only the two maps of one block are trained at a time, with about $0.09$M parameters for the proximal network and $0.09$--$0.10$M for the Langevin network.
    Since every block keeps its own Langevin network, the full generator stores about $21$M parameters on DW-4 ($200$ blocks) and $100$M on LJ-13 and LJ-55 ($1000$ blocks).
\end{remark}

\paragraph{Training.}
Training walks the blocks once, in order, on a population generated by the trained maps themselves: at block $k$ the labels are computed at the population's own $z_i$ and $y_i$, the two maps are fitted, and the population is advanced by the fitted maps rather than by the labels.
The proximal network is trained by Adam with learning rate $10^{-3}$ and the Langevin network by $300$ Adam steps with learning rate $3\cdot10^{-4}$, both on a relative squared error in which each pair is weighted by $1/(\lVert\delta^\ast\rVert^2+m)$, with $\delta^\ast$ the displacement of its label and $m$ the median of $\lVert\delta^\ast\rVert^2$ in the block, so that the rare repairs of overlapping pairs do not dominate.
The networks run in single precision, on one GPU for LJ-13 and LJ-55 and on the CPU for DW-4, and the labels are computed in double precision on the CPU.
We train five generators (seeds $0$--$4$), sample one population from each, and report the mean and the standard deviation over the five.

\paragraph{DW-4.}
We use $s=0.05$ and $K=200$ blocks.
Training uses two groups of $2000$ samples, with the restart test and the Fisher--Rao step applied within each group, and sampling uses one population of $2000$.
The networks use $32$ radial basis functions on $[0,10]$ and the Gaussians of the linear field are centred on $[0.5,7]$; the proximal network takes $200$ Adam steps per block, and both networks use batch $512$.

\paragraph{LJ-13.}
We use $s=0.01$ and $K=1000$ blocks with one population of $2000$ samples in both training and sampling.
The networks use $64$ radial basis functions on $[0,4]$ and the Gaussians of the linear field are centred on $[0.8,3.5]$; the proximal network takes $200$ Adam steps per block, and both networks use batch $512$.

\paragraph{LJ-55.}
We use $s=0.01$ and $K=1000$ blocks with one population of $2000$ samples.
The networks use $64$ radial basis functions on $[0,6]$ and the Gaussians of the linear field are centred on $[0.8,3.5]$; the proximal network takes $150$ Adam steps per block, and both networks use batch $256$.
Without the Fisher--Rao step, up to $12$ of the $2000$ samples of a population leave the cluster or overlap after $t\approx5$, because the Langevin network extrapolates outside its training configurations; we therefore report A-JKO at $t=5$ (block $500$).

\paragraph{JKO-IC.}
On DW-4 we run the public implementation with its default configuration ($4$ flow and $6$ importance-corrected blocks, $\tau_k=0.01\cdot4^{k}$, $5000$ steps per block).
On LJ-13 we use $12$ flow and $8$ importance-corrected blocks with $\tau_k=0.02\cdot2^{3k/5}$ and $6000$ steps per block, following their exponentially increasing schedule with the step size scaled accordingly.
For LJ-55, we double the number of flow blocks to $24$ and use $16$ importance-corrected blocks with $\tau_k=0.02\cdot2^{3k/5}$ and $6000$ steps per block, since the original configuration fails to converge.
Each velocity field is the dense network of the public code (three hidden layers of width $2d+50$ that also take the time as input), integrated by the adaptive Runge--Kutta solver dopri5 with a Hutchinson trace estimator.

\section{Evaluation protocol}\label{app:eval_protocol}

This appendix specifies how the generative-modeling results (Section~\ref{sec:genmodel}, Figure~\ref{fig:gen results}) and the synthetic sampling results (Section~\ref{sec:synthetic}, Table~\ref{tab:synthetic}) are evaluated. Architecture, scheme parameters and training details are in Appendix~\ref{app:exp_details}.

\paragraph{Generative modeling (FID).}
We report the Fr\'echet inception distance (FID, $\downarrow$) \citep{heusel2017gans} on MNIST, CIFAR-10 and ImageNet-32. Each FID compares $10{,}000$ generated images, i.e.\ generated latent codes decoded by the dataset's VAE, with the Inception statistics of the full test split ($10{,}000$ images for MNIST and CIFAR-10; the $50{,}000$ official validation images for ImageNet-32).
The features are the $2048$-dimensional pool features of the FID InceptionV3 network in \texttt{pytorch-fid} (v0.3.0); images in $[0,1]$ are resized bilinearly to $299\times299$ inside the network, and the single MNIST channel is replicated to three channels.
Because the samples are decoded latents, these FIDs are not comparable with published pixel-space FIDs. JKO-iFlow and A-JKO-iFlow share the block architecture, the number of blocks ($8$), the per-block training budget and, within each seed, the initialization (block~0).
Results are the mean $\pm$ standard deviation over $5$ seeds.
For each seed we also compute the paired difference $\mathrm{FID}_{\text{A-JKO-iFlow}}-\mathrm{FID}_{\text{JKO-iFlow}}$, and the relative change in Figure~\ref{fig:gen results} is the difference of the means divided by the mean of JKO-iFlow. The block-wise trajectories in Figure~\ref{fig:gen results} (right) evaluate the FID of the samples after block~$k$, $k=0,\dots,8$, with the same protocol. ``Matched steps'' is defined in Section~\ref{sec:genmodel}; it is evaluated identically.

\paragraph{Target densities.}
Each synthetic target is a Boltzmann density $\pi(x)\propto\exp(-E(x))$; the energy $E$ can be evaluated pointwise, and the normalizing constant is unknown. We write $x=(x_1,\dots,x_N)\in\R^{N\times n}$ for the positions of $N$ particles in $\R^n$, $d_{ij}=\lVert x_i-x_j\rVert$ and $d=Nn$. DW-4 ($N=4$, $n=2$, $d=8$) uses the pairwise double-well potential of \citet{kohler20},
\begin{equation*}
E_{\mathrm{DW}}(x)=\sum_{i<j}\big[b\,(d_{ij}-r_0)^2+c\,(d_{ij}-r_0)^4\big],\qquad b=-4,\ c=0.9,\ r_0=4 .
\end{equation*}
LJ-13 and LJ-55 ($n=3$, $d=39$ and $d=165$) use the Lennard-Jones potential with a harmonic confinement,
\begin{equation*}
E_{\mathrm{LJ}}(x)=\varepsilon\sum_{i\neq j}\Big[\Big(\frac{r_m}{d_{ij}}\Big)^{12}-2\Big(\frac{r_m}{d_{ij}}\Big)^{6}\Big]+\frac{\kappa}{2}\sum_{i=1}^N\lVert x_i-\bar x\rVert^2,\qquad \varepsilon=r_m=\kappa=1,
\end{equation*}
where $\bar x$ is the centre of mass. The pair sum runs over ordered pairs, so every pair is counted twice, as in the released code of DEM and ASBS. With this energy the reference samples have configurational temperature $\langle\lVert\nabla E\rVert^2\rangle/\langle\Delta E\rangle=1.00$ on both LJ systems, whereas the sum over unordered pairs would give $0.50$. Both energies are invariant under translations, rotations, reflections and permutations of the particles, so all configurations are centred before comparison.

\paragraph{Reference samples and sample budgets.}
We follow the evaluation protocol of ASBS and FS \citep{havens2026flow}.
The reference samples are the long-run MCMC samples of \citet{klein2023equivariant}, in the test splits distributed with DEM \citep{akhound-sadegh2024iterated}.
Every metric compares $M=2000$ model samples with $M=2000$ reference samples.
The population sizes used for generation are $2000$ samples (Appendix~\ref{app:exp_details}).
Each run is evaluated in three draws: in each draw, the reference subset is a uniformly random subset of $2000$ configurations of the reference pool, and the model subset is a uniformly random subset of $2000$ configurations of the population, drawn without replacement.
The metric of a run is the mean over its three draws. Baseline results (PIS, DDS, iDEM, AS, ASBS, FS) in Table~\ref{tab:synthetic} are those reported in Table~1 of \citet{havens2026flow} and are not re-run.

\paragraph{Metrics.}
$\mathcal W_2$ denotes the geometric Wasserstein-2 distance, i.e.\ the Wasserstein-2 distance for the symmetry-reduced cost
\begin{equation*}
d(x,y)=\min_{P\in S_N,\;R\in\mathrm O(n)}\big\lVert x-P\,y\,R^\top\big\rVert_F ,
\end{equation*}
where $x$ and $y$ are centred. Following FS, the minimization is approximated sequentially: $P$ is obtained by the Hungarian algorithm and then $R$ by Kabsch alignment. The resulting pair $(P,R)$ is feasible, so the computed cost is an upper bound on $d$. The transport problem between the two empirical measures is then solved exactly with POT \citep{flamary2021pot}. $E(\cdot)\mathcal W_2$ is the Wasserstein-2 distance between the one-dimensional distributions of $E(x)$ under the model and under the reference. For equal sample sizes it equals $\big(M^{-1}\sum_{i}(e_{(i)}-e'_{(i)})^2\big)^{1/2}$, where $e_{(i)}$ and $e'_{(i)}$ are the sorted model and reference energies. The two metrics are complementary. $\mathcal W_2$ measures the match in configuration space. $E(\cdot)\mathcal W_2$ measures whether the sampler reproduces the energy distribution, including its concentration in low-energy regions. It is sensitive to errors near the repulsive core of the Lennard-Jones potential, which $\mathcal W_2$ barely registers.

\paragraph{Which samples are evaluated.}
For A-JKO and WFR-A-JKO we evaluate the samples of the final block, i.e.\ at $t=Ks=10$ ($K=200$, $s=0.05$ on DW-4; $K=1000$, $s=0.01$ on LJ-13/55). The only exception is A-JKO (without the Fisher--Rao step) on LJ-55, which is evaluated at $t=5$ (block $500$) because up to $12$ of the $2000$ samples leave the cluster or overlap afterwards (Appendix~\ref{app:exp_details}). The particle (teacher) rows are the network-free Algorithm~1. All A-JKO rows are computed on raw samples, with no rejection or importance reweighting. JKO-IC \citep{hertrich2025importance} is evaluated as released, i.e.\ including its importance-corrected blocks (Appendix~\ref{app:exp_details}), since the correction is part of that method. Its samples are scored against the same reference pool with $2000$ samples per side, in a single draw.

\paragraph{Reporting.}
The MCMC (GT) row of Table~\ref{tab:synthetic} is copied from \citet{havens2026flow}, where it compares subsets of reference MCMC samples and serves as the finite-sample floor.
Under our protocol, two halves of the reference pool that share no MCMC chain give $E(\cdot)\mathcal W_2/\mathcal W_2=0.12/0.32$ (DW-4), $0.44/1.55$ (LJ-13) and $1.22/3.91$ (LJ-55); random halves give lower $\mathcal W_2$ on LJ ($1.44$ and $2.57$), because the pool contains near-duplicate states of the same chains. For our samplers we train five generators (seeds $0$--$4$), draw one population from each, and report the mean $\pm$ standard deviation over the five runs, as in Appendix~\ref{app:exp_details}.
FS reports its own row and the MCMC row as mean $\pm$ standard error over five training runs; the PIS, DDS, iDEM, AS and ASBS rows are quoted there from AS and ASBS, which average three trials and do not state the error type.
Dividing our standard deviations by $\sqrt{5}$ gives standard errors comparable with the FS rows.
\section{Ablations}
\label{app:ablationa}

\subsection{Ablation on Varying Langevin Contribution}
\label{app:Abl Langevin Contribution}
While the Langevin-type stochasticity via Gaussian noise is incorporated to prevent the deterministic collapse, a question remains on to what extent the Langevin-type improves the performance of the sampler performance.
We test the performance of the sampler with varying level of stochasticity parameter $\gamma \in [0,1]$ that determines to what extent the Langevin sampling is incorporated.
We test $\gamma = 0.0, 0.01, 0.05, 0.1, 0.3, 1.0$, where our result in Table \ref{tab:synthetic} is obtained with $\gamma = 0.1$.
When $\gamma = 0$, the A-JKO sampler is fully-deterministic sampler while $\gamma = 1$ correspond to the fully-Langevin sampler with A-JKO-motivated iteration with momentum.

Based on the result, it is observable that increasing the Langevin contribution parameterized by $\gamma$ does not necessarily improve the performance.
The result at $\gamma=1.0$ attains the lowest $\mathcal W_2$ but a markedly larger $E(\cdot)\mathcal W_2$ than $\gamma = 0.01$ to $\gamma = 0.1$ on the Lennard-Jones targets.
While the lower $\mathcal W_2$ is often the signal of performance improvement, the $\mathcal W_2$ is lower than the floor value of $1.57$ and $3.85$ obtained by the ground truth MCMC for Lennard-Jones distribution.
These observations indicate that the pure Langevin contribution over-concentrates samples in low-energy regions, which $\mathcal W_2$ on the configuration space is less sensitive to than the energy distribution.

Concurrently, deterministic A-JKO sampler (WFR-A-JKO with $\gamma = 0$) results in suboptimal performance compared to the WFR-A-JKO with moderate Langevin contribution with $\gamma = 0.1$.
Heuristically, this could be attributed to the mechanism the stochastic regularizer to compensate the deterministic velocity field which concurrent decrease in the variance across different seed provide the justification to the regularization interpretation.
Approaches such as \citet{berner2024an, liu2025adjoint, blessing2026bridge} incorporate stochasticity via simulation Stochastic Differential Equation evolution with Gaussian noise in Euler-Maruyama discretization and \citet{havens2026flow} incorporates stochasticity via diffusion coefficient and SDE simulation for terminal $\gamma \nabla r(X_1)$.
On the other hand, A-JKO with $\gamma = 0$ does not incorporate any stochasticity (except for the FR) which may be strongly dependent on the prior sampling of the training due to lack of regularization.
Small $\gamma$ for Langevin evolution contributes as a stochastic regularizer that stabilizes the training of the respective velocity field network.

\begin{table}[t]
\caption{Ablation on the noise share $\gamma$ (Langevin step $\gamma s_k$, proximal step $(1-\gamma)s_k$) at $t=10$. On the LJ systems $E(\cdot)\mathcal W_2$ is smallest at $\gamma=0.05$: smaller shares are still relaxing at $t=10$, and larger shares settle at a hotter level. With Fisher--Rao, DW-4 is insensitive to $\gamma\le0.3$. Fisher--Rao copies are jittered only at $\gamma=0$. The best result above the floor is highlighted in colored with bold.}
\label{tab:gamma-ablation}
\centering
\footnotesize
\begin{tabular}{llcccccc}
\toprule
& & \multicolumn{2}{c}{DW-4} & \multicolumn{2}{c}{LJ-13} & \multicolumn{2}{c}{LJ-55} \\
\cmidrule(lr){3-4} \cmidrule(lr){5-6} \cmidrule(lr){7-8}
$\gamma$ & Method & $E(\cdot)\mathcal W_2$ & $\mathcal W_2$ & $E(\cdot)\mathcal W_2$ & $\mathcal W_2$ & $E(\cdot)\mathcal W_2$ & $\mathcal W_2$ \\
\midrule
\multirow{2}{*}{$0$}
& A-JKO & $2.73_{\pm 0.08}$ & $1.07_{\pm 0.02}$ & $20.29_{\pm 3.24}$ & $2.02_{\pm 0.08}$ & $210.22_{\pm 13.34}$ & $5.44_{\pm 0.10}$ \\
& WFR-A-JKO & $0.23_{\pm 0.04}$ & $0.48_{\pm 0.03}$ & $8.90_{\pm 0.48}$ & $1.73_{\pm 0.01}$ & $12.41_{\pm 1.45}$ & \cellcolor{best}$\textbf{3.90}_{\pm 0.01}$ \\
\midrule
\multirow{2}{*}{$0.01$}
& A-JKO & $1.21_{\pm 0.02}$ & $0.99_{\pm 0.02}$ & $2.33_{\pm 0.28}$ & $1.63_{\pm 0.01}$ & $18.39_{\pm 0.67}$ & $4.03_{\pm 0.00}$ \\
& WFR-A-JKO & $0.13_{\pm 0.01}$ & $0.47_{\pm 0.01}$ & $2.11_{\pm 0.25}$ & $1.65_{\pm 0.02}$ & $11.81_{\pm 2.20}$ & $4.13_{\pm 0.07}$ \\
\midrule
\multirow{2}{*}{$0.05$}
& A-JKO & $0.50_{\pm 0.02}$ & $0.96_{\pm 0.03}$ & $1.14_{\pm 0.10}$ & $1.61_{\pm 0.00}$ & $3.48_{\pm 0.35}$ & $3.94_{\pm 0.00}$ \\
& WFR-A-JKO & \cellcolor{best} $\textbf{0.11}_{\pm 0.01}$ & $0.48_{\pm 0.02}$ & \cellcolor{best}$\textbf{0.82}_{\pm 0.24}$ & $1.61_{\pm 0.01}$ & \cellcolor{best}$\textbf{2.39}_{\pm 0.76}$ & $3.97_{\pm 0.02}$ \\
\midrule
\multirow{2}{*}{$0.1$}
& A-JKO & $0.33_{\pm 0.02}$ & $0.95_{\pm 0.03}$ & $1.80_{\pm 0.19}$ & $1.63_{\pm 0.01}$ & $6.97_{\pm 0.42}$ & ${3.93}_{\pm 0.01}$ \\
& WFR-A-JKO & \cellcolor{best}$ \textbf{0.11}_{\pm 0.04}$ & $0.47_{\pm 0.01}$ & $1.06_{\pm 0.22}$ & \cellcolor{best}$\textbf{1.59}_{\pm 0.00}$ & $6.66_{\pm 0.54}$ & $3.95_{\pm 0.01}$ \\
\midrule
\multirow{2}{*}{$0.3$}
& A-JKO & {$0.25_{\pm 0.04}$} & $0.86_{\pm 0.02}$ & $8.07_{\pm 0.33}$ & $1.91_{\pm 0.01}$ & $15.65_{\pm 0.45}$ & $4.18_{\pm 0.01}$ \\
& WFR-A-JKO & $0.13_{\pm 0.03}$ & $0.47_{\pm 0.01}$ & $4.86_{\pm 0.11}$ & $1.69_{\pm 0.01}$ & $15.45_{\pm 1.13}$ & $4.12_{\pm 0.03}$ \\
\midrule
\multirow{2}{*}{$1.0$}
& A-JKO & $0.50_{\pm 0.04}$ & \cellcolor{best}$\textbf{0.42}_{\pm 0.01}$ & $6.45_{\pm 0.17}$ & $1.51_{\pm 0.00}$ & $35.70_{\pm 0.28}$ & $3.75_{\pm 0.00}$ \\
& WFR-A-JKO & $0.35_{\pm 0.04}$ & ${0.46}_{\pm 0.01}$ & $6.89_{\pm 0.10}$ & $1.51_{\pm 0.00}$ & $35.59_{\pm 0.42}$ & $3.76_{\pm 0.00}$ \\
\bottomrule
\end{tabular}
\end{table}

\subsection{Ablation on Momentum and the Number of Integration Steps}
\label{sec:ablation-momentum}
\begin{figure}
    \centering
    \includegraphics[width=0.6\linewidth]{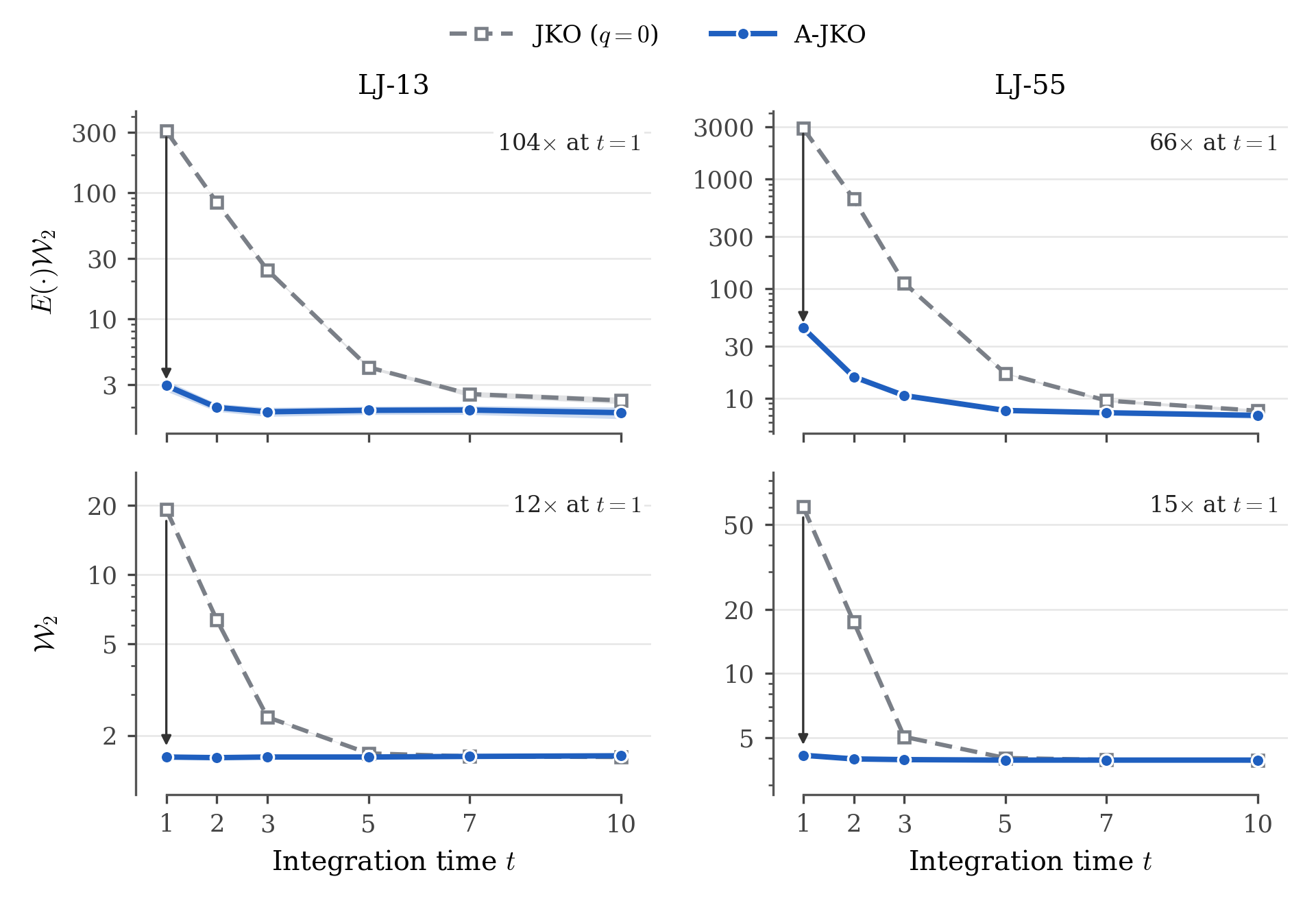}
    \caption{$E(\cdot)\mathcal W_2$ and $\mathcal W_2$ of the particle schemes ($\gamma=0.1$) at
    integration times $t$ on LJ-13 and LJ-55. JKO is the scheme without
    momentum ($q=0$).}
    \label{fig:t-ablation}
\end{figure}

We ablate the contribution of the momentum augmentation by comparing the first-order JKO scheme, i.e., the scheme without momentum ($q = 0$), against its momentum-augmented counterpart A-JKO while varying the integration time $t \in \{1, 2, 3, 5, 7, 10\}$ on LJ-13 ($d = 39$) and LJ-55 ($d = 165$).
In the ablations, $q = 0$ denotes disabling extrapolation while holding the proximal and Langevin step sizes fixed.
We perform the ablation on computational method without the Fisher–Rao step and learner network, so that the comparison isolates the momentum of the A-JKO scheme from the auxiliary birth–death mechanism and learning capability.
Both schemes are implemented as particle schemes with $\gamma = 0.1$, and all other settings are kept fixed across methods following Appendix~\ref{app:exp_details}. The results are reported in Table~\ref{tab:t-ablation} and Figure~\ref{fig:t-ablation}.

\paragraph{Effect of Momentum.}
The effect of momentum is most pronounced at small integration times. At $t = 1$, A-JKO reduces the energy-$\mathcal W_2$ of JKO from $307.5$ to $2.95$ on LJ-13 and from $2906$ to $43.73$ on LJ-55, i.e., to roughly $1\%$ and $1.5\%$ of the first-order value, respectively.
The gap remains large at $t = 2$ and $t = 3$, where JKO still exhibits an energy-$\mathcal W_2$ one order of magnitude higher than that of A-JKO ($24.37$ vs.\ $1.83$ on LJ-13 and $112.5$ vs.\ $10.57$ on LJ-55 at $t = 3$).
This is consistent with the faster decay of the AIGF compared to the overdamped Wasserstein gradient flow: the momentum variable carries displacement across consecutive steps, so that no single proximal step is required to realize a large transport on its own.

As $t$ grows, JKO gradually closes the gap, but only at a substantially longer integration time. On LJ-13, A-JKO at $t = 2$ ($1.98 \pm 0.14$) already outperforms JKO at $t = 10$ ($2.25 \pm 0.13$).
On LJ-55, A-JKO at $t = 5$ ($7.73 \pm 0.26$) matches JKO at $t = 10$ ($7.68 \pm 0.25$), i.e., the momentum-augmented scheme attains a comparable energy-$\mathcal W_2$ in half the integration time.
Since the number of proximal steps grows proportionally with $t$, this translates into a corresponding reduction in computational budget.
The energy-$\mathcal W_2$ of A-JKO saturates early on LJ-13, remaining within $1.80$--$1.98$ for all $t \geq 2$, with differences within one standard deviation, whereas JKO is still decreasing at $t = 10$ ($2.53$ to $2.25$ from $t = 7$ to $t = 10$).
On LJ-55, the improvement of A-JKO continues up to $t = 5$ and slows down thereafter ($7.73$, $7.37$, $6.97$ for $t = 5, 7, 10$).
At $t = 10$, A-JKO retains a modest advantage on both targets ($1.80$ vs.\ $2.25$ on LJ-13 and $6.97$ vs.\ $7.68$ on LJ-55), although the gap is much smaller than in the small-$t$ regime.

\paragraph{Geometric $\mathcal W_2$.}
The geometric $\mathcal W_2$ exhibits the same trend with an even earlier saturation.
A-JKO reaches a plateau already at $t = 1$ on LJ-13 ($1.60$--$1.63$ for all $t$) and at $t = 2$ on LJ-55 ($3.93$--$3.98$ for $t \geq 2$), whereas JKO requires $t = 7$ on LJ-13 ($1.62$) and $t = 7$ on LJ-55 ($3.94$) to reach the same level, starting from $19.13$ and $60.25$ at $t = 1$.
Once both schemes saturate, the two attain virtually identical geometric $\mathcal W_2$ (e.g., $1.61$ vs.\ $1.63$ on LJ-13 and $3.92$ vs.\ $3.93$ on LJ-55 at $t = 10$), indicating a common floor shared by both schemes rather than a bias introduced by the momentum.
Notably, the geometric $\mathcal W_2$ saturates earlier than the energy-$\mathcal W_2$: at $t = 5$, JKO is already within $4\%$ of its final geometric $\mathcal W_2$ on LJ-13 ($1.67$ vs.\ $1.61$), while its energy-$\mathcal W_2$ is still nearly twice its value at $t = 10$ ($4.13$ vs.\ $2.25$).
The energy-$\mathcal W_2$ is therefore the more sensitive metric for distinguishing the two schemes at moderate $t$.
Finally, the plateau values of the particle A-JKO scheme ($\approx 1.63$ on LJ-13 and $\approx 3.93$ on LJ-55) do not exceed those of the neural A-JKO sampler in Table~\ref{tab:synthetic} ($1.63$ and $3.97$), and its energy-$\mathcal{W}_2$ is markedly lower ($1.80$ vs.\ $2.46$ on LJ-13; $7.73$ vs.\ $14.36$ on LJ-55 at $t=5$), which is consistent with the explanation in Remark~\ref{remark:momentum highdim} that the remaining gap of the neural samplers is due to per-block approximation errors rather than to the discretization of the flow itself.

\begin{table}[t]
\caption{$E(\cdot)\mathcal W_2$ and $\mathcal W_2$ of the particle schemes ($\gamma=0.1$) at integration times $t$ on DW-4, LJ-13 and LJ-55. JKO is the scheme without momentum ($q=0$). Mean $\pm$ standard deviation over five runs.}
\label{tab:t-ablation}
\centering
\footnotesize
\begin{tabular}{llcccccc}
\toprule
& & \multicolumn{2}{c}{DW-4} & \multicolumn{2}{c}{LJ-13} & \multicolumn{2}{c}{LJ-55} \\
\cmidrule(lr){3-4} \cmidrule(lr){5-6} \cmidrule(lr){7-8}
$t$ & Method & $E(\cdot)\mathcal W_2$ & $\mathcal W_2$ & $E(\cdot)\mathcal W_2$ & $\mathcal W_2$ & $E(\cdot)\mathcal W_2$ & $\mathcal W_2$ \\
\midrule
\multirow{2}{*}{$1$}
& JKO   & $1.52_{\pm 0.04}$ & $1.08_{\pm 0.01}$ & $307.5_{\pm 2.1}$ & $19.13_{\pm 0.09}$ & $2906_{\pm 19}$ & $60.25_{\pm 0.25}$ \\
& A-JKO & $1.34_{\pm 0.06}$ & $1.05_{\pm 0.02}$ & ${2.95}_{\pm 0.29}$ & ${1.61}_{\pm 0.01}$ & $43.73_{\pm 0.70}$ & ${4.14}_{\pm 0.01}$ \\
\midrule
\multirow{2}{*}{$2$}
& JKO   & $0.98_{\pm 0.02}$ & $1.06_{\pm 0.02}$ & $83.46_{\pm 0.34}$ & $6.34_{\pm 0.03}$ & $658.6_{\pm 3.4}$ & $17.45_{\pm 0.09}$ \\
& A-JKO & $0.90_{\pm 0.03}$ & $1.03_{\pm 0.02}$ & $1.98_{\pm 0.14}$ & ${1.60}_{\pm 0.01}$ & $15.68_{\pm 0.47}$ & ${3.98}_{\pm 0.01}$ \\
\midrule
\multirow{2}{*}{$3$}
& JKO   & $0.75_{\pm 0.03}$ & $1.05_{\pm 0.02}$ & $24.37_{\pm 0.29}$ & $2.40_{\pm 0.02}$ & $112.5_{\pm 0.6}$ & $5.05_{\pm 0.01}$ \\
& A-JKO & $0.71_{\pm 0.03}$ & $1.01_{\pm 0.02}$ & $1.83_{\pm 0.15}$ & $1.61_{\pm 0.00}$ & $10.57_{\pm 0.52}$ & ${3.95}_{\pm 0.00}$ \\
\midrule
\multirow{2}{*}{$5$}
& JKO   & $0.59_{\pm 0.03}$ & $1.02_{\pm 0.02}$ & $4.13_{\pm 0.10}$ & $1.67_{\pm 0.00}$ & $16.84_{\pm 0.23}$ & $4.02_{\pm 0.00}$ \\
& A-JKO & $0.55_{\pm 0.03}$ & $0.99_{\pm 0.02}$ & $1.88_{\pm 0.14}$ & $1.61_{\pm 0.00}$ & ${7.73}_{\pm 0.26}$ & ${3.93}_{\pm 0.00}$ \\
\midrule
\multirow{2}{*}{$7$}
& JKO   & $0.52_{\pm 0.04}$ & $1.01_{\pm 0.01}$ & $2.53_{\pm 0.12}$ & $1.62_{\pm 0.00}$ & $9.52_{\pm 0.26}$ & $3.94_{\pm 0.00}$ \\
& A-JKO & $0.48_{\pm 0.04}$ & $0.97_{\pm 0.02}$ & $1.89_{\pm 0.15}$ & $1.62_{\pm 0.00}$ & ${7.37}_{\pm 0.34}$ & ${3.93}_{\pm 0.00}$ \\
\midrule
\multirow{2}{*}{$10$}
& JKO   & $0.36_{\pm 0.01}$ & $0.98_{\pm 0.02}$ & $2.25_{\pm 0.13}$ & $1.61_{\pm 0.00}$ & $7.68_{\pm 0.25}$ & ${3.92}_{\pm 0.00}$ \\
& A-JKO & $0.33_{\pm 0.02}$ & $0.95_{\pm 0.03}$ & $1.80_{\pm 0.19}$ & $1.63_{\pm 0.01}$ & $6.97_{\pm 0.42}$ & $3.93_{\pm 0.01}$ \\
\bottomrule
\end{tabular}
\end{table}

\subsection{Analysis on the Restart}
\label{app:restart}
\begin{figure}
    \centering
    \includegraphics[width=0.5\linewidth]{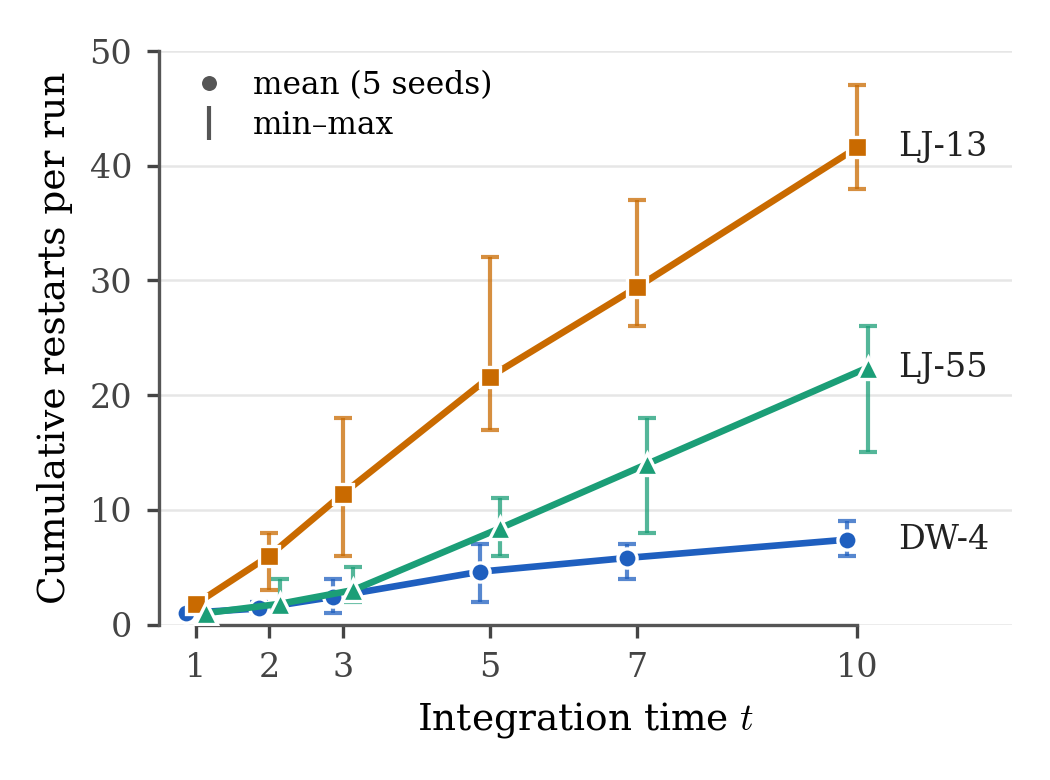}
    \caption{Cumulative number of momentum restarts per run of the particle A-JKO scheme ($\gamma=0.1$) up to integration time $t$ on DW-4, LJ-13 and LJ-55. Markers show the mean over five seeds and bars the min--max range.}
    \label{fig:restart}
\end{figure}

Algorithm~\ref{alg:computational ajko} resets the momentum ($d_i \gets 0$, so that $\eta_k = 0$ at the next block) whenever $\sum_i \langle y_i - x_i, z_i - y_i \rangle > 0$.
Figure~\ref{fig:restart} reports the cumulative number of restarts of the particle A-JKO sampler ($\gamma = 0.1$, without the Fisher--Rao step) as a function of the integration time $t$. Since $s = 0.01$ on LJ-13/55 and $s = 0.05$ on DW-4, one unit of $t$ corresponds to $100$ and $20$ blocks, respectively.

Restarts are rare.
Over the full run ($t = 10$), the momentum is reset in about $4\%$ of blocks on LJ-13 ($42$ of $1000$), $2\%$ on LJ-55 ($22$ of $1000$) and $4\%$ on DW-4 ($7$ of $200$); per block, the three targets have comparable rates. Their timing follows the convergence of the sampler rather than the transport.
Apart from one early reset in every run, which we attribute to the initial overshoot from the wide prior, the restart rate is low while A-JKO is still transporting mass and increases once its energy-$\mathcal W_2$ saturates.
On LJ-55, the rate stays near one restart per $100$ blocks up to $t \approx 3$ and rises to about three per $100$ blocks afterwards.
On LJ-13, whose energy-$\mathcal W_2$ is already close to its plateau at $t = 1$ ($2.95$ versus $1.80$ at $t = 10$), it reaches its steady level of about five per $100$ blocks earlier.
We expect the late restarts to be triggered by the Langevin noise: near stationarity the restart statistic is close to zero, and its sign is decided by fluctuations.

These counts have three consequences.
First, at $t \le 2$, where the gap between A-JKO and JKO is largest, restarts affect at most $4\%$ of blocks, so they do not account for that gap.
Second, after saturation on LJ-13 a restart occurs every $20$--$25$ blocks, and the momentum needs several blocks to rebuild after each reset, which may contribute to the smaller advantage at $t = 10$. 
Third, since Definition~\ref{def:main a-jko} has no restarts, the implemented chain is close to the analyzed scheme during the transport phase; restarts enter mainly after the sampler has reached its plateau.
In particular, we observe no burst of restarts in the early blocks, which would indicate oscillatory overshoot of the underdamped dynamics.

\subsection{Ablation on \texorpdfstring{$q$}{q}}
Lastly, we ablate the performance of the Sampler with varying effect of momentum.
We see the performance of the A-JKO and WFR-A-JKO sampler at 3 different target densities with spanning momentum effect $q = \{0, 0.1, 0.3, 0.5, 0.7, 0.9\}$ at the end of the complete block (60 for DW and 300 for Lennard-Jones).
On top of the discussed metric of $E(\cdot) \mathcal W_2$ and $\mathcal W_2$, we also report the number of restarted blocks to provide the estimation of the effect from the momentum strength.
We observe that as $q$ gradually increases from $0$ to $0.9$, the performance of the sampler measured in the $E(\cdot)\mathcal W_2$ and $\mathcal W_2$ decrease from $0.75$ to $0.71$ and $1.05$ to $1.02$ at DW-4 target by A-JKO method.
On the other hand, the WFR-A-JKO method reaches at the plateau quickly which the performance at all $q$ within the range of $0.47$--$0.49$.

As the target density becomes more complex, the effect of higher momentum contribution from higher $q$ becomes increasingly recognizable.
By small amount of momentum with $q = 0.1$, the $E(\cdot)\mathcal W_2$ reduces approximately to $70\%$ of un-accelerated counterpart from $24.37$ to $16.85$.
Concurrently, the $\mathcal W_2$ decreases from $2.40$ to $2.08$.
Further increasing $q$ reduces the $E(\cdot)\mathcal W_2$ to $2.46$ and $\mathcal W_2$ to $1.62$.
Similarly when WFR-contribution is incorporated, both $E(\cdot)\mathcal W_2$ and $\mathcal W_2$ significantly decrease from $12.16$ and $1.96$ to $1.15$ and $1.60$.
A noticeable tradeoff is that increase in the frequency of restart as well as the divergent sample particularly when the momentum $q$ was increased upto $0.9$.

Similar trend occurs in the case of LJ-55 where the undamped performance of $112.5$ and $65.74$ of $E(\cdot)\mathcal W_2$ has decreased to $12.54$ and $11.60$ at $q = 0.7$.
The $\mathcal W_2$ metric concurrently decreased from $5.05$ and $4.72$ to $3.96$ and $4.03$.
On the other hand, both $E(\cdot)\mathcal W_2$ and $\mathcal W_2$ has diverged without Fisher-Rao when the momentum effect dominates which further demonstrates the tradeoff between the faster convergence and the generated sample stability by adjusting the value of $q$.

\begin{table}[t]
\caption{Ablation on the momentum coefficient $q$ at $t=3$ (particle schemes, $\gamma=0.1$, mean $\pm$ standard deviation over five runs), including the mean number of momentum restarts per run up to $t=3$. $q=0$ is the scheme without momentum (JKO, WFR-JKO). $^\ddagger$The default $\alpha=2$ gives $q=0.66$ on DW-4 and $q=0.83$ on LJ-13 and LJ-55. $^\S$Diverged: at $q=0.9$ every run's energy jumps at block 23--25, and 1 of 5 (LJ-13) and 3 of 5 (LJ-55) A-JKO runs end with a particle pair closer than $0.12$; the remaining runs give $E(\cdot)\mathcal W_2$ of $1.36$--$14.7$ (LJ-13) and $22.4$--$23.6$ (LJ-55).}
\label{tab:beta-ablation-merged}
\centering
\scriptsize
\setlength{\tabcolsep}{3.5pt}
\begin{tabular}{ll ccc ccc ccc}
\toprule
& & \multicolumn{3}{c}{DW-4} & \multicolumn{3}{c}{LJ-13} & \multicolumn{3}{c}{LJ-55} \\
\cmidrule(lr){3-5} \cmidrule(lr){6-8} \cmidrule(lr){9-11}
$q$ & Method & $E(\cdot)\mathcal W_2$ & $\mathcal W_2$ & Restarts & $E(\cdot)\mathcal W_2$ & $\mathcal W_2$ & Restarts & $E(\cdot)\mathcal W_2$ & $\mathcal W_2$ & Restarts \\
\midrule
\multirow{2}{*}{$0$}
& A-JKO     & $0.75_{\pm 0.03}$ & $1.05_{\pm 0.02}$ & 0 & $24.37_{\pm 0.29}$ & $2.40_{\pm 0.02}$ & 0 & $112.5_{\pm 0.6}$  & $5.05_{\pm 0.01}$ & 0 \\
& WFR-A-JKO & $0.11_{\pm 0.02}$ & $0.48_{\pm 0.01}$ & 0 & $12.16_{\pm 2.32}$ & $1.96_{\pm 0.10}$ & 0 & $65.74_{\pm 7.28}$ & $4.72_{\pm 0.11}$ & 0 \\
\midrule
\multirow{2}{*}{$0.1$}
& A-JKO     & $0.75_{\pm 0.03}$ & $1.05_{\pm 0.02}$ & 0 & $16.85_{\pm 0.22}$ & $2.08_{\pm 0.01}$ & 0 & $73.49_{\pm 0.25}$ & $4.56_{\pm 0.01}$ & 0 \\
& WFR-A-JKO & $0.11_{\pm 0.02}$ & $0.48_{\pm 0.01}$ & 0 & $10.42_{\pm 1.38}$ & $1.87_{\pm 0.06}$ & 0 & $44.80_{\pm 4.17}$ & $4.44_{\pm 0.11}$ & 0 \\
\midrule
\multirow{2}{*}{$0.3$}
& A-JKO     & $0.72_{\pm 0.03}$ & $1.04_{\pm 0.02}$ & 0 & $7.94_{\pm 0.09}$  & $1.77_{\pm 0.00}$ & 0 & $34.70_{\pm 0.17}$ & $4.17_{\pm 0.00}$ & 0 \\
& WFR-A-JKO & $0.11_{\pm 0.02}$ & $0.48_{\pm 0.02}$ & 0 & $6.67_{\pm 0.17}$  & $1.73_{\pm 0.01}$ & 0 & $25.84_{\pm 1.45}$ & $4.18_{\pm 0.08}$ & 0 \\
\midrule
\multirow{2}{*}{$0.5$}
& A-JKO     & $0.71_{\pm 0.03}$ & $1.03_{\pm 0.02}$ & 1 & $4.07_{\pm 0.16}$  & $1.66_{\pm 0.01}$ & 0 & $19.74_{\pm 0.30}$ & $4.03_{\pm 0.00}$ & 0 \\
& WFR-A-JKO & $0.12_{\pm 0.02}$ & $0.49_{\pm 0.00}$ & 2 & $4.15_{\pm 0.23}$  & $1.66_{\pm 0.01}$ & 0 & $16.65_{\pm 1.09}$ & $4.10_{\pm 0.05}$ & 0 \\
\midrule
\multirow{2}{*}{$0.7$}
& A-JKO     & $0.71_{\pm 0.03}$ & $1.01_{\pm 0.02}$ & 3 & $2.46_{\pm 0.14}$  & $1.62_{\pm 0.00}$ & 3 & $12.54_{\pm 0.41}$ & $3.96_{\pm 0.00}$ & 0 \\
& WFR-A-JKO & $\textbf{0.10}_{\pm 0.01}$ & $\textbf{0.47}_{\pm 0.01}$ & 4 & $2.36_{\pm 0.16}$  & $1.62_{\pm 0.01}$ & 2 & $11.60_{\pm 1.48}$ & $4.03_{\pm 0.04}$ & 0 \\
\midrule
\multirow{2}{*}{$0.9$}
& A-JKO     & $0.71_{\pm 0.04}$ & $1.02_{\pm 0.02}$ & 6  & div.$^\S$         & $1.68_{\pm 0.08}$ & 19 & div.$^\S$          & div.$^\S$         & 2  \\
& WFR-A-JKO & $0.11_{\pm 0.01}$ & $\textbf{0.47}_{\pm 0.01}$ & 10 & $\textbf{1.15}_{\pm 0.32}$ & $\textbf{1.60}_{\pm 0.01}$ & 25 & $\textbf{7.43}_{\pm 1.63}$ & $\textbf{3.94}_{\pm 0.05}$ & 11 \\
\bottomrule
\end{tabular}
\end{table}

\end{document}